%% file: main.tex
\documentclass[10pt,twocolumn,letterpaper]{article}

\usepackage[pagenumbers]{cvpr}

\input{preamble}
\usepackage{stfloats}

\definecolor{cvprblue}{rgb}{0.21,0.49,0.74}
\usepackage[pagebackref,breaklinks,colorlinks,allcolors=cvprblue]{hyperref}

\hypersetup{
  pdftitle={Not All in One View: Bringing Evidence Together for Training-Free Chart and Table Question Answering},
  pdfauthor={Abrar Zahin Raihan, Aurchi Chowdhury, Nazia Tasnim},
}

\def\confName{CVPR}
\def\confYear{2027}

\title{Not All in One View:
Bringing Evidence Together for Training-Free
Chart and Table Question Answering}

\author{Abrar Zahin Raihan$^{*}$\\
Bangladesh University of\\
Engineering and Technology\\
{\tt\small raihanzahin95@gmail.com}
\and
Aurchi Chowdhury$^{*}$\\
Bangladesh University of\\
Engineering and Technology\\
{\tt\small aurchichowdhury07@gmail.com}
\and
Nazia Tasnim\\
Boston University\\
{\tt\small nimzia@bu.edu}
}

\begin{document}
\addtocontents{toc}{\protect\setcounter{tocdepth}{-1}}

\twocolumn[{%
\renewcommand\twocolumn[1][]{#1}%
\maketitle
\begin{center}
  \includegraphics[width=\textwidth]{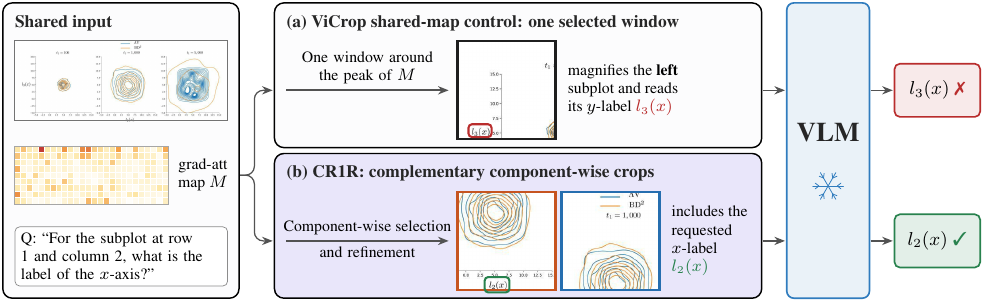}
  \captionof{figure}{%
\textbf{The same grounding map, different visual evidence.}
Given the same image, question, and median-rectified
grad-att map, the ViCrop shared-map control scores
candidate windows directly and selects one crop.
CR1R instead separates visually supported responses
into components, refines each component, and selects
complementary crops.
Here, the single window magnifies the wrong subplot's
label, while CR1R brings the requested label into view
and enables the correct answer.
}
  \label{fig:teaser}
\end{center}
\vspace{0.5em}
}]

{\renewcommand{\thefootnote}{*}\footnotetext{Equal contribution.}}

\input{sec/0_abstract}

\input{sec/1_intro}

\input{sec/2_related}
\input{sec/3_method}
\input{sec/4_setup}

\input{sec/5_results}

\input{sec/7_qualitative}
\input{sec/6_ablations}

\input{sec/8_limitations}
\input{sec/9_conclusion}

{
    \small
    \bibliographystyle{ieeenat_fullname}
    \bibliography{main}
}

\onecolumn
\makeatletter
\patchcmd{\l@section}{1.5em}{2.3em}{}{}
\renewcommand*\l@subsection{\@dottedtocline{2}{2.3em}{3.2em}}
\def\supp@tocnumberline#1\hskip -1em.~{\hb@xt@\@tempdima{#1\hfil}}
\makeatother
\setcounter{tocdepth}{2}
\renewcommand{\contentsname}{Table of Contents}
\null
\vskip .375in
\begin{center}
{\Large \bf Not All in One View:
Bringing Evidence Together for Training-Free
Chart and Table Question Answering\\
\vspace{0.5em}\large Supplementary Material\par}
\vspace*{24pt}
\end{center}
\vspace{0.5em}
{
    \hypersetup{hidelinks}
    \makeatletter\let\numberline\supp@tocnumberline\makeatother
    \tableofcontents
    \par
}
\twocolumn
\addtocontents{toc}{\protect\setcounter{tocdepth}{2}}
\input{supp/supp_setup}
\input{supp/supp_sections}

\end{document}

%% file: preamble.tex
\usepackage{makecell}
\usepackage{placeins}
\usepackage{adjustbox}
\usepackage{colortbl}

%% file: sec/0_abstract.tex
\begin{abstract}
Multimodal large language models struggle to read fine-grained evidence in charts and tables under constrained visual-token budgets.
Training-free cropping can improve evidence access, but a single window must balance coverage of separated evidence against the detail needed to read it.
We propose \textbf{Component-wise Rank-1 Refinement (CR1R)},
which separates visually supported grounding responses
into connected components and selects complementary
crops without updating model parameters.
CR1R adjusts the importance scores within each region to favor consistent row and column patterns, while leaving locations with zero scores unchanged.
Experiments across ten chart and table benchmarks
and four frozen backbones show downstream gains,
with up to a 4.86-percentage-point improvement in table macro accuracy over the entropy-gradient grounding baseline, alongside better evidence alignment in all ten evaluated backbone-map pairings.
Further results show that these views can complement
extracted text and higher global resolution, with
benefits extending beyond chart and table QA.
Together, these findings establish a practical way to improve access to chart and table evidence and highlight evidence organization as a useful direction for training-free multimodal inference.
\end{abstract}

%% file: sec/1_intro.tex
\section{Introduction}
\label{sec:intro}

Multimodal Large Language Models (MLLMs) perform well on general visual question answering, yet struggle when answers depend on small visual details~\cite{zhang2025mllms}. Charts and tables make this challenge even more prominent. An answer may require matching a chart mark to a
distant tick label or a table value to its header. Under constrained visual-token budgets, downscaling can make these small but essential details difficult to read.

\noindent Inference-time approaches improve evidence access through native-resolution processing, tiling~\cite{liu2024llavanext,qwen2025qwen25vl}, visual search~\cite{wu2024vstar}, or model-guided cropping~\cite{zhang2025mllms}. However, estimating a grounding map and converting it into informative views are different problems. Diffuse responses, isolated peaks, and disconnected support can yield ineffective crops even when the map contains useful localization cues. A single window may fail to magnify separated evidence, while additional windows can introduce redundancy. The challenge is therefore not simply where to look, but how to organize grounded responses into useful visual inputs.

\noindent In this work, we propose \textbf{Component-wise Rank-1 Refinement (CR1R)}, a training-free procedure that improves how grounding maps are converted into visual evidence. Rather than treating the map as a window-scoring surface alone, CR1R decomposes its visually supported responses into connected components and refines each through a geometric blend with its leading rank-1 approximation. This introduces a row-column structural prior while preserving zero-valued support. The refined components guide crop selection and overlap filtering, producing complementary views alongside the global image without parameter updates or external parsers.
Our evaluation shows that CR1R's utility extends beyond its original grounding signal and backbone. Applied to attention and entropy-gradient maps, it improves evidence alignment across all evaluated backbone-map pairings and yields downstream accuracy gains in multiple settings, including over an existing multi-region grounding approach. Resolution and runtime analyses further show where structural refinement complements higher-resolution inputs and offers a favorable accuracy-cost trade-off against iterative visual search. Together, these findings position map-to-crop processing as a distinct design dimension in training-free visual understanding, demonstrating that improving evidence access need not require a new grounding objective or additional model training.
Our contributions are, therefore, threefold:
\begin{enumerate}\itemsep0pt
    \item \textbf{Complementary evidence selection}.
    We introduce CR1R, a training-free procedure that
    separates importance maps into connected regions,
    refines their spatial patterns, and selects
    complementary crops rather than fitting all
    evidence into a single window.

    \item \textbf{Effectiveness across settings}.
    Evaluation on ten chart and table benchmarks
    with four frozen backbones demonstrates accuracy
    gains with attention- and entropy-gradient maps.
    Additional experiments show that CR1R can complement
    extracted text and offers benefits beyond chart
    and table QA.

    \item \textbf{Evidence alignment and trade-offs}.
    CR1R improves alignment with annotated evidence
    in all ten evaluated backbone--map pairings.
    Component ablations, resolution controls, and
    runtime comparisons clarify which design choices
    contribute to its gains and when targeted views
    offer favorable accuracy--cost trade-offs.
\end{enumerate}

%% file: sec/2_related.tex
\begin{figure*}[t]
  \centering
  \includegraphics[width=\textwidth]{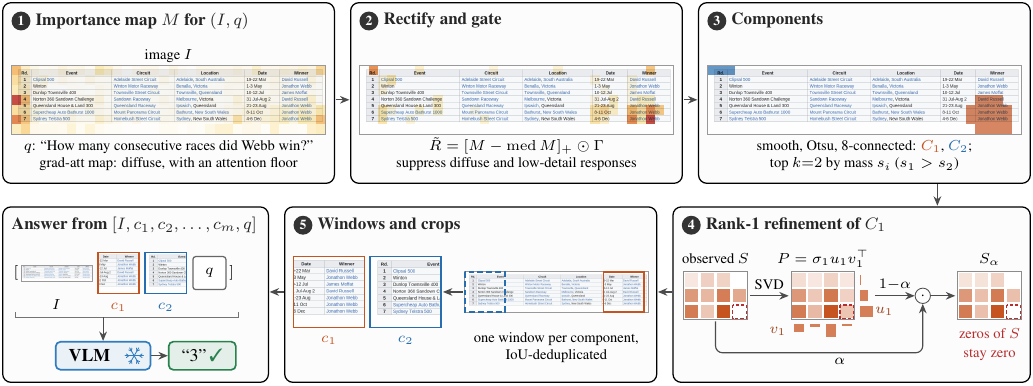}
  \caption{%
    \textbf{The CR1R pipeline.}
(1) Extract a question-conditioned importance map.
(2) Rectify and gate responses to suppress the diffuse
background and low-detail regions.
(3) Separate coherent components to guide crops toward
spatially distinct regions.
(4) Blend each component with its rank-1 approximation,
introducing a row-column prior while preserving
zero-valued responses for \(0<\alpha<1\).
(5) Select windows and filter overlaps to reduce
redundant views.
Stages 2--5 require no additional model calls;
the retained crops provide magnified detail alongside
the global image for final answering.
  }
  \label{fig:pipeline}
\end{figure*}
\section{Related Work}
\label{sec:related}
\noindent\textbf{Post-hoc Interventions}
Training-free evidence acquisition uses a frozen model's own signals to determine where to look. Building on gradient-based localization methods such as Grad-CAM~\cite{selvaraju2017gradcam}, ViCrop derives an importance map from attention and selects a window for closer inspection~\cite{zhang2025mllms}. FOCUS obtains localization cues from KV-cache representations~\cite{zhong2025focus}, while HAVC combines attention-head selection with spatial entropy and gradient sensitivity~\cite{xie2026havc}. These methods differ primarily in how they estimate visual importance.
Another line treats evidence acquisition as a sequence of decisions rather than a single selection. V*/SEAL combines region search with visual memory~\cite{wu2024vstar}; ZoomEye traverses an image hierarchy using regional confidence~\cite{shen2025zoomeye}; and DyFo explores externally proposed regions through Monte Carlo Tree Search~\cite{li2025dyfo}. Coarse-to-fine approaches such as TextCoT and Zoom-Refine instead prompt the model to localize and re-read relevant content~\cite{luan2024textcot,yu2025zoomrefine}. For charts, ChartAgent delegates visual subtasks to specialized tools~\cite{kaur2026chartagent}. CR1R addresses a different stage of this process: given an existing grounding signal, it organizes and structurally refines the spatial responses before converting them into crops.

\noindent\textbf{Train-time Adaptations}
Evidence access can also be improved through model design and domain-specific adaptation. Tiled and native-resolution encoders preserve visual detail at the input stage~\cite{liu2024llavanext,qwen2025qwen25vl}. To represent the relationships within documents and tables, LayoutLMv3 incorporates text geometry~\cite{huang2022layoutlmv3}, TableFormer models row-column relations~\cite{yang2022tableformer}, and DELTA recovers physical and logical structure~\cite{rajput2026tables}. These approaches make layout and structure explicit rather than relying on visual appearance alone.
Domain-specific supervision offers a complementary route. MMTab, ChartVerse, and CoReTab develop instruction-tuning or reasoning data for table and chart understanding~\cite{zheng2024multimodal,liu2026chartverse,nguyen2026coretab}, while Chart-RL and DiSCO use reinforcement learning or structure-aware alignment~\cite{bai2026chartrl,zhu2026decoupling}. Related systems target reliable numerical extraction or introduce auxiliary signals and tools~\cite{he2026chartextract,chen2024onechart,kwok2026tabqaworld}. Rather than changing model representations through training or requiring structured extraction, CR1R changes which visual regions are presented to a frozen backbone.

\noindent\textbf{Low-rank Factorization for Localization}
Our structural refinement draws motivation from foundational
work on factorization in visual understanding. Non-negative
matrix factorization yields parts-based
representations~\cite{lee1999learning}, while related methods
have used factorization to separate salient structure or localize
semantic regions~\cite{shen2012unified,collins2018deep}.
Although developed for different tasks, these works motivate
using low-dimensional structure to organize visual responses.
Eigen-CAM~\cite{banymuhammad2021eigencam} follows a related principle by extracting principal
components of learned features for visual
explanation, with subsequent
extensions to semantic
segmentation~\cite{chung2025segeigencam}.
CR1R adapts this motivation to question-conditioned evidence
selection. Rather than factorizing a feature representation,
it refines the spatial importance map within each retained
connected component. A non-negative best rank-1 approximation
is available from the leading singular
triplet~\cite{gillis2020nmf,biggs2008rankone}; geometrically
blending it with observed responses introduces a row-column
prior while preserving zero-valued support. The resulting map
guides crop selection rather than serving only as a visual
explanation.

%% file: sec/3_method.tex
\section{Component-wise Rank-1 Refinement}
\label{sec:method}

Given an image \(I\), a question \(q\), and a frozen
MLLM \(f_\theta\), CR1R selects complementary crops
\(c_1,\ldots,c_m\) for answering alongside the global
image, yielding \(f_\theta([I,c_1,\ldots,c_m,q])\).
The procedure starts from a question-conditioned
importance map \(M\in\mathbb{R}^{H\times W}\),
whose cells assign importance scores to corresponding
image regions on the visual-token grid.
As illustrated in \cref{fig:pipeline}, CR1R rectifies
and gates this map, separates connected components,
refines each with a rank-1 structural prior, and
selects crop windows before filtering overlaps.
Only map extraction and final answering involve
the MLLM; all intervening steps operate on the
spatial grid.
We use gradient-weighted attention by default and
also evaluate relative-attention and entropy-gradient
maps.
\subsection{Importance Map}
\label{sec:method:prelim}
We adopt ViCrop's gradient-weighted attention
map~\cite{zhang2025mllms}.
We weight attention to image tokens by the positive
gradients of the predicted first token's
log-probability, then average across heads and
reshape the result into \(M \in \mathbb{R}^{H\times W}\).
Computing \(M\) requires one forward and one backward
pass without ground-truth answers.
We omit answer-format instructions so that the final
question token occupies the attention read-out position.

\noindent Standard ViCrop converts the importance map into
a single crop using a multi-scale sliding window
and local contrast score~\cite{zhang2025mllms}.
We reuse this selection rule for each component after refinement. A single window must balance coverage against detail. Enlarging it can capture spatially separated evidence, but leaves less resolution for each region when the crop is re-encoded. CR1R instead assigns windows to separate components, allowing each region to receive a closer view.

\subsection{Rectify and Gate}
\label{sec:method:rectify}
The raw importance map can exhibit diffuse responses and
spurious peaks~\cite{zhang2025mllms}, as illustrated in
stage~1 of \cref{fig:pipeline}. We first suppress its background response by subtracting
the median and clipping negative values,
\(R=[M-\operatorname{median}(M)]_+\), where
\([\cdot]_+\) denotes element-wise clipping at zero.
This retains responses above the map's median while setting the remaining cells to zero.

\noindent We then apply an image-derived visual-support gate to
reduce responses over low-detail regions. Let
$E\in\mathbb{R}_{\geq 0}^{H\times W}$ denote local
high-frequency image energy pooled onto the visual-token
grid. We construct a binary ink mask
\(\Gamma[y,x]=\mathbb{1}\{E[y,x]>Q_\tau(E)\}\)
and obtain the gated map
\(\widetilde R=R\odot\Gamma\), where \(Q_\tau(E)\)
is the quantile computed over all grid cells and
\(\odot\) denotes element-wise multiplication.
The gate favors regions containing high-frequency
structure, such as text, chart marks, and table rules,
rather than treating every residual map response as
visually supported. It is enabled in the default
configuration but can be disabled by setting
$\Gamma\equiv 1$, since meaningful evidence, such as an
empty cell or a missing bar, need not contain visible ink.
We compute $E$ with the high-pass filter of
ViCrop~\cite{zhang2025mllms}, the median-filtered magnitude of the
image minus its Gaussian blur, and set $\tau=0.55$, which keeps the
top 45\% of cells.

\subsection{Connected-Component Decomposition}
\label{sec:method:components}
Next we organize the gated map \(\widetilde{R}\) into
spatially coherent candidate regions. Connected components
allow these regions to follow irregular response patterns,
rather than imposing a fixed window shape at this stage.
For charts and tables, such patterns may extend along a
bar, a row, or a group of neighboring cells.

\noindent To reduce sensitivity to cell-level fluctuations, we
identify component boundaries from the smoothed map
\(R_\sigma=g_\sigma * \widetilde{R}\), where \(g_\sigma\)
is a Gaussian kernel. We estimate an Otsu
threshold~\cite{otsu1979threshold} from the values of
\(R_\sigma\) at locations where \(\widetilde{R}>0\),
then group the thresholded cells using
8-connectivity~\cite{rosenfeld1970connectivity}.
Smoothing is used only to determine component boundaries:
we rank the resulting components using their accumulated
mass on the unsmoothed map,
\begin{equation}
s_i =
\sum_{(y,x)\in C_i}\widetilde{R}[y,x].
\label{eq:compscore}
\end{equation}
This score accounts for both response magnitude and
spatial extent, rather than relying on the strongest
cell alone. We discard components below a minimum area
and retain the top \(k\) components by \(s_i\) for
refinement.

\subsection{Rank-1 Refinement}
\label{sec:method:rank1}
Component decomposition separates candidate regions,
but their internal responses may remain uneven or noisy.
We therefore refine each component using a separable
structural prior motivated by the row--column
organization common in charts and
tables~\cite{huang2022layoutlmv3,yang2022tableformer,rajput2026tables}.
This prior combines a row profile and a column profile
to represent the component's dominant response pattern.

\noindent For each retained component \(C_i\), we mask the gated
map and restrict it to the component's bounding box
\(B_i\), obtaining
\(S_i=(\widetilde{R}\odot\mathbb{1}_{C_i})|_{B_i}\).
Masking excludes neighboring components that fall
within the same bounding box. We then compute
\(P_i=\sigma_{i,1}u_{i,1}v_{i,1}^{\top}\), the leading
singular term and best rank-1 approximation of \(S_i\)
in Frobenius
norm~\cite{eckart1936approximation,mirsky1960symmetric,golub2013matrix}.
Because \(S_i\) is nonnegative, its leading singular
vectors can be chosen so that \(P_i\) is also nonnegative.
The rank-1 approximation alone may assign positive
responses to gaps within an irregular component.
To retain the observed response support, we combine
\(S_i\) and \(P_i\) through a geometric blend:
\begin{equation}
S_{i,\alpha}
=
S_i^{\odot\alpha}\odot P_i^{\odot(1-\alpha)},
\qquad 0<\alpha<1,
\label{eq:blend}
\end{equation}
where \(\odot\) and superscript \(\odot\beta\) denote
element-wise multiplication and exponentiation,
respectively. We define the endpoints separately as
\(S_{i,0}=P_i\) and \(S_{i,1}=S_i\).
For \(0<\alpha<1\), any cell with zero observed
response remains zero, preventing the structural
prior from expanding the map's nonzero support.
Thus, \(\alpha\) balances the observed responses
against the separable prior; we use \(\alpha=0.5\)
by default.

\subsection{Multi-crop Prompting}
\label{sec:method:prompting}
 We embed each refined map \(S_{i,\alpha}\) into a
full-size zero canvas at its bounding box \(B_i\),
then apply the window-selection rule from
\cref{sec:method:prelim} to obtain one candidate crop
per component. To suppress redundant views, we process candidate
windows in descending order of the component score
\(s_i\) defined in \cref{eq:compscore}, rejecting any
whose intersection over union with an accepted
window exceeds a fixed threshold. This yields an input-dependent set of
\(m\leq k\) crops; if no component survives, we select
a single window from \(R\). The model then answers
from \([I,c_1,\ldots,c_m,q]\), with crops ordered by
component score. The global image preserves access
to context, while the crops provide additional
high-resolution views of candidate evidence.

%% file: sec/4_setup.tex
\section{Experimental Setup}
\label{sec:setup}

\begin{table*}[t]
  \centering
  \footnotesize
  \setlength{\tabcolsep}{5pt}
  \begin{tabular}{l cc cc cc cc}
    \toprule
    & \multicolumn{2}{c}{Qwen2.5-VL-3B~\cite{qwen2025qwen25vl}}
    & \multicolumn{2}{c}{Qwen2.5-VL-7B~\cite{qwen2025qwen25vl}}
    & \multicolumn{2}{c}{InternVL3.5-8B~\cite{wang2025internvl35}}
    & \multicolumn{2}{c}{LLaVA-1.5-7B~\cite{liu2024llava15}} \\
    \cmidrule(lr){2-3}\cmidrule(lr){4-5}\cmidrule(lr){6-7}\cmidrule(lr){8-9}
    Method                                                 & Charts            & Tables            & Charts            & Tables            & Charts            & Tables            & Charts            & Tables \\
    \midrule
    No crop (global only)                                  & 56.61             & 31.04             & 57.89             & 32.58             & 53.32             & 52.13             & 20.20             & 16.79 \\
    No crop, approx.\ matched tokens                       & 59.31             & 32.88             & 59.85             & 33.66             & 56.70             & 58.80             & --                & -- \\
    ViCrop rel-att~\cite{zhang2025mllms}                   & 56.62             & 32.89             & 56.67             & 32.82             & 57.65             & 60.50             & 21.72             & 17.36 \\
    ViCrop grad-att~\cite{zhang2025mllms}                  & 57.16             & 32.93             & 57.03             & 33.07             & 58.10             & 61.28             & 21.82             & 17.48 \\
    EGG~\cite{groepl2026egg}                               & 58.83             & 34.34             & 57.60             & 36.68             & 57.63             & 59.82             & 21.76             & 17.13 \\
    ZoomEye~\cite{shen2025zoomeye}                         & 55.87             & 33.73             & 54.70             & 32.00             & 55.59             & 56.81             & 19.86             & 16.71 \\
    FOCUS~\cite{zhong2025focus}                            & 54.43             & 33.44             & 53.10             & 31.22             & 54.33             & 55.92             & 18.25             & 16.02 \\
    \midrule
    ViCrop (shared-map)~\cite{zhang2025mllms}        & 56.73             & 32.82             & 55.76             & 32.44             & 56.08             & 57.38             & 20.96             & 17.33 \\
    ViCrop top-2 (shared map)~\cite{zhang2025mllms}        & 57.05             & 34.13             & 55.85             & 34.51             & \textbf{58.64}    & 63.90             & 20.60             & 17.40 \\
    \rowcolor{cvprblue!8}\textbf{CR1R (grad-att)} & 60.33             & 35.46             & \textbf{60.58}    & 36.97             & 57.12             & 61.40             & \textbf{22.48}    & \textbf{17.98} \\
    \rowcolor{cvprblue!8}\textbf{CR1R (rel-att)}      & 60.27             & 35.39             & 57.02             & 34.54             & 58.30             & 62.25             & 21.58             & 17.70             \\
    \rowcolor{cvprblue!8}\textbf{CR1R  (EGG)}          & \textbf{60.65}    & \textbf{35.72}    & 58.26             & \textbf{36.98}    & \underline{58.53} & \textbf{64.68}    & 21.07             & 17.56 \\
    \bottomrule
  \end{tabular}
  \caption{%
\textbf{Accuracy across backbones and grounding signals.}
Scores are unweighted macro accuracy (\%) over four
chart and six table benchmarks.
CR1R (grad-att) is our default configuration;
CR1R (rel-att) and CR1R (EGG) use relative-attention
and entropy-gradient maps, respectively.
ViCrop (shared-map) selects one window from the
same median-rectified grad-att map used by
default CR1R.
The upper block reports global-image controls and
existing methods; the lower block reports shared-map
controls and CR1R variants.
\textit{Default CR1R improves over global-only
inference in all eight backbone-domain settings,
while the alternative maps demonstrate its
applicability beyond the default grounding signal.}
Best scores are bold.
Dashes mark inapplicable controls (\cref{sec:setup})
  }
  \label{tab:main}
\end{table*}

\textbf{Datasets and Tasks.}
We evaluate on ten public benchmarks covering
single-panel and multi-subplot charts, flat tables,
and hierarchical headers.
The four chart benchmarks are
ChartQA~\cite{masry2022chartqa},
ChartQAPro~\cite{masry2025chartqapro},
CharXiv~\cite{wang2024charxiv}, and
RefChartQA~\cite{vogel2025refchartqa}.
The six table benchmarks are FinTabNetQA and VWTQ
from TableVQA-Bench~\cite{kim2024tablevqa},
HiTab~\cite{cheng2022hitab},
AIT-QA~\cite{katsis2022aitqa},
InfoTabS~\cite{gupta2020infotabs}, and
TabFact~\cite{chen2020tabfact}.
RefChartQA also annotates evidence boxes, which we use for the localization study on its
11,690 test questions, and its validation split selects the read-out layer. To test transfer
beyond charts and tables, we also evaluate on MME-RealWorld-Lite~\cite{zhang2025mmerealworld}
(1,919 questions, five real-world domains).

\noindent\textbf{Models and Comparisons.}
We evaluate four frozen MLLMs,
Qwen2.5-VL-3B and -7B~\cite{qwen2025qwen25vl},
InternVL3.5-8B~\cite{wang2025internvl35}, and
LLaVA-1.5-7B~\cite{liu2024llava15}.
Comparisons include global-image-only inference
(\emph{No crop}), ViCrop~\cite{zhang2025mllms}
with relative (\emph{rel-att}) and gradient-weighted
(\emph{grad-att}) attention,
EGG~\cite{groepl2026egg},
ZoomEye~\cite{shen2025zoomeye}, and
FOCUS~\cite{zhong2025focus}.
To isolate crop construction, the
\emph{ViCrop shared-map control} and
\emph{ViCrop top-2} select one or two windows
from the median-rectified grad-att map \(R\).
CR1R starts from the same map, then applies
visual-support gating, component decomposition,
and rank-1 blending before selecting crops.
In addition, CR1R on rel-att and entropy-gradient maps tests
compatibility with alternative grounding signals.

\noindent To distinguish targeted views from additional
visual tokens, an \emph{approximately matched-token}
control encodes the global image alone with about
as many tokens as CR1R's global image and crops
combined.
We raise Qwen's per-image cap or match InternVL's
number of 256-token tiles; LLaVA's fixed 576-token
encoding precludes this control
(dashes in \cref{tab:main}).
We also evaluate Qwen2.5-VL-3B at a 1024-token
per-image cap to test whether crops remain useful
at higher global resolution (\cref{tab:resolution}),
with achieved token counts reported in
\cref{tab:cost,tab:resolution}.

\noindent\textbf{Inference Protocol.}
We use greedy decoding with a maximum of 32 new
tokens during inference.
For crop-based methods, we provide the global image,
selected crops, and question in a single answer prompt.
We resize images to at most 1100 pixels on the long
side and encode each image or crop with at most
256 visual tokens (576 on LLaVA-1.5), unless
otherwise stated.
CR1R uses \(k=2\), \(\alpha=0.5\), and \(\sigma=1\)
across benchmarks and backbones, except in ablations.
We fix the attention layer before testing, following
ViCrop's published choice for Qwen2.5-VL-3B and
LLaVA-1.5-7B.
For the other backbones, we select the layer with
the highest rel-att attention ratio on 1,000
held-out RefChartQA validation questions.

\noindent\textbf{Metrics.}
We evaluate using relaxed
accuracy~\cite{masry2022chartqa} for ChartQA,
ChartQAPro, and RefChartQA; normalized match for
CharXiv, FinTabNetQA, and VWTQ; MMTab answer
matching~\cite{zheng2024multimodal} for HiTab and
AIT-QA; and verification-label match for InfoTabS
and TabFact.
Macro accuracy weights chart or table benchmarks
equally, visual-token counts include images
in the answer prompt, and runtime
includes grounding, crop processing, and answering.

%% file: sec/5_results.tex
\section{Results}
\label{sec:results}

\subsection{Downstream Answering Performance}

\label{sec:results:accuracy}

Across all four backbones, default CR1R improves chart
and table macro accuracy over global-only inference
(\cref{tab:main}), with table gains exceeding four
percentage points on both Qwen backbones and reaching
9.27 points on InternVL3.5-8B.
It also outperforms expanded-global controls with
approximately matched token budgets.
Using the same grounding map, CR1R exceeds single-window
selection in all eight backbone-domain settings and
top-2 selection in six, supporting the value of
component-wise processing beyond simply adding windows.
It further surpasses the evaluated ZoomEye and FOCUS
configurations across all backbones and both domains.

\noindent These benefits extend to different grounding signals.
CR1R on relative-attention and entropy-gradient maps
improves over the corresponding ViCrop and EGG
configurations in fourteen of sixteen comparisons.
On InternVL3.5-8B tables, the entropy-gradient
configuration gains 4.86 percentage points over EGG,
an approximately 8\% relative improvement.
This supports CR1R as a reusable map-to-crop procedure;
the EGG comparison evaluates retrieval configurations
rather than rank-1 blending alone.

\noindent We also examine CR1R alongside text-based
approaches on both Qwen backbones, using ChartQA and ChartQAPro for charts and all six table benchmarks. Text-only baselines answer without images from either EasyOCR~\cite{easyocr} output or a Markdown transcription generated by the same backbone in a separate call.
Within these experiments, CR1R exceeds OCR-only
macro accuracy by 27--32 percentage points on
charts and 10--12 on tables, and self-transcription
by 9.5--17.4 points on charts and 11--14 points
on tables.
Adding CR1R crops to DePlot-generated~\cite{liu2023deplot} text and the
global image yields the highest chart macro accuracy among the DePlot-based configurations in each run, supporting the complementary value of targeted views and extracted text.

\noindent To examine whether these benefits extend beyond chart and table QA, we evaluate CR1R on MME-RealWorld-Lite~\cite{zhang2025mmerealworld}.
Across its five domains, CR1R improves macro
accuracy over global-only inference by 2.9, 4.2,
and 6.1 percentage points on Qwen2.5-VL-3B,
Qwen2.5-VL-7B, and InternVL3.5-8B, respectively.
The gains extend to autonomous driving, monitoring, and remote sensing, suggesting that component-wise evidence selection remains useful beyond structured documents.
Full domain-level results appear in the
supplementary material.

\subsection{Alignment with Annotated Evidence}
\label{sec:results:localisation}

\begin{table}[t]
  \centering
  \footnotesize
  \setlength{\tabcolsep}{3.5pt}
  \begin{tabular}{llc>{\columncolor{cvprblue!8}}cc>{\columncolor{cvprblue!8}}c}
    \toprule
    & & \multicolumn{2}{c}{Attention ratio} & \multicolumn{2}{c}{Pointing hit (\%)} \\
    \cmidrule(lr){3-4}\cmidrule(lr){5-6}
    Backbone                                 & Map          & Raw  & \textbf{Refined} & Raw   & \textbf{Refined} \\
    \midrule
    Qwen2.5-VL-3B~\cite{qwen2025qwen25vl}    & Grad-att     & 1.06 & 1.25             & 6.27  & 10.31 \\
                                             & Rel-att      & 1.86 & 3.53             & 26.03 & 31.14 \\
                                             & Entropy-grad & 1.55 & 3.92             & 15.46 & 22.44 \\
    \midrule
    Qwen2.5-VL-7B~\cite{qwen2025qwen25vl}    & Grad-att     & 1.14 & 2.29             & 8.13  & 14.59 \\
                                             & Rel-att      & 4.59 & 8.57             & 39.32 & 52.95 \\
                                             & Entropy-grad & 1.65 & 4.51             & 19.80 & 25.87 \\
    \midrule
    InternVL3.5-8B~\cite{wang2025internvl35} & Grad-att     & 1.09 & 1.54             & 5.32  & 9.68 \\
                                             & Rel-att      & 4.06 & 9.64             & 40.06 & 53.64 \\
                                             & Entropy-grad & 1.56 & 4.04             & 14.53 & 23.93 \\
    \midrule
    LLaVA-1.5-7B~\cite{liu2024llava15}       & Grad-att     & 1.46 & 2.85             & 5.24  & 10.56 \\
    \bottomrule
  \end{tabular}
  \caption{%
  \textbf{Alignment with annotated evidence} on the 11,690 RefChartQA questions. Raw denotes the input map; Refined is the
element-wise maximum of CR1R's refined component maps.
Attention ratio measures evidence-region mass relative
to equally sized box placements; pointing hit measures
how often the map maximum falls inside an evidence box.
\textit{CR1R improves both metrics in all ten backbone--map pairings.}
  }
  \label{tab:loc}
\end{table}

Beyond answer accuracy, we examine whether CR1R's
processed importance maps align more closely with
the evidence boxes annotated in RefChartQA~\cite{vogel2025refchartqa}.
We compare the input maps with the combined refined
component maps on all 11,690 test questions using
two complementary metrics (\cref{tab:loc}): attention ratio~\cite{zhang2025mllms} measures map mass within evidence boxes relative to equally sized regions elsewhere, while pointing hit, the pointing-game criterion~\cite{zhang2016excitation}, measures how often the maximum-response cell falls inside an
evidence box.
CR1R improves both metrics in all ten evaluated
backbone-map pairings, strengthening both evidence
concentration and peak placement.
On InternVL3.5-8B, processing relative-attention maps
increases attention ratio to approximately 2.4 times
its original value and raises pointing hit by
13.58 percentage points.
For entropy-gradient maps, attention ratio increases
to more than 2.5 times its original value on each
of the three evaluated backbones.
These consistent improvements show that CR1R not
only accepts different grounding signals but also
improves their alignment with annotated evidence,
providing direct localization evidence alongside
the downstream accuracy gains in
\cref{sec:results:accuracy}.

\subsection{Accuracy--Cost Trade-offs}
\label{sec:results:cost}

CR1R's accuracy gains require modest additional latency
over shared-map single-window selection:
0.04--0.09 seconds per question across the Qwen and
InternVL settings (\cref{tab:cost}).
Against iterative grounding, attention-based CR1R
configurations offer stronger accuracy at lower cost.
Default CR1R exceeds EGG in both domains on both
Qwen backbones while reducing latency by approximately
40--50\%. On InternVL3.5-8B, CR1R with relative attention
likewise improves both domain averages while reducing
chart and table latency by approximately 53\% and 41\%.

\noindent
Entropy-gradient maps offer another useful operating
point. On InternVL tables, CR1R gains 4.86 percentage
points over EGG with only 0.06 additional seconds per
question and approximately 11\% fewer final-answer
visual tokens. Across all Qwen and InternVL settings,
this configuration improves accuracy while using
fewer final-answer visual tokens than EGG.

\noindent On LLaVA-1.5-7B, default CR1R achieves the highest
chart and table macro accuracy among the evaluated
methods while taking approximately 73--84\% less
time than ZoomEye and FOCUS. Although those systems
use fewer final-answer visual tokens, their additional
search operations increase end-to-end latency.
Together, these comparisons demonstrate favorable
accuracy--cost trade-offs across all four backbones
and show why token counts and runtime should be
considered jointly.

\begin{table*}[t]
  \centering
  \footnotesize
  \setlength{\tabcolsep}{2.4pt}
  \begin{tabular}{@{}l ccc ccc ccc ccc@{}}
    \toprule
    & \multicolumn{3}{c}{Qwen2.5-VL-3B~\cite{qwen2025qwen25vl}} & \multicolumn{3}{c}{Qwen2.5-VL-7B~\cite{qwen2025qwen25vl}}
    & \multicolumn{3}{c}{InternVL3.5-8B~\cite{wang2025internvl35}} & \multicolumn{3}{c}{LLaVA-1.5-7B~\cite{liu2024llava15}} \\
    \cmidrule(lr){2-4}\cmidrule(lr){5-7}\cmidrule(lr){8-10}\cmidrule(l){11-13}
    Method                                        & Acc.                        & Time             & Tok.             & Acc.                        & Time             & Tok.             & Acc.                        & Time             & Tok.             & Acc.                        & Time             & Tok. \\
                                                  & \scriptsize(C/T)            & \scriptsize(C/T) & \scriptsize(C/T) & \scriptsize(C/T)            & \scriptsize(C/T) & \scriptsize(C/T) & \scriptsize(C/T)            & \scriptsize(C/T) & \scriptsize(C/T) & \scriptsize(C/T)            & \scriptsize(C/T) & \scriptsize(C/T) \\
    \midrule
    No crop (global only)                         & 56.6/31.0                   & 0.14/0.46        & 240/232          & 57.9/32.6                   & 0.19/0.53        & 240/232          & 53.3/52.1                   & 0.18/0.53        & 256/256          & 20.2/16.8                   & 0.13/0.22        & 576/576 \\
    ViCrop rel-att~\cite{zhang2025mllms}          & 56.6/32.9                   & 0.64/0.94        & 314/303          & 56.7/32.8                   & 0.69/1.01        & 316/302          & 57.7/60.5                   & 0.64/1.01        & 512/512          & 21.7/17.4                   & 0.69/0.79        & 1152/1152 \\
    EGG~\cite{groepl2026egg}                      & 58.8/34.3                   & 1.27/1.62        & 398/369          & 57.6/36.7                   & 1.29/1.66        & 401/387          & 57.6/59.8                   & 1.46/1.83        & 757/755          & 21.8/17.1                   & 2.49/2.98        & 1724/1728 \\
    ZoomEye~\cite{shen2025zoomeye}                & 55.9/33.7                   & 4.60/4.20        & 240/232          & 54.7/32.0                   & 4.65/4.25        & 240/232          & 55.6/56.8                   & 4.70/4.30        & 256/256          & 19.9/16.7                   & 4.72/4.10        & 576/576 \\
    FOCUS~\cite{zhong2025focus}                   & 54.4/33.4                   & 2.85/3.30        & 240/232          & 53.1/31.2                   & 2.90/3.35        & 240/232          & 54.3/55.9                   & 2.95/3.40        & 256/256          & 18.3/16.0                   & 2.88/3.17        & 576/576 \\
    ViCrop (shared-map)~\cite{zhang2025mllms}     & 56.7/32.8                   & 0.58/0.87        & 319/297          & 55.8/32.4                   & 0.62/0.94        & 314/301          & 56.1/57.4                   & 0.61/0.97        & 512/512          & 21.0/17.3                   & 0.66/0.75        & 1152/1152 \\
    \midrule
    \rowcolor{cvprblue!8}\textbf{CR1R (grad-att)} & 60.3/35.5                   & 0.63/0.94        & 352/335          & \textbf{60.6}/\textbf{37.0} & 0.66/0.99        & 357/336          & 57.1/61.4                   & 0.67/1.06        & 696/681          & \textbf{22.5}/\textbf{18.0} & 0.75/0.86        & 1594/1609 \\
    \rowcolor{cvprblue!8}\textbf{CR1R (rel-att)}  & 60.3/35.4                   & 0.69/1.00        & 350/344          & 57.0/34.5                   & 0.73/1.07        & 338/326          & 58.3/62.3                   & 0.69/1.08        & 586/605          & 21.6/17.7                   & 0.77/0.87        & 1340/1400 \\
    \rowcolor{cvprblue!8}\textbf{CR1R (EGG)}      & \textbf{60.7}/\textbf{35.7} & 1.29/1.67        & 363/350          & 58.3/\textbf{37.0}          & 1.32/1.72        & 360/349          & \textbf{58.5}/\textbf{64.7} & 1.49/1.89        & 683/674          & 21.1/17.6                   & 2.30/2.75        & 1565/1585 \\
    \bottomrule
  \end{tabular}
  \caption{%
  \textbf{Accuracy--cost trade-offs} across four backbones. Each cell reports
  \textbf{C}harts\,/\,\textbf{T}ables: dataset-macro accuracy (\%), mean end-to-end seconds
  per question, and mean visual tokens in the final answer prompt (rounded). Timing includes
  all grounding, search, crop processing, and answer generation on an RTX~6000, with each
  method charged as if run alone. \textit{On every backbone, at least one CR1R configuration
  exceeds EGG in accuracy at lower latency, and on LLaVA, CR1R is both more accurate and
  much faster than search.} Best accuracy per backbone and domain is bold.%
  }
  \label{tab:cost}
\end{table*}

\begin{figure*}[t]
  \centering
  \includegraphics[width=\textwidth]{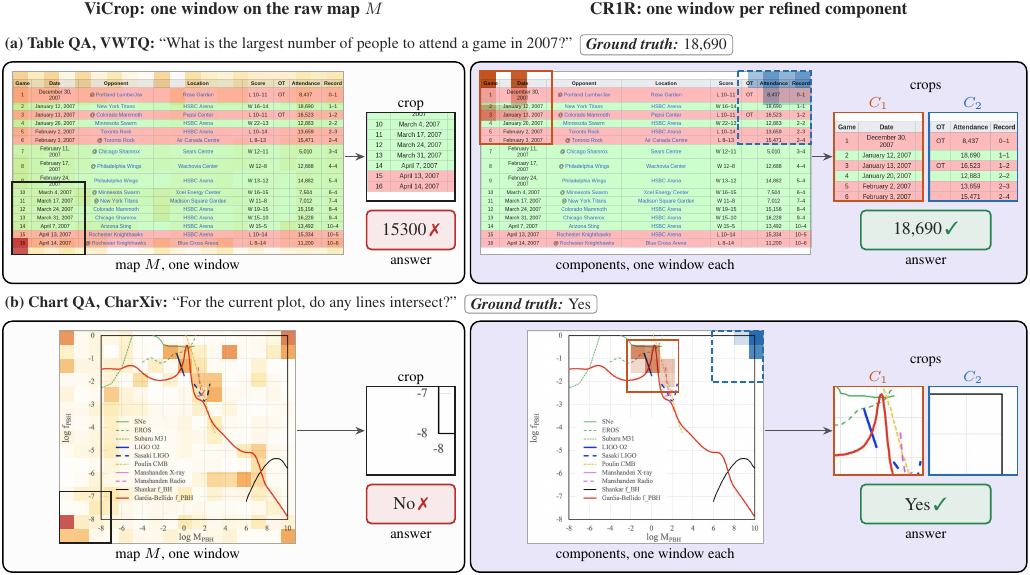}
  \caption{%
\textbf{Evidence selection in practice.}
Overlays show the maps used for crop selection.
(a) VWTQ~\cite{kim2024tablevqa}: CR1R (right) magnifies both
date and attendance regions, whereas ViCrop's (left) window
covers the dates, leaving attendance values outside
the crop.
(b) CharXiv~\cite{wang2024charxiv}: CR1R (right) selects the
curve-intersection region rather than a low-content corner.
Both methods retain the global image.
\textit{CR1R selects complementary table views and an informative chart crop, producing the correct answer in each example.}
  }
  \label{fig:qual}
\end{figure*}

\subsection{Evidence Selection in Practice}
\label{sec:qualitative}

The examples in \cref{fig:qual} show how crop selection
changes the detail available to the answering model.
Overlays depict ViCrop's raw gradient-weighted
attention map~\cite{zhang2025mllms} and CR1R's refined
component maps (\cref{sec:method:rank1}).
Both methods retain the global image but magnify
different regions.

\noindent In the VWTQ example~\cite{kim2024tablevqa},
finding the largest attendance in 2007 requires
matching dates with attendance figures in another
column. ViCrop magnifies the dates but excludes
the attendance values, whereas CR1R selects separate
crops covering both columns. The model then answers
correctly with 18,690 rather than 15,300.
This illustrates the value of component-wise selection
when answering requires reading separated evidence
together.

\noindent In the CharXiv example~\cite{wang2024charxiv},
the question asks whether the plotted curves intersect.
ViCrop selects a low-content corner, while CR1R
magnifies the intersection, changing the answer from
an incorrect ``No'' to the correct ``Yes.''
This behavior is consistent with the motivation for
visual-support gating (\cref{sec:method:rectify}),
although the example reflects the complete pipeline
rather than isolating one stage.
Together, these cases illustrate the practical benefits
underlying \cref{sec:results:accuracy,sec:results:localisation}:
magnifying complementary regions and making relevant
detail easier to inspect.

%% file: sec/6_ablations.tex
\section{Ablations and Analysis}
\label{sec:ablations}

In this section, we examine what drives CR1R’s gains and whether they persist at higher global resolution.

\noindent\textbf{Decomposition, Refinement, and Crop Count.}
\label{sec:ablations:components}
On a five-benchmark ablation suite,
\cref{tab:components} examines component decomposition,
rank-1 refinement, and crop count using the same
grad-att map.
We vary the maximum component count \(k\) and blend
weight \(\alpha\) in \cref{eq:blend}, where
\(\alpha=1\) retains the observed component and
\(\alpha=0\) uses only its rank-1 approximation.
\begin{itemize}
    \item Decomposition alone already helps.
    Two unrefined components improve chart and table
    macro accuracy over the single-window control
    on both backbones, allowing a second view to
    reach evidence outside the first window.

    \item On Qwen2.5-VL-3B, blending  raises
    chart accuracy from 69.7\% to 72.9\% and table
    accuracy from 34.6\% to 38.2\%.
    The rank-1 approximation alone performs similarly
    to unrefined components, suggesting that its value
    lies in guiding observed responses rather than
    replacing them.

    \item With blending enabled, a second component
    improves both domain averages on both backbones.
    A third slightly improves the Qwen2.5-VL-3B table
    average but lowers the others, motivating \(k=2\)
    as our default rather than assuming that more
    views are always better.
\end{itemize}
\begin{table}[t]
  \centering
  \footnotesize
  \setlength{\tabcolsep}{2.5pt}
  \begin{tabular}{@{}l cc cc cc@{}}
    \toprule
    & & & \multicolumn{2}{c}{Qwen-3B~\cite{qwen2025qwen25vl}}
          & \multicolumn{2}{c}{Qwen-7B~\cite{qwen2025qwen25vl}} \\
    \cmidrule(lr){4-5}\cmidrule(l){6-7}
    Setting                              & $k$ & $\alpha$ & Charts        & Tables        & Charts        & Tables \\
    \midrule
    No crop                              & --  & --       & 68.9          & 31.3          & 69.4          & 26.6 \\
    ViCrop shared-map control            & 1   & --       & 68.8          & 33.1          & 66.7          & 29.7 \\
    \midrule
    No refinement                        & 1   & 1        & 68.8          & 33.0          & 67.1          & 30.3 \\
    Rank-1 blend                         & 1   & 0.5      & 70.8          & 37.1          & 66.9          & 30.1 \\
    No refinement                        & 2   & 1        & 69.7          & 34.6          & 67.1          & 31.8 \\
    Rank-1 only                          & 2   & 0        & 69.3          & 34.0          & 67.3          & 32.1 \\
    Rank-1 blend                         & 3   & 0.5      & 72.5          & \textbf{38.6} & 67.8          & 32.1 \\
    \rowcolor{cvprblue!8} CR1R (default) & 2   & 0.5      & \textbf{72.9} & 38.2          & \textbf{71.9} & \textbf{33.3} \\
    \bottomrule
  \end{tabular}
  \caption{%
\textbf{Decomposition, refinement, and crop count.}
Macro accuracy (\%), equally averaged over ChartQA,
CharXiv, and RefChartQA (Charts), and VWTQ and HiTab
(Tables). Cropping variants share the same grad-att
map; \(k\) limits component count and \(\alpha\)
controls blending (\cref{eq:blend}).
Component-wise blending achieves the best averages
in all settings.
Column bests are bold; per-dataset results
are in the supplement.
  }
  \label{tab:components}
\end{table}

\noindent\textbf{Input Resolution and Visual-Token Allocation.}
\label{sec:ablations:resolution}
\Cref{tab:resolution} tests whether a larger token budget makes crops
redundant, using global-image controls given approximately as many
tokens as CR1R.
At 256 tokens, these controls improve table accuracy by 1.08-1.84
points, whereas CR1R improves it by 4.39-4.42, suggesting that where
visual tokens are placed matters as well as how many there are.
Raising the cap to 1024 improves every method and narrows CR1R's lead,
yet CR1R still exceeds global-only inference on charts (62.25 \vs 61.70)
and tables (38.30 \vs 36.06).
Targeted crops therefore complement higher global resolution.

\begin{table}[t]
  \centering
  \footnotesize
  \setlength{\tabcolsep}{4pt}
  \begin{tabular}{@{}l cc cc@{}}
    \toprule
    & \multicolumn{2}{c}{Charts} & \multicolumn{2}{c}{Tables} \\
    \cmidrule(lr){2-3}\cmidrule(l){4-5}
    Method                                          & Acc.           & Tokens & Acc.           & Tokens \\
    \midrule
    \multicolumn{5}{@{}l}{\emph{Qwen2.5-VL-3B~\cite{qwen2025qwen25vl}, 256 tokens per image}} \\
    No crop (global only)                           & 56.61          & 239.54 & 31.04          & 231.65 \\
    No crop, approx.\ matched tokens                & 59.31          & 331.92 & 32.88          & 307.73 \\
    ViCrop shared-map control~\cite{zhang2025mllms} & 56.73          & 319.08 & 32.82          & 296.71 \\
    \rowcolor{cvprblue!8}\textbf{CR1R}              & \textbf{60.33} & 352.08 & \textbf{35.46} & 335.31 \\
    \midrule
    \multicolumn{5}{@{}l}{\emph{Qwen2.5-VL-3B~\cite{qwen2025qwen25vl}, 1024 tokens per image}} \\
    No crop (global only)                           & 61.70          & 631.40 & 36.06          & 586.14 \\
    No crop, approx.\ matched tokens                & 61.87          & 639.39 & 36.27          & 593.52 \\
    ViCrop shared-map control~\cite{zhang2025mllms} & 61.65          & 712.32 & 38.01          & 650.77 \\
    \rowcolor{cvprblue!8}\textbf{CR1R}              & \textbf{62.25} & 752.72 & \textbf{38.30} & 688.31 \\
    \midrule
    \multicolumn{5}{@{}l}{\emph{Qwen2.5-VL-7B~\cite{qwen2025qwen25vl}, 256 tokens per image}} \\
    No crop (global only)                           & 57.89          & 239.54 & 32.58          & 231.65 \\
    No crop, approx.\ matched tokens                & 59.85          & 336.31 & 33.66          & 308.02 \\
    ViCrop shared-map control~\cite{zhang2025mllms} & 55.76          & 314.03 & 32.44          & 301.15 \\
    \rowcolor{cvprblue!8}\textbf{CR1R}              & \textbf{60.58} & 356.69 & \textbf{36.97} & 335.72 \\
    \bottomrule
  \end{tabular}
  \caption{%
  \textbf{Input resolution and visual-token allocation} on Qwen2.5-VL-3B (256 and 1024 tokens per
  image) and Qwen2.5-VL-7B (256 tokens per image). Macro accuracy (\%) and mean visual tokens in the
  final answer prompt. The
  expanded global image is given, per question, approximately as many visual tokens as CR1R uses in
  total. Best accuracy per block in bold.%
  }
  \label{tab:resolution}
\end{table}

\noindent\textbf{Processing-Stage Ablations.}
We examine each processing stage by replacing or
removing it while holding the remaining settings
fixed on Qwen2.5-VL-3B.
Full results, crop statistics, and available paired
comparisons using exact McNemar tests~\cite{mcnemar1947} appear in
the supplementary material.
\begin{itemize}
    \item Disabling the ink gate lowers RefChartQA
    accuracy by 1.96 percentage points while increasing
    cropped image area from 21.79\% to 24.40\%,
    supporting its role in selecting more focused views.

    \item Without smoothing (\(\sigma=0\)), mean crops
drop from 1.67 to 1.11 on RefChartQA, while accuracy
falls by 2.38 points on CharXiv and 3.47 on VWTQ.

    \item Replacing Otsu thresholding with a mean
    threshold lowers VWTQ accuracy by 2.80 points,
    whereas changing the connectivity rule has
    comparatively little effect.
\end{itemize}
Together, these findings support the stages as a
coherent preparation for refinement and cropping,
rather than establishing every default as
individually optimal.

%% file: sec/9_conclusion.tex
\section{Discussion and Conclusion}
\label{sec:conclusion}

CR1R shows that improving visual understanding involves
not only locating relevant evidence, but also organizing
it into views the model can use effectively.
By combining component-wise crop selection with a
rank-1 structural prior, it improves evidence alignment
and downstream answering across multiple backbones
and grounding signals without retraining or external
parsers. It can complement extracted text and
higher-resolution inputs rather than replace them,
while favorable accuracy--cost trade-offs offer a
practical alternative to more expensive visual search.
Although our main focus is chart and table QA,
the broader-domain results suggest that this approach
may also benefit other visually demanding tasks.
Its effectiveness still depends on the input grounding
map and how well the structural prior fits the evidence;
relevant regions can remain overlooked, and irregular
layouts may require different treatment.
These limitations motivate adaptive crop budgets,
more flexible structural priors, and closer study of
how selected evidence contributes to correct answers.
More broadly, this work identifies crop construction
as a useful direction for multimodal inference and
shows the value of helping existing models see
their inputs more effectively.

%% file: supp/supp_setup.tex
\setcounter{section}{0}
\setcounter{figure}{0}
\setcounter{table}{0}
\setcounter{equation}{0}
\renewcommand{\thesection}{S\arabic{section}}
\renewcommand{\thefigure}{S\arabic{figure}}
\renewcommand{\thetable}{S\arabic{table}}
\renewcommand{\theequation}{S\arabic{equation}}
\renewcommand{\theHsection}{S\arabic{section}}
\renewcommand{\theHfigure}{S\arabic{figure}}
\renewcommand{\theHtable}{S\arabic{table}}
\renewcommand{\theHequation}{S\arabic{equation}}
\raggedbottom

%% file: supp/supp_sections.tex
\input{supp/A_importance_map}

\input{supp/B_stage_details}

\input{supp/C_implementation}

\input{supp/E_results}

\input{supp/D_qualitative}

\input{supp/F_failures}

%% file: supp/A_importance_map.tex
\section{Importance Map and Region Selection}
\label{supp:sec:map}

This section gives the full definition of the importance map and the region-selection rule that
Sec.~3.1 of the main paper summarizes. Both are taken from
ViCrop~\cite{S:zhang2025mllms} with the single change noted at the end of
\cref{supp:sec:gradatt}; we restate them here so that the notation used by
Sec.~3.2 onwards is fully specified.

\subsection{Notation}
\label{supp:sec:notation}

An image $I$ of width $W_{\!I}$ and height $H_{\!I}$ pixels is paired with a question $q$. The
vision encoder splits $I$ into patches and projects groups of adjacent patches into the
embedding space of the language model, giving $HW$ image tokens on an $H\times W$ grid. Cell
$(y,x)$ of that grid covers a known rectangle of the image, of width $\Delta_x = W_{\!I}/W$ and
height $\Delta_y = H_{\!I}/H$. These
tokens occupy positions $o,\dots,o+HW-1$ of a sequence of length $T$, and the question follows
them, so position $T-1$ is where the first answer token is predicted.

\subsection{Gradient-weighted Attention}
\label{supp:sec:gradatt}

Let $z\in\mathbb{R}^{D}$ be the logits at position $T-1$ over a vocabulary of size $D$, and let
$t^{\star}=\arg\max_{t} z_{t}$ be the token emitted under greedy decoding. The decision score is
\begin{equation}
  v \;=\; \log \operatorname{softmax}(z)_{t^{\star}} .
  \label{eq:score}
\end{equation}
No ground-truth answer enters \cref{eq:score}, so it is available at inference time. Let
$A^{(\ell)}\in\mathbb{R}^{n_h\times T\times T}$ be the post-softmax attention of layer $\ell$
with $n_h$ heads. Weighting it by the rectified gradient of \cref{eq:score} gives
\begin{equation}
  \tilde{A}^{(\ell)} \;=\; A^{(\ell)} \odot
  \left[\frac{\partial v}{\partial A^{(\ell)}}\right]_{+},
  \qquad [w]_{+}=\max(0,w),
  \label{eq:gradatt}
\end{equation}
where $\odot$ is the elementwise product. Attention alone is a noisy measure of relevance; the
gradient rescales it by its effect on the decision, and the rectifier, following
Grad-CAM~\cite{S:selvaraju2017gradcam}, discards positions whose attention lowers the score of the
predicted token. The importance map is the row of $\tilde{A}^{(\ell)}$ at the answer position,
restricted to the image tokens, averaged over heads and arranged on the grid:
\begin{equation}
  M[y,x] \;=\; \frac{1}{n_h}\sum_{h=1}^{n_h}
  \tilde{A}^{(\ell)}_{h,\,T-1,\,o+yW+x},
  \qquad M \in \mathbb{R}^{H\times W}.
  \label{eq:map}
\end{equation}
Producing $M$ costs one forward and one backward pass, with no second prompt and no external
detector. The read-out layer $\ell$ is fixed in advance.

One detail differs from ViCrop~\cite{S:zhang2025mllms}. We compute $M$ from the question alone, since a trailing
answer-format instruction would occupy position $T-1$ and displace the question from it.

\subsection{Sliding-window Region Selection}
\label{supp:sec:selection}

Turning a map into a crop requires a location and a scale. Fix a base window size $b$ in pixels
and a set of scales $P=\{1,1.2,\dots,2\}$. A window of scale $\rho$ covers
\begin{equation}
  n_x^{\rho} = \left\lfloor \rho b / \Delta_x \right\rfloor,
  \qquad
  n_y^{\rho} = \left\lfloor \rho b / \Delta_y \right\rfloor
  \label{eq:winsize}
\end{equation}
grid cells and slides over the map with unit stride. Writing $\Sigma_{\rho}(i,j)$ for the
importance mass it encloses at position $(i,j)$, let $\Sigma^{\star}_{\rho}$ be its maximum over
positions and $\bar{\Sigma}_{\rho}$ the mean mass at the window positions adjacent to that
maximum. The scale is then chosen by the contrast criterion
\begin{equation}
  \rho^{\star} \;=\; \arg\max_{\rho\in P}\;
  \frac{\Sigma^{\star}_{\rho} - \bar{\Sigma}_{\rho}}{n_x^{\rho}\, n_y^{\rho}},
  \label{eq:contrast}
\end{equation}
and the crop is the square of side $\rho^{\star}b$ centered on the winning window. The numerator
measures how far the chosen window stands out from its neighborhood, and the denominator
converts this to a per-cell quantity so that scales are comparable. Small windows score poorly
because shifting them by one cell barely changes their content, and large windows score poorly
because background dilutes them.

\paragraph{Well-posedness.}
From \cref{eq:winsize}, a window is empty when a single grid cell covers more pixels than the
base window, since $n^{\rho}_{x}$ or $n^{\rho}_{y}$ is then zero and the criterion is undefined.
We enlarge $b$ to $\max(\Delta_x,\Delta_y)$ when this occurs, which happens for very large or
very elongated source images.

%% file: supp/B_stage_details.tex
\section{Stage Details}
\label{supp:sec:stages}

We specify the image-derived visual-support gate and
the thresholding procedure used in Secs.~3.2 and~3.3
of the main paper.

\subsection{Image Energy and Visual-Support Gating}
\label{supp:sec:edge}

The visual-support gate suppresses map responses over
regions with low high-frequency image energy.
This favors visible structure such as text, chart
marks, and table rules, rather than identifying
semantically empty regions.

Let $g_s$ be a Gaussian kernel of width $s$ pixels.
We compute a high-pass residual by subtracting the
blurred image from the image, take its magnitude
across color channels, and apply a median filter:
\begin{equation}
  e
  =
  \operatorname{med}_{\kappa}
  \left(
    \bigl\|I-g_s*I\bigr\|_2
  \right),
  \label{eq:edge}
\end{equation}
where $*$ denotes convolution and
$\operatorname{med}_{\kappa}$ denotes median
filtering with width $\kappa$.
The median filter reduces isolated spikes in the
residual magnitude.
These operations act in pixel space and are
distinct from importance-map smoothing in
Sec.~3.3, whose width $\sigma$ is measured in
grid cells.

We use the high-pass filter from the released
ViCrop implementation~\cite{S:zhang2025mllms},
retaining its default values for $s$ and $\kappa$.
Pooling $e$ onto the visual-token grid gives
per-cell energy $\bar e$.
We threshold this energy at its $\tau$-quantile
over all grid cells and apply the resulting
binary mask to the median-rectified map $R$:
\begin{equation}
  \begin{aligned}
    \Gamma[y,x]
      &= \mathbf{1}%
         \bigl[\bar e[y,x]>Q_{\tau}(\bar e)\bigr],\\
    \tilde R
      &= R\odot\Gamma,
  \end{aligned}
  \label{eq:gate}
\end{equation}
where $\odot$ denotes element-wise multiplication.
The default $\tau=0.55$ is listed in
\cref{tab:hyper}.
The strict inequality retains cells above the
quantile threshold; ties can reduce the retained
fraction below 45\%.

Quantile thresholding uses relative energy within
each image rather than a fixed absolute cutoff.
However, low image energy does not imply
irrelevance: an empty table cell or a missing bar
can itself provide evidence.
The gate is therefore a visual-support heuristic,
not a semantic foreground detector.

\subsection{Otsu Thresholding on Positive Support}
\label{supp:sec:otsu}

Section~3.3 determines component boundaries from
the Gaussian-smoothed gated map.
Otsu's criterion~\cite{S:otsu1979threshold}
selects a threshold that maximizes the
between-class variance:
\begin{equation}
  t^{\dagger}
  =
  \arg\max_t
  \omega_0(t)\,\omega_1(t)
  \bigl[\mu_0(t)-\mu_1(t)\bigr]^2,
  \label{eq:otsu}
\end{equation}
where $\omega_j(t)$ and $\mu_j(t)$ are the
proportion and mean of samples assigned to
class $j\in\{0,1\}$ by threshold $t$.
For a fixed sample set, maximizing between-class
variance is equivalent to minimizing within-class
variance, so the threshold is selected from the
map values rather than specified manually.

To estimate $t^{\dagger}$, we sample values from
the smoothed map only at locations where the
unsmoothed gated map is positive,
$\{\tilde R>0\}$.
This distinguishes the values used to estimate
the threshold from the support used to sample
them.

Median rectification sets at least half of the
original grid cells to zero, and gating can
increase this fraction.
Including these background locations in threshold
estimation can favor a split between background
and positive responses rather than separating
stronger and weaker responses within the retained
support.
Restricting the samples to $\{\tilde R>0\}$
reduces this influence.
The resulting threshold is applied to the smoothed
map before 8-connected grouping, as described in
Sec.~3.3.

%% file: supp/C_implementation.tex
\section{Implementation Details}
\label{supp:sec:impl}

\subsection{Hyper-parameters}
\label{supp:sec:hyper}

Unless otherwise stated, we use the same CR1R
processing settings across benchmarks and backbones
(\cref{tab:hyper}).
These defaults were fixed before the processing-stage
ablations in Sec.~6 of the main paper and were not
selected separately for each benchmark.
The attention read-out layer $\ell$ and base crop
window size $b$ depend on the backbone
(\cref{tab:backbones}).
The layer-selection protocol is described in
\cref{supp:sec:layers}.

\begin{table}[!htbp]
  \centering
  \footnotesize
  \setlength{\tabcolsep}{3pt}
  \begin{adjustbox}{max width=\columnwidth}
  \begin{tabular}{@{}llc@{}}
    \toprule
    Symbol
      & Setting
      & Default \\
    \midrule
    $k$
      & Maximum retained crops
      & 2 \\
    $\alpha$
      & Blend weight (Eq.~(2))
      & 0.5 \\
    $\sigma$
      & Map smoothing width (grid cells)
      & 1 \\
    ---
      & Min.\ area of a retained component (cells)
      & 2 \\
    $\tau_{\mathrm{IoU}}$
      & Max.\ IoU of a crop with an accepted crop
      & 0.6 \\
    $\tau$
      & Visual-support quantile
      & 0.55 \\
    $\ell$
      & Attention read-out layer
      & \cref{tab:backbones} \\
    $b$
      & Base crop window (pixels)
      & \cref{tab:backbones} \\
    \bottomrule
  \end{tabular}
  \end{adjustbox}
  \caption{%
    Default CR1R settings.
    Processing parameters are shared across benchmarks
    and backbones; $\ell$ and $b$ are backbone-specific.
    The visual-support gate retains cells strictly
    above the $\tau$-quantile of pooled image energy
    (\cref{eq:gate}), approximately the top 45\%
    at $\tau=0.55$, with fewer retained when values
    tie at the threshold.
    The inherited high-pass filter settings are
    described in \cref{supp:sec:edge}.%
  }
  \label{tab:hyper}
\end{table}

\subsection{Scoring Rules}
\label{supp:sec:scoring}

Each question receives a binary correctness score,
reported as 0 or 100.
Dataset accuracy is the mean of these scores.
The matching rules below specify our evaluation
rather than implying that every benchmark uses
the same official evaluator.

\paragraph{Relaxed accuracy.}
For ChartQA~\cite{S:masry2022chartqa},
ChartQAPro~\cite{S:masry2025chartqapro}, and
RefChartQA~\cite{S:vogel2025refchartqa}, a numeric
prediction is accepted within 5\% relative tolerance
of a numeric reference.
The evaluator also accepts normalized exact match
or containment of the normalized reference in the
prediction, with containment restricted to
references of at least two characters.
When multiple reference answers are available,
a match to any reference is sufficient.

\paragraph{Normalized match.}
For CharXiv~\cite{S:wang2024charxiv},
FinTabNetQA, and VWTQ~\cite{S:kim2024tablevqa},
we accept normalized exact match, containment of
the normalized reference in the prediction,
or numeric equality.
For CharXiv, this is an approximation to the
official GPT-4o-based grading
procedure~\cite{S:openai2024gpt4o}; it does not
capture all semantically correct paraphrases.

\paragraph{MMTab answer match.}
For HiTab~\cite{S:cheng2022hitab} and
AIT-QA~\cite{S:katsis2022aitqa}, we use the
MMTab matching procedure~\cite{S:zheng2024multimodal}.
The answer prompt requests JSON of the form
\texttt{\{"answer": ...\}}.
We extract the \texttt{answer} field when present
and otherwise use the raw generation.
For a single reference, numeric equality, exact
match, or containment is sufficient.
For a multi-answer reference, the predicted set
must contain all required answers.

\paragraph{Verification-label match.}
For InfoTabS~\cite{S:gupta2020infotabs} and
TabFact~\cite{S:chen2020tabfact}, we compare
verification classes rather than literal label
strings.
MMTab~\cite{S:zheng2024multimodal} expresses labels
using a vocabulary of approximately 25 synonyms,
such as \emph{entailed}, \emph{upheld}, and
\emph{conflicts with}, and specifies the applicable
label words in each item's prompt.
We map both prediction and reference to
\emph{entailed}, \emph{refuted}, or
\emph{not enough information}, handling negation
such as ``not supported'' $\to$ \emph{refuted},
and compare the resulting classes.

\paragraph{Aggregation and cost.}
Chart and table macro accuracy are unweighted
means over the benchmarks in the corresponding
evaluation suite.
Visual-token counts include only images in the
final answer prompt, not intermediate grounding
or search inputs.
They sum the global image and crops when these
are used, or count the selected view alone for
ZoomEye and FOCUS.

Runtime is measured in wall-clock seconds per
question and includes grounding, search where
applicable, crop processing, and answer generation.
Each method is charged for every importance map
it requires, even when that map is shared with
another method during evaluation.
Forward-pass counts exclude answer generation;
generation calls are reported separately.
Cost statistics are averaged per question unless
identified as medians.

\subsection{Inference Settings}
\label{supp:sec:inference}

We use the official Hugging Face releases of all
backbones (\cref{tab:backbones}), without parameter
updates, in bfloat16 with \texttt{transformers}
version 4.55.4.
Eager attention exposes the attention matrices
required by \cref{eq:gradatt}.
Final answers use greedy decoding with at most
32 new tokens.

\begin{table}[!htbp]
  \centering
  \footnotesize
  \setlength{\tabcolsep}{2.5pt}
  \renewcommand{\arraystretch}{1.1}
  \begin{adjustbox}{max width=\columnwidth}
  \begin{tabular}{@{}lcccc@{}}
    \toprule
    Backbone
      & \makecell{Input\\size}
      & \makecell{Map\\grid}
      & \makecell{$b$\\(px)}
      & $\ell$ \\
    \midrule
    Qwen2.5-VL-3B
      & Dynamic
      & $\leq256$ cells
      & 224
      & 22 \\
    Qwen2.5-VL-7B
      & Dynamic
      & $\leq256$ cells
      & 224
      & 22 \\
    InternVL3.5-8B
      & $448\times448$
      & $16\times16$
      & 448
      & 24 \\
    LLaVA-1.5-7B
      & $336\times336$
      & $24\times24$
      & 336
      & 14 \\
    \bottomrule
  \end{tabular}
  \end{adjustbox}
  \caption{%
    Default input and map settings for
    Qwen2.5-VL~\cite{S:qwen2025qwen25vl},
    InternVL3.5~\cite{S:wang2025internvl35}, and
    LLaVA-1.5~\cite{S:liu2024llava15}.
    Qwen uses dynamic resolution capped at
    256 visual tokens per image; InternVL and
    LLaVA use 256 and 576 tokens, respectively.
    The map grid is the visual-token grid,
    $b$ is the base window size for crop selection
    (\cref{supp:sec:selection}), and $\ell$ is the
    attention read-out layer (0-indexed).
    Higher-resolution experiments and matched-token
    controls modify the default image encoding
    as described in the text.%
  }
  \label{tab:backbones}
\end{table}

\paragraph{Image coordinates and preprocessing.}
We first downscale each source image, without
upscaling, so that its long side is at most
1100 pixels.
This image defines the global image and the
coordinate system for maps, boxes, and crops.
The global image and each extracted crop are
then processed according to the backbone's
image-encoding procedure.

Qwen2.5-VL~\cite{S:qwen2025qwen25vl} uses
aspect-ratio-preserving dynamic resolution,
with a default cap of 256 visual tokens per image,
following the Qwen setting of
ViCrop~\cite{S:zhang2025mllms}.
This corresponds to a processed-image pixel
budget of $256\cdot28\cdot28$.
Each map cell represents one visual token,
corresponding to a $28\times28$-pixel region
of the processed image, not necessarily of
the source image.
The higher-resolution experiment raises the
per-image cap to 1024 tokens.

InternVL3.5~\cite{S:wang2025internvl35} encodes
each image as one $448\times448$ tile, with
dynamic tiling disabled except in the
matched-token control.
Since ViCrop does not specify a base window
for this backbone, we set $b=448$, matching
the tile size.

For LLaVA-1.5~\cite{S:liu2024llava15}, we pad
each image to a square using the mean color
of its CLIP image encoder~\cite{S:radford2021clip}
before processing it at $336\times336$.
This preserves the sides of wide charts and
tables that would otherwise be removed by
center cropping.
Crops use the same padding procedure.

\paragraph{Answer inputs.}
CR1R, ViCrop, and EGG generate the final answer
from one prompt containing the global image,
the selected crops, and the question with its
answer instructions:
$[I,c_1,\ldots,c_m,q]$.
Each crop uses the same encoding procedure and
per-image token budget as the global image.
ZoomEye and FOCUS instead answer from their
selected view alone.
The No crop baseline and matched-token control
use only the global image.

\paragraph{Paired evaluation and shared computation.}
Within each experiment, methods are evaluated
on the same questions using the same backbone
and answer instructions.
They share the default global-image preprocessing,
except where the experimental condition explicitly
changes resolution or token allocation.
Methods requiring the same importance map reuse
a single computation, but the reported standalone
cost of each method includes that computation.

Paired statistical comparisons use matched
per-question correctness records where available.
Earlier comparisons without these records are
identified separately in the sensitivity results
and are not included in paired tests.

\subsection{Baseline Implementations and Controls}
\label{supp:sec:baselines}

\paragraph{EGG.}
We port EGG~\cite{S:groepl2026egg} from its released
code using the released defaults.
It computes an importance map as the $\ell_2$
norm of the gradient of next-token entropy
with respect to each visual-token embedding.
The map is smoothed with a Gaussian of width
1.5 grid cells, thresholded at the elbow of
its sorted values, and partitioned into
4-connected regions~\cite{S:rosenfeld1970connectivity}.
This smoothing width belongs to EGG and is
distinct from CR1R's $\sigma$ in
\cref{tab:hyper}.

EGG crops the two highest-saliency regions,
with aspect ratios limited to 3:1.
Refinement repeats on the current views until
EGG's spatial-entropy stopping criterion is met
or 15 steps have been completed.
The final answer prompt contains the global
image and the final two crops.

The released implementation supports only
LLaVA-1.5~\cite{S:liu2024llava15}.
For the other backbones, we apply the same
algorithm to their visual-token grids
(\cref{tab:backbones}).
The CR1R variant using an EGG input map refines
EGG's first-pass map computed on the global image.

\paragraph{ZoomEye.}
We port ZoomEye~\cite{S:shen2025zoomeye} from its
released code in local-input mode.
Its tree search divides each region into four
sub-patches.
We use a confidence bias of 0.2,
answering-confidence thresholds of $[0,0.6]$,
and a visual-cue threshold of 0.6.
Visual-cue extraction uses the in-context
examples from V$^{*}$~\cite{S:wu2024vstar}.
Sub-patches are 336 pixels on LLaVA-1.5 and
448 pixels on Qwen2.5-VL~\cite{S:qwen2025qwen25vl}
and InternVL3.5~\cite{S:wang2025internvl35}.

\paragraph{FOCUS.}
FOCUS~\cite{S:zhong2025focus} has no released code,
so we implement it from the paper.
Its object-relevance map uses value--value cosine
similarities from the read-out layer in
\cref{tab:backbones} through the final decoder
layer: 14--31 for LLaVA-1.5, 22--35 for
Qwen2.5-VL-3B, 22--27 for Qwen2.5-VL-7B,
and 24--35 for InternVL3.5-8B.

FOCUS places 30 anchors at least 3 grid cells
apart, grows regions from 3 to at most 5 cells,
and applies non-maximum suppression at IoU 0.3.
It re-ranks the top 8 regions by existence
confidence, continuing to additional candidates
if none is confirmed.
As specified by FOCUS, target objects are
extracted using ZoomEye's in-context prompts.

Both ZoomEye and FOCUS use one additional
generation call for visual-cue extraction.
They generate the final answer from the selected
view alone, encoded under the default per-image
token budget in \cref{tab:backbones}.

\paragraph{Approximately matched-token control.}
This control answers from the global image alone,
using approximately as many visual tokens as
CR1R uses for the global image and crops combined
on the same question.
For Qwen2.5-VL, we raise the per-image token cap.
For InternVL3.5, we use 2--3 tiles of
$448\times448$ pixels without a thumbnail,
rather than the default single tile.
Achieved token counts are reported alongside
accuracy because the matching is approximate.
This control is not applied to LLaVA-1.5,
whose image encoding is fixed at 576 tokens.

\subsection{Read-out Layer Selection}
\label{supp:sec:layers}

Gradient-weighted attention (grad-att) and
relative attention (rel-att) are read from a
single decoder layer $\ell$, fixed for each
backbone before test evaluation.
For Qwen2.5-VL-3B~\cite{S:qwen2025qwen25vl} and
LLaVA-1.5-7B~\cite{S:liu2024llava15}, we use
the layers published with
ViCrop~\cite{S:zhang2025mllms}.
For Qwen2.5-VL-7B and InternVL3.5-8B, we
select the layer on held-out validation data
using ViCrop's rel-att criterion.

\paragraph{Validation sample.}
Using a fixed random seed, we sample
1,000 questions from the
RefChartQA~\cite{S:vogel2025refchartqa}
validation split, each with at least one
annotated evidence box.
This split is disjoint from the test split
used in the main paper.
We also evaluate LLaVA-1.5-7B on this sample
as a check against its published layer,
rather than as an additional test-set
selection step.

\paragraph{Maps and alignment score.}
For each sampled question and decoder layer,
we compute three maps:
\begin{itemize}
  \item Raw attention: attention from the
    answer read-out position to image tokens,
    averaged over heads, using the question
    with its answer-format instruction.
  \item Relative attention: raw attention
    divided cell-wise by the corresponding
    attention map for the generic prompt
    ``\emph{Write a general description of
    the image.}''
  \item Gradient-weighted attention:
    CR1R's input map, computed without
    appended answer-format instructions as
    specified in \cref{supp:sec:gradatt}.
    Maps for all layers are obtained from
    one forward and one backward pass.
\end{itemize}

We score each map using ViCrop's attention
ratio~\cite{S:zhang2025mllms}.
For each evidence box, this is the map mass
inside the box divided by the mean mass over
all box placements of the same size on the
grid.
We average these ratios over the question's
evidence boxes.
A ratio of 1 indicates the same mass as the
average equally sized box placement.

\begin{figure*}[!tp]
  \centering
  \includegraphics[width=\textwidth]{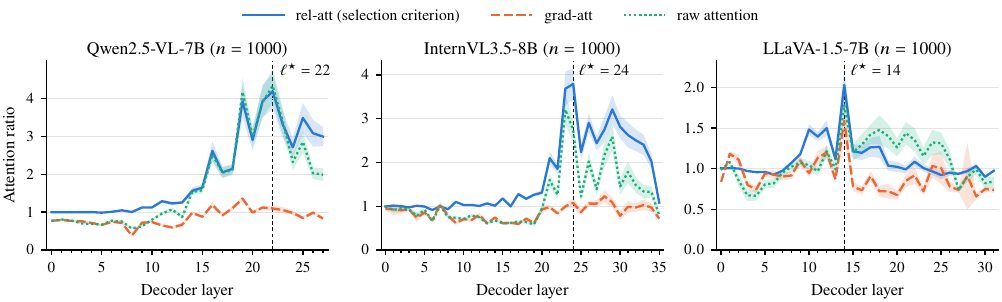}
  \caption{%
    Attention-ratio scores across decoder layers
    on 1,000 held-out
    RefChartQA~\cite{S:vogel2025refchartqa}
    validation questions, using the metric of
    ViCrop~\cite{S:zhang2025mllms}.
    Shaded bands show approximate 95\%
    confidence intervals for the mean
    ($\pm1.96\,\mathrm{SD}/\sqrt{n}$,
    $n=1000$).
    The dashed line marks the layer maximizing
    the mean rel-att ratio.
    This criterion selects the layer for
    Qwen2.5-VL-7B and InternVL3.5-8B and
    recovers the published layer for
    LLaVA-1.5-7B.%
  }
  \label{fig:supp_layers}
\end{figure*}

\paragraph{Selection rule.}
For the backbones requiring layer selection,
we choose $\ell^{\star}$ to maximize the
mean rel-att ratio over the 1,000 validation
questions.
Raw-attention and grad-att curves are reported
for comparison; their peaks do not determine
the selected layer.
\Cref{fig:supp_layers} shows the layer-wise
scores, and \cref{tab:supp_layers} reports
the peak layer for each map type and the
layer used in all experiments.
On LLaVA-1.5-7B, the rel-att criterion
recovers the published ViCrop layer.

\begin{table}[!htbp]
  \centering
  \footnotesize
  \setlength{\tabcolsep}{2.5pt}
  \begin{adjustbox}{max width=\columnwidth}
  \begin{tabular}{@{}lccccc@{}}
    \toprule
    Backbone
      & \makecell{Decoder\\layers}
      & \makecell{Rel-att\\peak}
      & \makecell{Grad-att\\peak}
      & \makecell{Raw-att\\peak}
      & \makecell{Layer\\used} \\
    \midrule
    Qwen2.5-VL-7B~\cite{S:qwen2025qwen25vl}
      & 28
      & 22
      & 19
      & 22
      & 22 \\
    InternVL3.5-8B~\cite{S:wang2025internvl35}
      & 36
      & 24
      & 28
      & 23
      & 24 \\
    LLaVA-1.5-7B~\cite{S:liu2024llava15}
      & 32
      & 14
      & 14
      & 14
      & 14 \\
    \bottomrule
  \end{tabular}
  \end{adjustbox}
  \caption{%
    Layer-wise validation peaks and attention
    read-out layers used in the experiments.
    Peak columns report the layer with the
    highest mean attention ratio for each map
    type in \cref{fig:supp_layers}; layer
    indices are 0-indexed.
    Qwen2.5-VL-7B and InternVL3.5-8B use
    the rel-att peak.
    LLaVA-1.5-7B uses its published
    ViCrop~\cite{S:zhang2025mllms} layer,
    which coincides with the validation peak.
    Qwen2.5-VL-3B uses the published layer
    listed in \cref{tab:backbones} and is
    not included in this sweep.%
  }
  \label{tab:supp_layers}
\end{table}

%% file: supp/E_results.tex
\section{Additional Results}
\label{supp:sec:results}

We report complete accuracy and cost comparisons, text-first baselines,
results beyond charts and tables, and additional ablations.
Unless noted otherwise, these results use the same runs and evaluation
protocol as the main paper (\cref{supp:sec:impl}).

\subsection{Full Accuracy and Cost}
\label{supp:sec:fullcost}

\Cref{tab:supp_cost_qwen3b,tab:supp_cost_qwen7b,tab:supp_cost_internvl8b,tab:supp_cost_llava7b}
report accuracy and inference cost for all methods on the four backbones,
separately for charts and tables.
Accuracy is the unweighted mean of benchmark accuracies within each domain.
We also report mean and median end-to-end runtime on an RTX~6000,
forward and backward passes, generation calls, and visual tokens in the
final answer prompt. Call and token counts are averaged per question;
visual-token counts are rounded. Forward-pass counts exclude generation.
Runtime includes every importance map required by a method, charging each
method as if it ran alone even when maps were shared during evaluation.
Fractional call counts reflect variation in the refinement steps of
EGG~\cite{S:groepl2026egg} and the search steps of
ZoomEye~\cite{S:shen2025zoomeye} and FOCUS~\cite{S:zhong2025focus}.

Default CR1R and the shared-map control each require one forward pass,
one backward pass, and one generation call. CR1R adds 0.04--0.09\,s per
question on Qwen2.5-VL and InternVL3.5, and 0.09--0.11\,s on LLaVA-1.5.
ZoomEye and FOCUS use fewer final-prompt image tokens because they answer
from a single selected view, but their searches require approximately
47--59 and 20--24 forward passes per question, respectively, plus an
additional generation call. Their total runtimes are 2.85--4.72\,s per
question. Thus, final-prompt token counts alone do not capture search cost.

\begin{table*}[!tp]
  \centering
  \footnotesize
  \setlength{\tabcolsep}{3pt}
  \begin{adjustbox}{max width=\textwidth}
\begin{tabular}{@{}lrrrrrrr@{}}
    \toprule
    Method                                                                  & \makecell{Macro acc.\\(\%)} & \makecell{Time / q.\\mean (s)} & \makecell{Time / q.\\median (s)} & \makecell{Forward\\passes} & \makecell{Backward\\passes} & \makecell{Generation\\calls} & \makecell{Visual\\tokens} \\
    \midrule
    \multicolumn{8}{@{}l}{\emph{Charts}} \\
    No crop                                                                 & 56.61                    & \textbf{0.14}                  & \textbf{0.12}                    & 0.00                       & 0.00                        & 1.00                       & \textbf{240} \\
    ViCrop rel-att~\cite{S:zhang2025mllms}                                    & 56.62                    & 0.64                           & 0.63                             & 2.00                       & 0.00                        & 1.00                       & 314 \\
    ViCrop grad-att~\cite{S:zhang2025mllms}                                   & 57.16                    & 0.58                           & 0.57                             & 1.00                       & 1.00                        & 1.00                       & 317 \\
    ViCrop shared map~\cite{S:zhang2025mllms}                                 & 56.73                    & 0.58                           & 0.57                             & 1.00                       & 1.00                        & 1.00                       & 319 \\
    ViCrop top-2~\cite{S:zhang2025mllms}                                      & 57.05                    & 0.59                           & 0.58                             & 1.00                       & 1.00                        & 1.00                       & 397 \\
    \rowcolor{cvprblue!8}\textbf{CR1R}                                      & 60.33                    & 0.63                           & 0.62                             & 1.00                       & 1.00                        & 1.00                       & 352 \\
    \rowcolor{cvprblue!8}\textbf{CR1R on rel-att map~\cite{S:zhang2025mllms}} & 60.27                    & 0.69                           & 0.68                             & 2.00                       & 0.00                        & 1.00                       & 350 \\
    EGG~\cite{S:groepl2026egg}                                                & 58.83                    & 1.27                           & 1.13                             & 2.30                       & 2.30                        & 1.00                       & 398 \\
    \rowcolor{cvprblue!8}\textbf{CR1R on EGG map~\cite{S:groepl2026egg}}      & \textbf{60.65}           & 1.29                           & 1.16                             & 2.30                       & 2.30                        & 1.00                       & 363 \\
    ZoomEye~\cite{S:shen2025zoomeye}                                          & 55.87                    & 4.60                           & 4.12                             & 55.10                      & 0.00                        & 2.00                       & \textbf{240} \\
    FOCUS~\cite{S:zhong2025focus}                                             & 54.43                    & 2.85                           & 2.95                             & 20.00                      & 0.00                        & 2.00                       & \textbf{240} \\
    No crop, matched tokens                                                 & 59.31                    & 0.15                           & 0.14                             & 0.00                       & 0.00                        & 1.00                       & 332 \\
    \midrule
    \multicolumn{8}{@{}l}{\emph{Tables}} \\
    No crop                                                                 & 31.04                    & \textbf{0.46}                  & \textbf{0.52}                    & 0.00                       & 0.00                        & 1.00                       & \textbf{232} \\
    ViCrop rel-att~\cite{S:zhang2025mllms}                                    & 32.89                    & 0.94                           & 1.01                             & 2.00                       & 0.00                        & 1.00                       & 303 \\
    ViCrop grad-att~\cite{S:zhang2025mllms}                                   & 32.93                    & 0.87                           & 0.94                             & 1.00                       & 1.00                        & 1.00                       & 300 \\
    ViCrop shared map~\cite{S:zhang2025mllms}                                 & 32.82                    & 0.87                           & 0.95                             & 1.00                       & 1.00                        & 1.00                       & 297 \\
    ViCrop top-2~\cite{S:zhang2025mllms}                                      & 34.13                    & 0.88                           & 0.96                             & 1.00                       & 1.00                        & 1.00                       & 365 \\
    \rowcolor{cvprblue!8}\textbf{CR1R}                                      & 35.46                    & 0.94                           & 1.01                             & 1.00                       & 1.00                        & 1.00                       & 335 \\
    \rowcolor{cvprblue!8}\textbf{CR1R on rel-att map~\cite{S:zhang2025mllms}} & 35.39                    & 1.00                           & 1.08                             & 2.00                       & 0.00                        & 1.00                       & 344 \\
    EGG~\cite{S:groepl2026egg}                                                & 34.34                    & 1.62                           & 1.47                             & 2.52                       & 2.52                        & 1.00                       & 369 \\
    \rowcolor{cvprblue!8}\textbf{CR1R on EGG map~\cite{S:groepl2026egg}}      & \textbf{35.72}           & 1.67                           & 1.52                             & 2.52                       & 2.52                        & 1.00                       & 350 \\
    ZoomEye~\cite{S:shen2025zoomeye}                                          & 33.73                    & 4.20                           & 3.60                             & 50.05                      & 0.00                        & 2.00                       & \textbf{232} \\
    FOCUS~\cite{S:zhong2025focus}                                             & 33.44                    & 3.30                           & 3.26                             & 23.60                      & 0.00                        & 2.00                       & \textbf{232} \\
    No crop, matched tokens                                                 & 32.88                    & \textbf{0.46}                  & 0.53                             & 0.00                       & 0.00                        & 1.00                       & 308 \\
    \bottomrule
  \end{tabular}
\end{adjustbox}
  \caption{Accuracy and cost on Qwen2.5-VL-3B~\cite{S:qwen2025qwen25vl}, macro accuracy (\%) and per-question inference cost. Bold marks the highest accuracy and lowest mean runtime, median runtime, and visual-token count within each domain. Rel-att/EGG map: CR1R's input map.}
  \label{tab:supp_cost_qwen3b}
\end{table*}

\begin{table*}[!tp]
  \centering
  \footnotesize
  \setlength{\tabcolsep}{3pt}
  \begin{adjustbox}{max width=\textwidth}
\begin{tabular}{@{}lrrrrrrr@{}}
    \toprule
    Method                                                                  & \makecell{Macro acc.\\(\%)} & \makecell{Time / q.\\mean (s)} & \makecell{Time / q.\\median (s)} & \makecell{Forward\\passes} & \makecell{Backward\\passes} & \makecell{Generation\\calls} & \makecell{Visual\\tokens} \\
    \midrule
    \multicolumn{8}{@{}l}{\emph{Charts}} \\
    No crop                                                                 & 57.89                    & \textbf{0.19}                  & \textbf{0.15}                    & 0.00                       & 0.00                        & 1.00                       & \textbf{240} \\
    ViCrop rel-att~\cite{S:zhang2025mllms}                                    & 56.67                    & 0.69                           & 0.65                             & 2.00                       & 0.00                        & 1.00                       & 316 \\
    ViCrop grad-att~\cite{S:zhang2025mllms}                                   & 57.03                    & 0.62                           & 0.58                             & 1.00                       & 1.00                        & 1.00                       & 319 \\
    ViCrop shared map~\cite{S:zhang2025mllms}                                 & 55.76                    & 0.62                           & 0.58                             & 1.00                       & 1.00                        & 1.00                       & 314 \\
    ViCrop top-2~\cite{S:zhang2025mllms}                                      & 55.85                    & 0.62                           & 0.58                             & 1.00                       & 1.00                        & 1.00                       & 389 \\
    \rowcolor{cvprblue!8}\textbf{CR1R}                                      & \textbf{60.58}           & 0.66                           & 0.62                             & 1.00                       & 1.00                        & 1.00                       & 357 \\
    \rowcolor{cvprblue!8}\textbf{CR1R on rel-att map~\cite{S:zhang2025mllms}} & 57.02                    & 0.73                           & 0.69                             & 2.00                       & 0.00                        & 1.00                       & 338 \\
    EGG~\cite{S:groepl2026egg}                                                & 57.60                    & 1.29                           & 1.14                             & 2.27                       & 2.27                        & 1.00                       & 401 \\
    \rowcolor{cvprblue!8}\textbf{CR1R on EGG map~\cite{S:groepl2026egg}}      & 58.26                    & 1.32                           & 1.17                             & 2.27                       & 2.27                        & 1.00                       & 360 \\
    ZoomEye~\cite{S:shen2025zoomeye}                                          & 54.70                    & 4.65                           & 4.14                             & 54.30                      & 0.00                        & 2.00                       & \textbf{240} \\
    FOCUS~\cite{S:zhong2025focus}                                             & 53.10                    & 2.90                           & 2.96                             & 19.60                      & 0.00                        & 2.00                       & \textbf{240} \\
    No crop, matched tokens                                                 & 59.85                    & 0.20                           & 0.16                             & 0.00                       & 0.00                        & 1.00                       & 336 \\
    \midrule
    \multicolumn{8}{@{}l}{\emph{Tables}} \\
    No crop                                                                 & 32.58                    & \textbf{0.53}                  & \textbf{0.58}                    & 0.00                       & 0.00                        & 1.00                       & \textbf{232} \\
    ViCrop rel-att~\cite{S:zhang2025mllms}                                    & 32.82                    & 1.01                           & 1.09                             & 2.00                       & 0.00                        & 1.00                       & 302 \\
    ViCrop grad-att~\cite{S:zhang2025mllms}                                   & 33.07                    & 0.94                           & 1.02                             & 1.00                       & 1.00                        & 1.00                       & 302 \\
    ViCrop shared map~\cite{S:zhang2025mllms}                                 & 32.44                    & 0.94                           & 1.02                             & 1.00                       & 1.00                        & 1.00                       & 301 \\
    ViCrop top-2~\cite{S:zhang2025mllms}                                      & 34.51                    & 0.93                           & 1.03                             & 1.00                       & 1.00                        & 1.00                       & 372 \\
    \rowcolor{cvprblue!8}\textbf{CR1R}                                      & 36.97                    & 0.99                           & 1.08                             & 1.00                       & 1.00                        & 1.00                       & 336 \\
    \rowcolor{cvprblue!8}\textbf{CR1R on rel-att map~\cite{S:zhang2025mllms}} & 34.54                    & 1.07                           & 1.15                             & 2.00                       & 0.00                        & 1.00                       & 326 \\
    EGG~\cite{S:groepl2026egg}                                                & 36.68                    & 1.66                           & 1.57                             & 2.38                       & 2.38                        & 1.00                       & 387 \\
    \rowcolor{cvprblue!8}\textbf{CR1R on EGG map~\cite{S:groepl2026egg}}      & \textbf{36.98}           & 1.72                           & 1.63                             & 2.38                       & 2.38                        & 1.00                       & 349 \\
    ZoomEye~\cite{S:shen2025zoomeye}                                          & 32.00                    & 4.25                           & 3.65                             & 49.50                      & 0.00                        & 2.00                       & \textbf{232} \\
    FOCUS~\cite{S:zhong2025focus}                                             & 31.22                    & 3.35                           & 3.30                             & 23.15                      & 0.00                        & 2.00                       & \textbf{232} \\
    No crop, matched tokens                                                 & 33.66                    & 0.54                           & 0.59                             & 0.00                       & 0.00                        & 1.00                       & 308 \\
    \bottomrule
  \end{tabular}
\end{adjustbox}
  \caption{Accuracy and cost on Qwen2.5-VL-7B~\cite{S:qwen2025qwen25vl}, macro accuracy (\%) and per-question inference cost. Bold marks the highest accuracy and lowest mean runtime, median runtime, and visual-token count within each domain. Rel-att/EGG map: CR1R's input map.}
  \label{tab:supp_cost_qwen7b}
\end{table*}

\begin{table*}[!tp]
  \centering
  \footnotesize
  \setlength{\tabcolsep}{3pt}
  \begin{adjustbox}{max width=\textwidth}
\begin{tabular}{@{}lrrrrrrr@{}}
    \toprule
    Method                                                                  & \makecell{Macro acc.\\(\%)} & \makecell{Time / q.\\mean (s)} & \makecell{Time / q.\\median (s)} & \makecell{Forward\\passes} & \makecell{Backward\\passes} & \makecell{Generation\\calls} & \makecell{Visual\\tokens} \\
    \midrule
    \multicolumn{8}{@{}l}{\emph{Charts}} \\
    No crop                                                                 & 53.32                    & \textbf{0.18}                  & \textbf{0.12}                    & 0.00                       & 0.00                        & 1.00                       & \textbf{256} \\
    ViCrop rel-att~\cite{S:zhang2025mllms}                                    & 57.65                    & 0.64                           & 0.59                             & 2.00                       & 0.00                        & 1.00                       & 512 \\
    ViCrop grad-att~\cite{S:zhang2025mllms}                                   & 58.10                    & 0.61                           & 0.56                             & 1.00                       & 1.00                        & 1.00                       & 512 \\
    ViCrop shared map~\cite{S:zhang2025mllms}                                 & 56.08                    & 0.61                           & 0.56                             & 1.00                       & 1.00                        & 1.00                       & 512 \\
    ViCrop top-2~\cite{S:zhang2025mllms}                                      & \textbf{58.64}           & 0.63                           & 0.57                             & 1.00                       & 1.00                        & 1.00                       & 749 \\
    \rowcolor{cvprblue!8}\textbf{CR1R}                                      & 57.12                    & 0.67                           & 0.61                             & 1.00                       & 1.00                        & 1.00                       & 696 \\
    \rowcolor{cvprblue!8}\textbf{CR1R on rel-att map~\cite{S:zhang2025mllms}} & 58.30                    & 0.69                           & 0.63                             & 2.00                       & 0.00                        & 1.00                       & 586 \\
    EGG~\cite{S:groepl2026egg}                                                & 57.63                    & 1.46                           & 1.20                             & 2.43                       & 2.43                        & 1.00                       & 757 \\
    \rowcolor{cvprblue!8}\textbf{CR1R on EGG map~\cite{S:groepl2026egg}}      & 58.53                    & 1.49                           & 1.23                             & 2.43                       & 2.43                        & 1.00                       & 683 \\
    ZoomEye~\cite{S:shen2025zoomeye}                                          & 55.59                    & 4.70                           & 4.20                             & 55.40                      & 0.00                        & 2.00                       & \textbf{256} \\
    FOCUS~\cite{S:zhong2025focus}                                             & 54.33                    & 2.95                           & 2.99                             & 20.53                      & 0.00                        & 2.00                       & \textbf{256} \\
    No crop, matched tokens                                                 & 56.70                    & 0.20                           & 0.18                             & 0.00                       & 0.00                        & 1.00                       & 676 \\
    \midrule
    \multicolumn{8}{@{}l}{\emph{Tables}} \\
    No crop                                                                 & 52.13                    & \textbf{0.53}                  & \textbf{0.57}                    & 0.00                       & 0.00                        & 1.00                       & \textbf{256} \\
    ViCrop rel-att~\cite{S:zhang2025mllms}                                    & 60.50                    & 1.01                           & 1.04                             & 2.00                       & 0.00                        & 1.00                       & 512 \\
    ViCrop grad-att~\cite{S:zhang2025mllms}                                   & 61.28                    & 0.97                           & 1.01                             & 1.00                       & 1.00                        & 1.00                       & 512 \\
    ViCrop shared map~\cite{S:zhang2025mllms}                                 & 57.38                    & 0.97                           & 1.01                             & 1.00                       & 1.00                        & 1.00                       & 512 \\
    ViCrop top-2~\cite{S:zhang2025mllms}                                      & 63.90                    & 1.00                           & 1.03                             & 1.00                       & 1.00                        & 1.00                       & 763 \\
    \rowcolor{cvprblue!8}\textbf{CR1R}                                      & 61.40                    & 1.06                           & 1.09                             & 1.00                       & 1.00                        & 1.00                       & 681 \\
    \rowcolor{cvprblue!8}\textbf{CR1R on rel-att map~\cite{S:zhang2025mllms}} & 62.25                    & 1.08                           & 1.11                             & 2.00                       & 0.00                        & 1.00                       & 605 \\
    EGG~\cite{S:groepl2026egg}                                                & 59.82                    & 1.83                           & 1.66                             & 2.45                       & 2.45                        & 1.00                       & 755 \\
    \rowcolor{cvprblue!8}\textbf{CR1R on EGG map~\cite{S:groepl2026egg}}      & \textbf{64.68}           & 1.89                           & 1.72                             & 2.45                       & 2.45                        & 1.00                       & 674 \\
    ZoomEye~\cite{S:shen2025zoomeye}                                          & 56.81                    & 4.30                           & 3.69                             & 50.40                      & 0.00                        & 2.00                       & \textbf{256} \\
    FOCUS~\cite{S:zhong2025focus}                                             & 55.92                    & 3.40                           & 3.33                             & 23.84                      & 0.00                        & 2.00                       & \textbf{256} \\
    No crop, matched tokens                                                 & 58.80                    & 0.60                           & 0.58                             & 0.00                       & 0.00                        & 1.00                       & 654 \\
    \bottomrule
  \end{tabular}
\end{adjustbox}
  \caption{Accuracy and cost on InternVL3.5-8B~\cite{S:wang2025internvl35}, macro accuracy (\%) and per-question inference cost. Bold marks the highest accuracy and lowest mean runtime, median runtime, and visual-token count within each domain. Rel-att/EGG map: CR1R's input map.}
  \label{tab:supp_cost_internvl8b}
\end{table*}

\begin{table*}[!tp]
  \centering
  \footnotesize
  \setlength{\tabcolsep}{3pt}
  \begin{adjustbox}{max width=\textwidth}
\begin{tabular}{@{}lrrrrrrr@{}}
    \toprule
    Method                                                                  & \makecell{Macro acc.\\(\%)} & \makecell{Time / q.\\mean (s)} & \makecell{Time / q.\\median (s)} & \makecell{Forward\\passes} & \makecell{Backward\\passes} & \makecell{Generation\\calls} & \makecell{Visual\\tokens} \\
    \midrule
    \multicolumn{8}{@{}l}{\emph{Charts}} \\
    No crop                                                                 & 20.20                    & \textbf{0.13}                  & \textbf{0.13}                    & 0.00                       & 0.00                        & 1.00                       & \textbf{576} \\
    ViCrop rel-att~\cite{S:zhang2025mllms}                                    & 21.72                    & 0.69                           & 0.68                             & 2.00                       & 0.00                        & 1.00                       & 1152 \\
    ViCrop grad-att~\cite{S:zhang2025mllms}                                   & 21.82                    & 0.66                           & 0.66                             & 1.00                       & 1.00                        & 1.00                       & 1152 \\
    ViCrop shared map~\cite{S:zhang2025mllms}                                 & 20.96                    & 0.66                           & 0.66                             & 1.00                       & 1.00                        & 1.00                       & 1152 \\
    ViCrop top-2~\cite{S:zhang2025mllms}                                      & 20.60                    & 0.74                           & 0.74                             & 1.00                       & 1.00                        & 1.00                       & 1712 \\
    \rowcolor{cvprblue!8}\textbf{CR1R}                                      & \textbf{22.48}           & 0.75                           & 0.75                             & 1.00                       & 1.00                        & 1.00                       & 1594 \\
    \rowcolor{cvprblue!8}\textbf{CR1R on rel-att map~\cite{S:zhang2025mllms}} & 21.58                    & 0.77                           & 0.76                             & 2.00                       & 0.00                        & 1.00                       & 1340 \\
    EGG~\cite{S:groepl2026egg}                                                & 21.76                    & 2.49                           & 2.48                             & 2.98                       & 2.98                        & 1.00                       & 1724 \\
    \rowcolor{cvprblue!8}\textbf{CR1R on EGG map~\cite{S:groepl2026egg}}      & 21.07                    & 2.30                           & 2.25                             & 2.98                       & 2.98                        & 1.00                       & 1565 \\
    ZoomEye~\cite{S:shen2025zoomeye}                                          & 19.86                    & 4.72                           & 4.19                             & 58.55                      & 0.00                        & 2.00                       & \textbf{576} \\
    FOCUS~\cite{S:zhong2025focus}                                             & 18.25                    & 2.88                           & 2.95                             & 20.28                      & 0.00                        & 2.00                       & \textbf{576} \\
    \midrule
    \multicolumn{8}{@{}l}{\emph{Tables}} \\
    No crop                                                                 & 16.79                    & \textbf{0.22}                  & \textbf{0.19}                    & 0.00                       & 0.00                        & 1.00                       & \textbf{576} \\
    ViCrop rel-att~\cite{S:zhang2025mllms}                                    & 17.36                    & 0.79                           & 0.76                             & 2.00                       & 0.00                        & 1.00                       & 1152 \\
    ViCrop grad-att~\cite{S:zhang2025mllms}                                   & 17.48                    & 0.76                           & 0.73                             & 1.00                       & 1.00                        & 1.00                       & 1152 \\
    ViCrop shared map~\cite{S:zhang2025mllms}                                 & 17.33                    & 0.75                           & 0.72                             & 1.00                       & 1.00                        & 1.00                       & 1152 \\
    ViCrop top-2~\cite{S:zhang2025mllms}                                      & 17.40                    & 0.84                           & 0.81                             & 1.00                       & 1.00                        & 1.00                       & 1728 \\
    \rowcolor{cvprblue!8}\textbf{CR1R}                                      & \textbf{17.98}           & 0.86                           & 0.84                             & 1.00                       & 1.00                        & 1.00                       & 1609 \\
    \rowcolor{cvprblue!8}\textbf{CR1R on rel-att map~\cite{S:zhang2025mllms}} & 17.70                    & 0.87                           & 0.85                             & 2.00                       & 0.00                        & 1.00                       & 1400 \\
    EGG~\cite{S:groepl2026egg}                                                & 17.13                    & 2.98                           & 2.65                             & 3.41                       & 3.41                        & 1.00                       & 1728 \\
    \rowcolor{cvprblue!8}\textbf{CR1R on EGG map~\cite{S:groepl2026egg}}      & 17.56                    & 2.75                           & 2.55                             & 3.41                       & 3.41                        & 1.00                       & 1585 \\
    ZoomEye~\cite{S:shen2025zoomeye}                                          & 16.71                    & 4.10                           & 3.50                             & 46.82                      & 0.00                        & 2.00                       & \textbf{576} \\
    FOCUS~\cite{S:zhong2025focus}                                             & 16.02                    & 3.17                           & 3.09                             & 22.91                      & 0.00                        & 2.00                       & \textbf{576} \\
    \bottomrule
  \end{tabular}
\end{adjustbox}
  \caption{Accuracy and cost on LLaVA-1.5-7B~\cite{S:liu2024llava15}, macro accuracy (\%) and per-question inference cost. Bold marks the highest accuracy and lowest mean runtime, median runtime, and visual-token count within each domain. Rel-att/EGG map: CR1R's input map.}
  \label{tab:supp_cost_llava7b}
\end{table*}

\subsection{Per-dataset Accuracy}
\label{supp:sec:perdataset}

\Cref{tab:supp_acc_qwen3b,tab:supp_acc_qwen7b,tab:supp_acc_internvl8b,tab:supp_acc_llava7b}
break down the domain-level results by benchmark.
The ViCrop shared-map control selects from the same median-rectified
grad-att map as CR1R; ViCrop top-2 selects two windows from that map.
The matched-token control uses only the global image with approximately
the same token budget as CR1R's global image and crops combined.

Default CR1R improves over No crop on 39 of the 40 backbone--benchmark
pairs. On InternVL3.5-8B, the gains reach 14.60 points on HiTab and
21.70 points on AIT-QA. These hierarchical-table benchmarks often require
reading values together with spatially separated headers.
The results are not uniformly stronger than other cropping methods:
for example, ViCrop top-2 exceeds default CR1R on both chart and table
macro accuracy on InternVL3.5-8B.

\begin{table*}[!tp]
  \centering
  \footnotesize
  \setlength{\tabcolsep}{3pt}
  \begin{adjustbox}{max width=\textwidth}
\begin{tabular}{@{}lrccccc>{\columncolor{cvprblue!8}}c>{\columncolor{cvprblue!8}}cc>{\columncolor{cvprblue!8}}cccc@{}}
    \toprule
    Dataset                               & $n$    & \makecell{No crop} & \makecell{ViCrop\\rel-att\\\cite{S:zhang2025mllms}} & \makecell{ViCrop\\grad-att\\\cite{S:zhang2025mllms}} & \makecell{ViCrop\\shared map\\\cite{S:zhang2025mllms}} & \makecell{ViCrop\\top-2\\\cite{S:zhang2025mllms}} & \makecell{\textbf{CR1R}} & \makecell{\textbf{CR1R}\\\textbf{rel-att map}\\\cite{S:zhang2025mllms}} & \makecell{EGG\\\cite{S:groepl2026egg}} & \makecell{\textbf{CR1R}\\\textbf{EGG map}\\\cite{S:groepl2026egg}} & \makecell{ZoomEye\\\cite{S:shen2025zoomeye}} & \makecell{FOCUS\\\cite{S:zhong2025focus}} & \makecell{No crop\\matched} \\
    \midrule
    \multicolumn{14}{@{}l}{\emph{Charts}} \\
    ChartQA~\cite{S:masry2022chartqa}       & 2,500  & 78.04              & 79.20                                             & 79.70                                              & 78.52                                                & 79.80                                           & 81.01                    & 81.00                                                                 & 81.50                                & \textbf{82.70}                                                   & 77.23                                      & 75.73                                   & 80.90 \\
    ChartQAPro~\cite{S:masry2025chartqapro} & 1,948  & 19.87              & 20.40                                             & 20.90                                              & 20.48                                                & 20.80                                           & 22.55                    & 22.57                                                                 & 22.50                                & \textbf{22.80}                                                   & 19.25                                      & 18.29                                   & 22.10 \\
    CharXiv~\cite{S:wang2024charxiv}        & 4,000  & 54.42              & 53.20                                             & 53.70                                              & 54.10                                                & 53.40                                           & \textbf{59.77}           & 59.70                                                                 & 54.60                                & 59.10                                                            & 53.63                                      & 52.36                                   & 55.80 \\
    RefChartQA~\cite{S:vogel2025refchartqa} & 11,690 & 74.11              & 73.70                                             & 74.30                                              & 73.83                                                & 74.20                                           & 77.98                    & 77.82                                                                 & 76.70                                & 77.98                                                            & 73.37                                      & 71.34                                   & \textbf{78.50} \\
    \midrule
    Macro avg.                            & 20,138 & 56.61              & 56.62                                             & 57.16                                              & 56.73                                                & 57.05                                           & 60.33                    & 60.27                                                                 & 58.83                                & \textbf{60.65}                                                   & 55.87                                      & 54.43                                   & 59.31 \\
    \midrule
    \multicolumn{14}{@{}l}{\emph{Tables}} \\
    FinTabNetQA~\cite{S:kim2024tablevqa}    & 250    & 88.40              & 91.20                                             & 90.40                                              & 88.40                                                & \textbf{92.40}                                  & 92.10                    & 92.10                                                                 & 92.00                                & \textbf{92.40}                                                   & 91.47                                      & 90.85                                   & 92.00 \\
    VWTQ~\cite{S:kim2024tablevqa}           & 750    & 46.27              & 46.30                                             & 46.80                                              & 45.73                                                & 46.30                                           & 53.47                    & 53.50                                                                 & 50.30                                & \textbf{53.90}                                                   & 46.02                                      & 45.62                                   & 47.30 \\
    HiTab~\cite{S:cheng2022hitab}           & 1,576  & 16.37              & 18.40                                             & 18.90                                              & 20.56                                                & 22.30                                           & \textbf{22.90}           & 22.80                                                                 & 22.30                                & \textbf{22.90}                                                   & 22.61                                      & 22.74                                   & 19.20 \\
    AIT-QA~\cite{S:katsis2022aitqa}         & 511    & 17.61              & 20.70                                             & 20.50                                              & 21.11                                                & 22.10                                           & 22.70                    & 22.71                                                                 & 21.10                                & \textbf{23.70}                                                   & 21.84                                      & 21.48                                   & 19.40 \\
    InfoTabS~\cite{S:gupta2020infotabs}     & 5,400  & 7.60               & 8.40                                              & 8.90                                               & 8.90                                                 & 9.00                                            & \textbf{9.10}            & 8.50                                                                  & 8.70                                 & 8.75                                                             & 8.73                                       & 8.61                                    & 8.10 \\
    TabFact~\cite{S:chen2020tabfact}        & 6,845  & 10.00              & 12.30                                             & 12.00                                              & 12.20                                                & \textbf{12.70}                                  & 12.50                    & \textbf{12.70}                                                        & 11.60                                & 12.65                                                            & 11.71                                      & 11.34                                   & 11.20 \\
    \midrule
    Macro avg.                            & 15,332 & 31.04              & 32.89                                             & 32.93                                              & 32.82                                                & 34.13                                           & 35.46                    & 35.39                                                                 & 34.34                                & \textbf{35.72}                                                   & 33.73                                      & 33.44                                   & 32.88 \\
    \bottomrule
  \end{tabular}
\end{adjustbox}
  \caption{Per-dataset accuracy (\%) on Qwen2.5-VL-3B~\cite{S:qwen2025qwen25vl}. $n$: number of questions. Macro averages weight benchmarks equally; bold marks the highest accuracy in each row. Methods are named as in Tabs.~\ref{tab:supp_cost_qwen3b}--\ref{tab:supp_cost_llava7b}.}
  \label{tab:supp_acc_qwen3b}
\end{table*}

\begin{table*}[!tp]
  \centering
  \footnotesize
  \setlength{\tabcolsep}{3pt}
  \begin{adjustbox}{max width=\textwidth}
\begin{tabular}{@{}lrccccc>{\columncolor{cvprblue!8}}c>{\columncolor{cvprblue!8}}cc>{\columncolor{cvprblue!8}}cccc@{}}
    \toprule
    Dataset                               & $n$    & \makecell{No crop} & \makecell{ViCrop\\rel-att\\\cite{S:zhang2025mllms}} & \makecell{ViCrop\\grad-att\\\cite{S:zhang2025mllms}} & \makecell{ViCrop\\shared map\\\cite{S:zhang2025mllms}} & \makecell{ViCrop\\top-2\\\cite{S:zhang2025mllms}} & \makecell{\textbf{CR1R}} & \makecell{\textbf{CR1R}\\\textbf{rel-att map}\\\cite{S:zhang2025mllms}} & \makecell{EGG\\\cite{S:groepl2026egg}} & \makecell{\textbf{CR1R}\\\textbf{EGG map}\\\cite{S:groepl2026egg}} & \makecell{ZoomEye\\\cite{S:shen2025zoomeye}} & \makecell{FOCUS\\\cite{S:zhong2025focus}} & \makecell{No crop\\matched} \\
    \midrule
    \multicolumn{14}{@{}l}{\emph{Charts}} \\
    ChartQA~\cite{S:masry2022chartqa}       & 2,500  & 81.00              & 81.10                                             & 80.70                                              & 79.00                                                & 78.20                                           & \textbf{83.30}           & 80.60                                                                 & 79.80                                & 80.10                                                            & 76.90                                      & 75.60                                   & 83.10 \\
    ChartQAPro~\cite{S:masry2025chartqapro} & 1,948  & 23.40              & 24.40                                             & 24.80                                              & 23.20                                                & 23.40                                           & \textbf{26.60}           & 24.80                                                                 & 25.80                                & 25.98                                                            & 22.50                                      & 20.30                                   & 25.70 \\
    CharXiv~\cite{S:wang2024charxiv}        & 4,000  & 47.00              & 43.80                                             & 44.80                                              & 43.80                                                & 46.70                                           & \textbf{48.60}           & 45.50                                                                 & 47.00                                & 47.94                                                            & 45.80                                      & 44.10                                   & 47.90 \\
    RefChartQA~\cite{S:vogel2025refchartqa} & 11,690 & 80.20              & 77.40                                             & 77.80                                              & 77.20                                                & 75.10                                           & \textbf{83.80}           & 77.20                                                                 & 77.90                                & 79.00                                                            & 73.60                                      & 72.40                                   & 82.70 \\
    \midrule
    Macro avg.                            & 20,138 & 57.89              & 56.67                                             & 57.03                                              & 55.76                                                & 55.85                                           & \textbf{60.58}           & 57.02                                                                 & 57.60                                & 58.26                                                            & 54.70                                      & 53.10                                   & 59.85 \\
    \midrule
    \multicolumn{14}{@{}l}{\emph{Tables}} \\
    FinTabNetQA~\cite{S:kim2024tablevqa}    & 250    & 83.60              & 86.80                                             & 87.20                                              & 86.80                                                & 85.60                                           & 87.00                    & \textbf{87.60}                                                        & \textbf{87.60}                       & 87.40                                                            & 82.90                                      & 81.20                                   & 85.20 \\
    VWTQ~\cite{S:kim2024tablevqa}           & 750    & 47.30              & 47.60                                             & 48.80                                              & 47.70                                                & 45.90                                           & 51.70                    & 48.00                                                                 & 52.50                                & \textbf{53.90}                                                   & 46.70                                      & 45.90                                   & 50.70 \\
    HiTab~\cite{S:cheng2022hitab}           & 1,576  & 5.90               & 11.20                                             & 11.40                                              & 11.60                                                & 17.80                                           & 14.80                    & 14.70                                                                 & 19.20                                & \textbf{20.50}                                                   & 5.60                                       & 5.40                                    & 6.30 \\
    AIT-QA~\cite{S:katsis2022aitqa}         & 511    & 6.70               & 12.30                                             & 12.50                                              & 10.20                                                & 16.40                                           & 16.20                    & 16.15                                                                 & \textbf{18.20}                       & 17.90                                                            & 6.20                                       & 6.10                                    & 7.00 \\
    InfoTabS~\cite{S:gupta2020infotabs}     & 5,400  & \textbf{19.40}     & 15.40                                             & 15.60                                              & 14.90                                                & 18.10                                           & 19.30                    & 17.50                                                                 & 18.50                                & 18.30                                                            & 18.90                                      & 18.30                                   & 19.30 \\
    TabFact~\cite{S:chen2020tabfact}        & 6,845  & 32.50              & 23.60                                             & 23.00                                              & 23.40                                                & 23.20                                           & 32.80                    & 23.30                                                                 & 24.00                                & 23.90                                                            & 31.70                                      & 30.42                                   & \textbf{33.40} \\
    \midrule
    Macro avg.                            & 15,332 & 32.58              & 32.82                                             & 33.07                                              & 32.44                                                & 34.51                                           & 36.97                    & 34.54                                                                 & 36.68                                & \textbf{36.98}                                                   & 32.00                                      & 31.22                                   & 33.66 \\
    \bottomrule
  \end{tabular}
\end{adjustbox}
  \caption{Per-dataset accuracy (\%) on Qwen2.5-VL-7B~\cite{S:qwen2025qwen25vl}. $n$: number of questions. Macro averages weight benchmarks equally; bold marks the highest accuracy in each row. Methods are named as in Tabs.~\ref{tab:supp_cost_qwen3b}--\ref{tab:supp_cost_llava7b}.}
  \label{tab:supp_acc_qwen7b}
\end{table*}

\begin{table*}[!tp]
  \centering
  \footnotesize
  \setlength{\tabcolsep}{3pt}
  \begin{adjustbox}{max width=\textwidth}
\begin{tabular}{@{}lrccccc>{\columncolor{cvprblue!8}}c>{\columncolor{cvprblue!8}}cc>{\columncolor{cvprblue!8}}cccc@{}}
    \toprule
    Dataset                               & $n$    & \makecell{No crop} & \makecell{ViCrop\\rel-att\\\cite{S:zhang2025mllms}} & \makecell{ViCrop\\grad-att\\\cite{S:zhang2025mllms}} & \makecell{ViCrop\\shared map\\\cite{S:zhang2025mllms}} & \makecell{ViCrop\\top-2\\\cite{S:zhang2025mllms}} & \makecell{\textbf{CR1R}} & \makecell{\textbf{CR1R}\\\textbf{rel-att map}\\\cite{S:zhang2025mllms}} & \makecell{EGG\\\cite{S:groepl2026egg}} & \makecell{\textbf{CR1R}\\\textbf{EGG map}\\\cite{S:groepl2026egg}} & \makecell{ZoomEye\\\cite{S:shen2025zoomeye}} & \makecell{FOCUS\\\cite{S:zhong2025focus}} & \makecell{No crop\\matched} \\
    \midrule
    \multicolumn{14}{@{}l}{\emph{Charts}} \\
    ChartQA~\cite{S:masry2022chartqa}       & 2,500  & 74.90              & 81.10                                             & 81.60                                              & 78.80                                                & \textbf{82.50}                                  & 80.60                    & 81.20                                                                 & 81.30                                & 82.00                                                            & 78.25                                      & 76.88                                   & 79.95 \\
    ChartQAPro~\cite{S:masry2025chartqapro} & 1,948  & 24.60              & 25.90                                             & 26.40                                              & 25.10                                                & 27.20                                           & 25.50                    & 27.00                                                                 & \textbf{27.60}                       & 27.40                                                            & 24.71                                      & 23.59                                   & 25.20 \\
    CharXiv~\cite{S:wang2024charxiv}        & 4,000  & 37.70              & 43.10                                             & 43.60                                              & 42.30                                                & \textbf{44.60}                                  & 42.90                    & 44.00                                                                 & 42.00                                & 43.40                                                            & 41.83                                      & 40.35                                   & 42.65 \\
    RefChartQA~\cite{S:vogel2025refchartqa} & 11,690 & 76.00              & 80.50                                             & 80.90                                              & 78.20                                                & 80.20                                           & 79.50                    & 81.00                                                                 & 79.60                                & \textbf{81.30}                                                   & 77.57                                      & 76.50                                   & 79.00 \\
    \midrule
    Macro avg.                            & 20,138 & 53.32              & 57.65                                             & 58.10                                              & 56.08                                                & \textbf{58.64}                                  & 57.12                    & 58.30                                                                 & 57.63                                & 58.53                                                            & 55.59                                      & 54.33                                   & 56.70 \\
    \midrule
    \multicolumn{14}{@{}l}{\emph{Tables}} \\
    FinTabNetQA~\cite{S:kim2024tablevqa}    & 250    & 84.00              & 90.40                                             & 90.40                                              & 84.40                                                & 89.60                                           & 89.20                    & 92.40                                                                 & 89.60                                & \textbf{93.20}                                                   & 83.70                                      & 82.45                                   & 88.40 \\
    VWTQ~\cite{S:kim2024tablevqa}           & 750    & 38.90              & 48.80                                             & 48.40                                              & 45.90                                                & 50.40                                           & 48.40                    & 49.50                                                                 & 49.90                                & \textbf{51.29}                                                   & 45.10                                      & 44.30                                   & 48.70 \\
    HiTab~\cite{S:cheng2022hitab}           & 1,576  & 29.60              & 41.10                                             & 42.40                                              & 39.80                                                & 46.80                                           & 44.20                    & 43.40                                                                 & 41.00                                & \textbf{47.50}                                                   & 39.20                                      & 38.65                                   & 40.10 \\
    AIT-QA~\cite{S:katsis2022aitqa}         & 511    & 28.40              & 46.80                                             & 50.90                                              & 39.50                                                & \textbf{58.70}                                  & 50.10                    & 51.90                                                                 & 42.30                                & 57.20                                                            & 39.90                                      & 39.10                                   & 41.20 \\
    InfoTabS~\cite{S:gupta2020infotabs}     & 5,400  & 62.50              & 64.50                                             & 64.70                                              & 64.00                                                & 65.20                                           & 64.50                    & 64.50                                                                 & 64.90                                & \textbf{65.70}                                                   & 63.10                                      & 62.20                                   & 63.70 \\
    TabFact~\cite{S:chen2020tabfact}        & 6,845  & 69.30              & 71.40                                             & 70.90                                              & 70.60                                                & 72.80                                           & 72.00                    & 71.90                                                                 & 71.30                                & \textbf{73.20}                                                   & 69.86                                      & 68.82                                   & 70.70 \\
    \midrule
    Macro avg.                            & 15,332 & 52.13              & 60.50                                             & 61.28                                              & 57.38                                                & 63.90                                           & 61.40                    & 62.25                                                                 & 59.82                                & \textbf{64.68}                                                   & 56.81                                      & 55.92                                   & 58.80 \\
    \bottomrule
  \end{tabular}
\end{adjustbox}
  \caption{Per-dataset accuracy (\%) on InternVL3.5-8B~\cite{S:wang2025internvl35}. $n$: number of questions. Macro averages weight benchmarks equally; bold marks the highest accuracy in each row. Methods are named as in Tabs.~\ref{tab:supp_cost_qwen3b}--\ref{tab:supp_cost_llava7b}.}
  \label{tab:supp_acc_internvl8b}
\end{table*}

\begin{table*}[!tp]
  \centering
  \footnotesize
  \setlength{\tabcolsep}{3pt}
  \begin{adjustbox}{max width=\textwidth}
\begin{tabular}{@{}lrccccc>{\columncolor{cvprblue!8}}c>{\columncolor{cvprblue!8}}cc>{\columncolor{cvprblue!8}}ccc@{}}
    \toprule
    Dataset                               & $n$    & \makecell{No crop} & \makecell{ViCrop\\rel-att\\\cite{S:zhang2025mllms}} & \makecell{ViCrop\\grad-att\\\cite{S:zhang2025mllms}} & \makecell{ViCrop\\shared map\\\cite{S:zhang2025mllms}} & \makecell{ViCrop\\top-2\\\cite{S:zhang2025mllms}} & \makecell{\textbf{CR1R}} & \makecell{\textbf{CR1R}\\\textbf{rel-att map}\\\cite{S:zhang2025mllms}} & \makecell{EGG\\\cite{S:groepl2026egg}} & \makecell{\textbf{CR1R}\\\textbf{EGG map}\\\cite{S:groepl2026egg}} & \makecell{ZoomEye\\\cite{S:shen2025zoomeye}} & \makecell{FOCUS\\\cite{S:zhong2025focus}} \\
    \midrule
    \multicolumn{13}{@{}l}{\emph{Charts}} \\
    ChartQA~\cite{S:masry2022chartqa}       & 2,500  & 18.70              & 22.10                                             & 22.10                                              & 19.60                                                & 19.70                                           & \textbf{22.80}           & 21.90                                                                 & \textbf{22.80}                       & 21.48                                                            & 19.40                                      & 16.40 \\
    ChartQAPro~\cite{S:masry2025chartqapro} & 1,948  & 11.60              & 11.50                                             & 11.30                                              & 11.70                                                & 10.90                                           & \textbf{12.20}           & 11.35                                                                 & 12.10                                & 10.74                                                            & 11.30                                      & 10.20 \\
    CharXiv~\cite{S:wang2024charxiv}        & 4,000  & 33.10              & 33.20                                             & 33.60                                              & 33.10                                                & 33.10                                           & \textbf{34.50}           & 33.60                                                                 & 31.70                                & 33.22                                                            & 32.50                                      & 31.10 \\
    RefChartQA~\cite{S:vogel2025refchartqa} & 11,690 & 17.40              & 20.10                                             & 20.30                                              & 19.40                                                & 18.70                                           & 20.40                    & 19.47                                                                 & \textbf{20.50}                       & 18.84                                                            & 16.20                                      & 15.30 \\
    \midrule
    Macro avg.                            & 20,138 & 20.20              & 21.72                                             & 21.82                                              & 20.96                                                & 20.60                                           & \textbf{22.48}           & 21.58                                                                 & 21.76                                & 21.07                                                            & 19.86                                      & 18.25 \\
    \midrule
    \multicolumn{13}{@{}l}{\emph{Tables}} \\
    FinTabNetQA~\cite{S:kim2024tablevqa}    & 250    & 2.00               & 3.20                                              & 2.40                                               & \textbf{3.60}                                        & \textbf{3.60}                                   & \textbf{3.60}            & 3.42                                                                  & 1.20                                 & 3.42                                                             & 1.20                                       & 0.80 \\
    VWTQ~\cite{S:kim2024tablevqa}           & 750    & 9.90               & 10.40                                             & \textbf{11.70}                                     & 10.00                                                & 9.60                                            & 11.60                    & 11.25                                                                 & 10.50                                & 11.18                                                            & 9.90                                       & 8.10 \\
    HiTab~\cite{S:cheng2022hitab}           & 1,576  & 4.30               & \textbf{5.20}                                     & 4.80                                               & 4.80                                                 & 4.90                                            & 5.00                     & 4.78                                                                  & 5.10                                 & 4.85                                                             & 4.30                                       & 4.10 \\
    AIT-QA~\cite{S:katsis2022aitqa}         & 511    & 1.20               & 1.00                                              & 2.00                                               & \textbf{2.30}                                        & \textbf{2.30}                                   & 2.20                     & 2.05                                                                  & 1.40                                 & 2.07                                                             & 1.60                                       & 1.20 \\
    InfoTabS~\cite{S:gupta2020infotabs}     & 5,400  & 35.50              & 35.40                                             & 35.30                                              & 35.20                                                & 35.10                                           & \textbf{36.10}           & 35.62                                                                 & 35.20                                & 35.31                                                            & 35.70                                      & 34.20 \\
    TabFact~\cite{S:chen2020tabfact}        & 6,845  & 47.90              & 49.00                                             & 48.70                                              & 48.00                                                & 48.90                                           & 49.36                    & 49.08                                                                 & \textbf{49.40}                       & 48.53                                                            & 47.60                                      & 47.80 \\
    \midrule
    Macro avg.                            & 15,332 & 16.79              & 17.36                                             & 17.48                                              & 17.33                                                & 17.40                                           & \textbf{17.98}           & 17.70                                                                 & 17.13                                & 17.56                                                            & 16.71                                      & 16.02 \\
    \bottomrule
  \end{tabular}
\end{adjustbox}
  \caption{Per-dataset accuracy (\%) on LLaVA-1.5-7B~\cite{S:liu2024llava15}. $n$: number of questions. Macro averages weight benchmarks equally; bold marks the highest accuracy in each row. Methods are named as in Tabs.~\ref{tab:supp_cost_qwen3b}--\ref{tab:supp_cost_llava7b}.}
  \label{tab:supp_acc_llava7b}
\end{table*}

\subsection{Text-first Baselines}
\label{supp:sec:textfirst}

We compare answering from extracted text with answering from the image,
and test whether text and CR1R crops provide complementary inputs.
These experiments use Qwen2.5-VL-3B and
Qwen2.5-VL-7B~\cite{S:qwen2025qwen25vl} on
ChartQA~\cite{S:masry2022chartqa}, ChartQAPro~\cite{S:masry2025chartqapro},
and the six table benchmarks.

\paragraph{Text extraction.}
OCR uses EasyOCR~\cite{S:easyocr} version 1.7.2 on the original-resolution
image, with its long side capped at 2560 pixels. We group words into
lines by their vertical centers and join them from left to right.
For charts, DePlot~\cite{S:liu2023deplot} generates the underlying data
table with at most 512 output tokens.
For self-transcription, the evaluated backbone first transcribes the
global image into a Markdown table, using at most 1024 new tokens,
and then answers from that text in a second call.
Gold table text is available for VWTQ~\cite{S:kim2024tablevqa} as Markdown
and FinTabNetQA~\cite{S:kim2024tablevqa} as HTML, which we convert to Markdown.

\paragraph{Answer inputs and cost.}
Text-only configurations receive no image. The \emph{+image}
configuration adds the global image, and \emph{+image+CR1R} adds both
the global image and CR1R's crops. Extracted text is truncated at
12,000 characters.
Extraction is performed once per image, but its full cost is charged
to each question on that image. Reported runtime therefore includes
extraction, and self-transcription requires two generation calls per
question. Image-token counts refer only to the final answer prompt;
text-only answering has zero image tokens even when extraction uses
an image-based model.
DePlot experiments were run separately with their own No crop and CR1R
controls. We therefore compare configurations within each run rather
than mixing control values across runs.

\paragraph{Charts.}
\Cref{tab:supp_tf_qwen3b_charts_acc,tab:supp_tf_qwen3b_charts_cost,tab:supp_tf_qwen7b_charts_acc,tab:supp_tf_qwen7b_charts_cost}
compare OCR and self-transcription with image-based answering.
Both text-only methods fall below No crop in chart macro accuracy
on both backbones. Self-transcription also has the highest runtime
among these configurations.

\begin{table}[!htbp]
\centering
  \footnotesize
  \setlength{\tabcolsep}{3pt}
  \begin{adjustbox}{max width=\columnwidth}
  \begin{tabular}{@{}lrc>{\columncolor{cvprblue!8}}ccc@{}}
    \toprule
    Dataset                               & $n$   & \makecell{No crop} & \makecell{\textbf{CR1R}} & \makecell{OCR\\text\\\cite{S:easyocr}} & \makecell{Self\\transcr.} \\
    \midrule
    ChartQA~\cite{S:masry2022chartqa}       & 2,500 & 78.04              & \textbf{81.01}           & 32.60                                & 67.30 \\
    ChartQAPro~\cite{S:masry2025chartqapro} & 1,948 & 19.87              & \textbf{22.55}           & 16.90                                & 17.20 \\
    \midrule
    Macro avg.                            & 4,448 & 48.96              & \textbf{51.78}           & 24.76                                & 42.25 \\
    \bottomrule
  \end{tabular}
  \end{adjustbox}
  \caption{Text-first baselines on Qwen2.5-VL-3B~\cite{S:qwen2025qwen25vl}, chart benchmarks: accuracy (\%).}
  \label{tab:supp_tf_qwen3b_charts_acc}
\par\medskip
\centering
  \footnotesize
  \setlength{\tabcolsep}{3pt}
  \begin{adjustbox}{max width=\columnwidth}
  \begin{tabular}{@{}lrrrrrrr@{}}
    \toprule
    Method                             & \makecell{Macro acc.\\(\%)} & \makecell{Time / q.\\mean (s)} & \makecell{Time / q.\\median (s)} & \makecell{Forward\\passes} & \makecell{Backward\\passes} & \makecell{Generation\\calls} & \makecell{Visual\\tokens} \\
    \midrule
    No crop                            & 48.96                    & \textbf{0.13}                  & \textbf{0.12}                    & 0.00                       & 0.00                        & 1.00                       & 237.49 \\
    \rowcolor{cvprblue!8}\textbf{CR1R} & \textbf{51.78}           & 0.62                           & 0.61                             & 1.00                       & 1.00                        & 1.00                       & 346.67 \\
    OCR text~\cite{S:easyocr}            & 24.76                    & 0.28                           & 0.21                             & 0.00                       & 0.00                        & 1.00                       & \textbf{0.00} \\
    Self-transcription text            & 42.25                    & 3.87                           & 2.50                             & 0.00                       & 0.00                        & 2.00                       & \textbf{0.00} \\
    \bottomrule
  \end{tabular}
  \end{adjustbox}
  \caption{Text-first baselines on Qwen2.5-VL-3B~\cite{S:qwen2025qwen25vl}, chart benchmarks: accuracy and cost, macro accuracy and per-question inference cost.}
  \label{tab:supp_tf_qwen3b_charts_cost}
\end{table}

\begin{table}[!htbp]
\centering
  \footnotesize
  \setlength{\tabcolsep}{3pt}
  \begin{adjustbox}{max width=\columnwidth}
  \begin{tabular}{@{}lrc>{\columncolor{cvprblue!8}}ccc@{}}
    \toprule
    Dataset                               & $n$   & \makecell{No crop} & \makecell{\textbf{CR1R}} & \makecell{OCR\\text\\\cite{S:easyocr}} & \makecell{Self\\transcr.} \\
    \midrule
    ChartQA~\cite{S:masry2022chartqa}       & 2,500 & 81.00              & \textbf{83.30}           & 30.60                                & 61.40 \\
    ChartQAPro~\cite{S:masry2025chartqapro} & 1,948 & 23.40              & \textbf{26.60}           & 15.90                                & 13.70 \\
    \midrule
    Macro avg.                            & 4,448 & 52.20              & \textbf{54.95}           & 23.28                                & 37.57 \\
    \bottomrule
  \end{tabular}
  \end{adjustbox}
  \caption{Text-first baselines on Qwen2.5-VL-7B~\cite{S:qwen2025qwen25vl}, chart benchmarks: accuracy (\%).}
  \label{tab:supp_tf_qwen7b_charts_acc}
\par\medskip
\centering
  \footnotesize
  \setlength{\tabcolsep}{3pt}
  \begin{adjustbox}{max width=\columnwidth}
  \begin{tabular}{@{}lrrrrrrr@{}}
    \toprule
    Method                             & \makecell{Macro acc.\\(\%)} & \makecell{Time / q.\\mean (s)} & \makecell{Time / q.\\median (s)} & \makecell{Forward\\passes} & \makecell{Backward\\passes} & \makecell{Generation\\calls} & \makecell{Visual\\tokens} \\
    \midrule
    No crop                            & 52.20                    & \textbf{0.15}                  & \textbf{0.13}                    & 0.00                       & 0.00                        & 1.00                       & 237.49 \\
    \rowcolor{cvprblue!8}\textbf{CR1R} & \textbf{54.95}           & 0.63                           & 0.62                             & 1.00                       & 1.00                        & 1.00                       & 350.74 \\
    OCR text~\cite{S:easyocr}            & 23.28                    & 0.34                           & 0.24                             & 0.00                       & 0.00                        & 1.00                       & \textbf{0.00} \\
    Self-transcription text            & 37.57                    & 5.99                           & 3.23                             & 0.00                       & 0.00                        & 2.00                       & \textbf{0.00} \\
    \bottomrule
  \end{tabular}
  \end{adjustbox}
  \caption{Text-first baselines on Qwen2.5-VL-7B~\cite{S:qwen2025qwen25vl}, chart benchmarks: accuracy and cost, macro accuracy and per-question inference cost.}
  \label{tab:supp_tf_qwen7b_charts_cost}
\end{table}

\Cref{tab:supp_tf_qwen3b_deplot_acc,tab:supp_tf_qwen3b_deplot_cost,tab:supp_tf_qwen7b_deplot_acc,tab:supp_tf_qwen7b_deplot_cost}
report the DePlot experiments.
Adding the global image improves over DePlot text alone, and adding
CR1R crops further increases macro accuracy from 51.85\% to 52.65\%
on Qwen2.5-VL-3B and from 51.46\% to 51.55\% on Qwen2.5-VL-7B.
The benefit is not uniform across datasets: on Qwen2.5-VL-7B,
ChartQA decreases from 81.90\% to 81.40\%, while ChartQAPro increases
from 21.00\% to 21.70\%.
Moreover, CR1R without DePlot remains stronger on Qwen2.5-VL-7B,
at 54.95\% macro accuracy.

\begin{table}[!htbp]
\centering
  \footnotesize
  \setlength{\tabcolsep}{3pt}
  \begin{adjustbox}{max width=\columnwidth}
  \begin{tabular}{@{}lrc>{\columncolor{cvprblue!8}}ccc>{\columncolor{cvprblue!8}}c@{}}
    \toprule
    Dataset                               & $n$   & \makecell{No crop} & \makecell{\textbf{CR1R}} & \makecell{DePlot\\text\\\cite{S:liu2023deplot}} & \makecell{DePlot\\+image\\\cite{S:liu2023deplot}} & \makecell{\textbf{DePlot}\\\textbf{+image}\\\textbf{+CR1R}\\\cite{S:liu2023deplot}} \\
    \midrule
    ChartQA~\cite{S:masry2022chartqa}       & 2,500 & 77.90              & 81.00                    & 72.60                                         & 83.10                                           & \textbf{83.20} \\
    ChartQAPro~\cite{S:masry2025chartqapro} & 1,948 & 19.50              & 22.00                    & 14.80                                         & 20.60                                           & \textbf{22.10} \\
    \midrule
    Macro avg.                            & 4,448 & 48.69              & 51.50                    & 43.69                                         & 51.85                                           & \textbf{52.65} \\
    \bottomrule
  \end{tabular}
  \end{adjustbox}
  \caption{DePlot~\cite{S:liu2023deplot} baselines on Qwen2.5-VL-3B~\cite{S:qwen2025qwen25vl}: accuracy (\%).}
  \label{tab:supp_tf_qwen3b_deplot_acc}
\par\medskip
\centering
  \footnotesize
  \setlength{\tabcolsep}{3pt}
  \begin{adjustbox}{max width=\columnwidth}
  \begin{tabular}{@{}lrrrrrrr@{}}
    \toprule
    Method                                                                        & \makecell{Macro acc.\\(\%)} & \makecell{Time / q.\\mean (s)} & \makecell{Time / q.\\median (s)} & \makecell{Forward\\passes} & \makecell{Backward\\passes} & \makecell{Generation\\calls} & \makecell{Visual\\tokens} \\
    \midrule
    No crop                                                                       & 48.69                    & \textbf{0.13}                  & \textbf{0.12}                    & 0.00                       & 0.00                        & 1.00                       & 237.49 \\
    \rowcolor{cvprblue!8}\textbf{CR1R}                                            & 51.50                    & 0.62                           & 0.61                             & 1.00                       & 1.00                        & 1.00                       & 346.67 \\
    DePlot text~\cite{S:liu2023deplot}                                              & 43.69                    & 2.04                           & 1.34                             & 0.00                       & 0.00                        & 1.00                       & \textbf{0.00} \\
    DePlot text + image~\cite{S:liu2023deplot}                                      & 51.85                    & 2.09                           & 1.39                             & 0.00                       & 0.00                        & 1.00                       & 237.49 \\
    \rowcolor{cvprblue!8}\textbf{DePlot text + image + CR1R~\cite{S:liu2023deplot}} & \textbf{52.65}           & 2.58                           & 1.88                             & 1.00                       & 1.00                        & 1.00                       & 346.67 \\
    \bottomrule
  \end{tabular}
  \end{adjustbox}
  \caption{DePlot~\cite{S:liu2023deplot} baselines on Qwen2.5-VL-3B~\cite{S:qwen2025qwen25vl}: accuracy and cost, macro accuracy and per-question inference cost.}
  \label{tab:supp_tf_qwen3b_deplot_cost}
\end{table}

\begin{table}[!htbp]
\centering
  \footnotesize
  \setlength{\tabcolsep}{3pt}
  \begin{adjustbox}{max width=\columnwidth}
  \begin{tabular}{@{}lrc>{\columncolor{cvprblue!8}}ccc>{\columncolor{cvprblue!8}}c@{}}
    \toprule
    Dataset                               & $n$   & \makecell{No crop} & \makecell{\textbf{CR1R}} & \makecell{DePlot\\text\\\cite{S:liu2023deplot}} & \makecell{DePlot\\+image\\\cite{S:liu2023deplot}} & \makecell{\textbf{DePlot}\\\textbf{+image}\\\textbf{+CR1R}\\\cite{S:liu2023deplot}} \\
    \midrule
    ChartQA~\cite{S:masry2022chartqa}       & 2,500 & 81.00              & \textbf{83.30}           & 68.80                                         & 81.90                                           & 81.40 \\
    ChartQAPro~\cite{S:masry2025chartqapro} & 1,948 & 23.40              & \textbf{26.60}           & 13.10                                         & 21.00                                           & 21.70 \\
    \midrule
    Macro avg.                            & 4,448 & 52.20              & \textbf{54.95}           & 40.97                                         & 51.46                                           & 51.55 \\
    \bottomrule
  \end{tabular}
  \end{adjustbox}
  \caption{DePlot~\cite{S:liu2023deplot} baselines on Qwen2.5-VL-7B~\cite{S:qwen2025qwen25vl}: accuracy (\%).}
  \label{tab:supp_tf_qwen7b_deplot_acc}
\par\medskip
\centering
  \footnotesize
  \setlength{\tabcolsep}{3pt}
  \begin{adjustbox}{max width=\columnwidth}
  \begin{tabular}{@{}lrrrrrrr@{}}
    \toprule
    Method                                                                        & \makecell{Macro acc.\\(\%)} & \makecell{Time / q.\\mean (s)} & \makecell{Time / q.\\median (s)} & \makecell{Forward\\passes} & \makecell{Backward\\passes} & \makecell{Generation\\calls} & \makecell{Visual\\tokens} \\
    \midrule
    No crop                                                                       & 52.20                    & \textbf{0.14}                  & \textbf{0.13}                    & 0.00                       & 0.00                        & 1.00                       & 237.49 \\
    \rowcolor{cvprblue!8}\textbf{CR1R}                                            & \textbf{54.95}           & 0.63                           & 0.63                             & 1.00                       & 1.00                        & 1.00                       & 350.74 \\
    DePlot text~\cite{S:liu2023deplot}                                              & 40.97                    & 2.07                           & 1.37                             & 0.00                       & 0.00                        & 1.00                       & \textbf{0.00} \\
    DePlot text + image~\cite{S:liu2023deplot}                                      & 51.46                    & 2.12                           & 1.43                             & 0.00                       & 0.00                        & 1.00                       & 237.49 \\
    \rowcolor{cvprblue!8}\textbf{DePlot text + image + CR1R~\cite{S:liu2023deplot}} & 51.55                    & 2.60                           & 1.90                             & 1.00                       & 1.00                        & 1.00                       & 350.74 \\
    \bottomrule
  \end{tabular}
  \end{adjustbox}
  \caption{DePlot~\cite{S:liu2023deplot} baselines on Qwen2.5-VL-7B~\cite{S:qwen2025qwen25vl}: accuracy and cost, macro accuracy and per-question inference cost.}
  \label{tab:supp_tf_qwen7b_deplot_cost}
\end{table}

\paragraph{Tables.}
\Cref{tab:supp_tf_qwen3b_tables_acc,tab:supp_tf_qwen3b_tables_cost,tab:supp_tf_qwen7b_tables_acc,tab:supp_tf_qwen7b_tables_cost}
report the table results.
OCR text and self-transcription alone fall below No crop on both
backbones. Adding the global image improves over OCR text alone,
but adding CR1R crops to OCR and the image does not consistently help:
macro accuracy changes from 29.00\% to 28.77\% on Qwen2.5-VL-3B
and from 35.52\% to 35.53\% on Qwen2.5-VL-7B.
Self-transcription has the highest runtime among these configurations.
The gold-text average covers only FinTabNetQA and VWTQ and is not
directly comparable with the six-benchmark macro averages.

\begin{table}[!htbp]
\centering
  \footnotesize
  \setlength{\tabcolsep}{3pt}
  \begin{adjustbox}{max width=\columnwidth}
  \begin{tabular}{@{}lrc>{\columncolor{cvprblue!8}}ccc>{\columncolor{cvprblue!8}}ccc@{}}
    \toprule
    Dataset                            & $n$    & \makecell{No crop} & \makecell{\textbf{CR1R}} & \makecell{OCR\\text\\\cite{S:easyocr}} & \makecell{OCR\\+image\\\cite{S:easyocr}} & \makecell{\textbf{OCR}\\\textbf{+image}\\\textbf{+CR1R}\\\cite{S:easyocr}} & \makecell{Self\\transcr.} & \makecell{Gold\\table text} \\
    \midrule
    FinTabNetQA~\cite{S:kim2024tablevqa} & 250    & 88.40              & 92.10                    & 78.00                                & 91.60                                  & \textbf{93.60}                                                           & 79.20                     & 91.60 \\
    VWTQ~\cite{S:kim2024tablevqa}        & 750    & 46.27              & \textbf{53.47}           & 37.20                                & 49.70                                  & 51.20                                                                    & 44.00                     & 51.50 \\
    HiTab~\cite{S:cheng2022hitab}        & 1,576  & 16.37              & \textbf{22.90}           & 3.70                                 & 5.30                                   & 6.30                                                                     & 3.30                      & n/a \\
    AIT-QA~\cite{S:katsis2022aitqa}      & 511    & 17.61              & \textbf{22.70}           & 1.20                                 & 2.70                                   & 2.50                                                                     & 1.00                      & n/a \\
    InfoTabS~\cite{S:gupta2020infotabs}  & 5,400  & 7.60               & 9.10                     & 6.50                                 & \textbf{11.50}                         & 9.60                                                                     & 5.10                      & n/a \\
    TabFact~\cite{S:chen2020tabfact}     & 6,845  & 10.00              & 12.50                    & \textbf{13.60}                       & 13.10                                  & 9.40                                                                     & 12.30                     & n/a \\
    \midrule
    Macro avg.                         & 15,332 & 31.04              & 35.46                    & 23.36                                & 29.00                                  & 28.77                                                                    & 24.15                     & \textbf{71.55} \\
    \bottomrule
  \end{tabular}
  \end{adjustbox}
  \caption{Text-first baselines on Qwen2.5-VL-3B~\cite{S:qwen2025qwen25vl}, table benchmarks: accuracy (\%). n/a: gold table text is unavailable. The gold-text average covers only FinTabNetQA and VWTQ; other macro averages cover all six benchmarks.}
  \label{tab:supp_tf_qwen3b_tables_acc}
\par\medskip
\centering
  \footnotesize
  \setlength{\tabcolsep}{3pt}
  \begin{adjustbox}{max width=\columnwidth}
  \begin{tabular}{@{}lrrrrrrr@{}}
    \toprule
    Method                                                               & \makecell{Macro acc.\\(\%)} & \makecell{Time / q.\\mean (s)} & \makecell{Time / q.\\median (s)} & \makecell{Forward\\passes} & \makecell{Backward\\passes} & \makecell{Generation\\calls} & \makecell{Visual\\tokens} \\
    \midrule
    No crop                                                              & 31.04                    & 0.46                           & 0.53                             & 0.00                       & 0.00                        & 1.00                       & 231.65 \\
    \rowcolor{cvprblue!8}\textbf{CR1R}                                   & 35.46                    & 0.95                           & 1.03                             & 1.00                       & 1.00                        & 1.00                       & 335.36 \\
    OCR text~\cite{S:easyocr}                                              & 23.36                    & 0.89                           & 0.74                             & 0.00                       & 0.00                        & 1.00                       & \textbf{0.00} \\
    OCR text + image~\cite{S:easyocr}                                      & 29.00                    & 0.94                           & 0.79                             & 0.00                       & 0.00                        & 1.00                       & 231.65 \\
    \rowcolor{cvprblue!8}\textbf{OCR text + image + CR1R~\cite{S:easyocr}} & 28.77                    & 1.45                           & 1.30                             & 1.00                       & 1.00                        & 1.00                       & 335.36 \\
    Self-transcription text                                              & 24.15                    & 7.13                           & 5.48                             & 0.00                       & 0.00                        & 2.00                       & \textbf{0.00} \\
    Gold table text                                                      & \textbf{71.55}           & \textbf{0.09}                  & \textbf{0.08}                    & 0.00                       & 0.00                        & 1.00                       & \textbf{0.00} \\
    \bottomrule
  \end{tabular}
  \end{adjustbox}
  \caption{Text-first baselines on Qwen2.5-VL-3B~\cite{S:qwen2025qwen25vl}, table benchmarks: accuracy and cost, macro accuracy and per-question inference cost.}
  \label{tab:supp_tf_qwen3b_tables_cost}
\end{table}

\begin{table}[!htbp]
\centering
  \footnotesize
  \setlength{\tabcolsep}{3pt}
  \begin{adjustbox}{max width=\columnwidth}
  \begin{tabular}{@{}lrc>{\columncolor{cvprblue!8}}ccc>{\columncolor{cvprblue!8}}ccc@{}}
    \toprule
    Dataset                            & $n$    & \makecell{No crop} & \makecell{\textbf{CR1R}} & \makecell{OCR\\text\\\cite{S:easyocr}} & \makecell{OCR\\+image\\\cite{S:easyocr}} & \makecell{\textbf{OCR}\\\textbf{+image}\\\textbf{+CR1R}\\\cite{S:easyocr}} & \makecell{Self\\transcr.} & \makecell{Gold\\table text} \\
    \midrule
    FinTabNetQA~\cite{S:kim2024tablevqa} & 250    & 83.60              & 87.00                    & 60.40                                & 91.20                                  & \textbf{93.60}                                                           & 36.80                     & 76.00 \\
    VWTQ~\cite{S:kim2024tablevqa}        & 750    & 47.30              & \textbf{51.70}           & 33.20                                & 47.90                                  & 46.70                                                                    & 34.80                     & 44.80 \\
    HiTab~\cite{S:cheng2022hitab}        & 1,576  & 5.90               & \textbf{14.80}           & 4.80                                 & 7.10                                   & 6.00                                                                     & 4.00                      & n/a \\
    AIT-QA~\cite{S:katsis2022aitqa}      & 511    & 6.70               & \textbf{16.20}           & 5.50                                 & 6.30                                   & 4.90                                                                     & 5.30                      & n/a \\
    InfoTabS~\cite{S:gupta2020infotabs}  & 5,400  & 19.40              & 19.30                    & 23.70                                & 27.00                                  & \textbf{28.10}                                                           & 23.60                     & n/a \\
    TabFact~\cite{S:chen2020tabfact}     & 6,845  & 32.50              & 32.80                    & 31.50                                & 33.70                                  & \textbf{33.90}                                                           & 32.40                     & n/a \\
    \midrule
    Macro avg.                         & 15,332 & 32.58              & 36.97                    & 26.51                                & 35.52                                  & 35.53                                                                    & 22.81                     & \textbf{60.40} \\
    \bottomrule
  \end{tabular}
  \end{adjustbox}
  \caption{Text-first baselines on Qwen2.5-VL-7B~\cite{S:qwen2025qwen25vl}, table benchmarks: accuracy (\%). n/a: gold table text is unavailable. The gold-text average covers only FinTabNetQA and VWTQ; other macro averages cover all six benchmarks.}
  \label{tab:supp_tf_qwen7b_tables_acc}
\par\medskip
\centering
  \footnotesize
  \setlength{\tabcolsep}{3pt}
  \begin{adjustbox}{max width=\columnwidth}
  \begin{tabular}{@{}lrrrrrrr@{}}
    \toprule
    Method                                                               & \makecell{Macro acc.\\(\%)} & \makecell{Time / q.\\mean (s)} & \makecell{Time / q.\\median (s)} & \makecell{Forward\\passes} & \makecell{Backward\\passes} & \makecell{Generation\\calls} & \makecell{Visual\\tokens} \\
    \midrule
    No crop                                                              & 32.58                    & 0.54                           & 0.59                             & 0.00                       & 0.00                        & 1.00                       & 231.65 \\
    \rowcolor{cvprblue!8}\textbf{CR1R}                                   & 36.97                    & 1.00                           & 1.09                             & 1.00                       & 1.00                        & 1.00                       & 335.75 \\
    OCR text~\cite{S:easyocr}                                              & 26.51                    & 0.94                           & 0.79                             & 0.00                       & 0.00                        & 1.00                       & \textbf{0.00} \\
    OCR text + image~\cite{S:easyocr}                                      & 35.52                    & 0.99                           & 0.84                             & 0.00                       & 0.00                        & 1.00                       & 231.65 \\
    \rowcolor{cvprblue!8}\textbf{OCR text + image + CR1R~\cite{S:easyocr}} & 35.53                    & 1.46                           & 1.32                             & 1.00                       & 1.00                        & 1.00                       & 335.75 \\
    Self-transcription text                                              & 22.81                    & 8.15                           & 5.93                             & 0.00                       & 0.00                        & 2.00                       & \textbf{0.00} \\
    Gold table text                                                      & \textbf{60.40}           & \textbf{0.11}                  & \textbf{0.10}                    & 0.00                       & 0.00                        & 1.00                       & \textbf{0.00} \\
    \bottomrule
  \end{tabular}
  \end{adjustbox}
  \caption{Text-first baselines on Qwen2.5-VL-7B~\cite{S:qwen2025qwen25vl}, table benchmarks: accuracy and cost, macro accuracy and per-question inference cost.}
  \label{tab:supp_tf_qwen7b_tables_cost}
\end{table}

\subsection{Beyond Charts and Tables: MME-RealWorld-Lite}
\label{supp:sec:mme}

We evaluate Qwen2.5-VL-3B, Qwen2.5-VL-7B, and InternVL3.5-8B on
MME-RealWorld-Lite~\cite{S:zhang2025mmerealworld}, which contains
1,919 multiple-choice questions across five real-world domains.
We use the \texttt{lmms-eval} prompts and score the predicted option
letter. Macro accuracy is the unweighted mean of the five domain
accuracies, rather than an average weighted by question count.
\Cref{tab:supp_mme_qwen3b,tab:supp_mme_qwen7b,tab:supp_mme_internvl8b}
report domain-level results.

CR1R improves macro accuracy over No crop by 2.90, 4.20, and 6.10
points on the three backbones, respectively.
The gains extend to autonomous driving, monitoring, and remote sensing
on every backbone. The largest domain-level gain is 11.40 points in
OCR with complex context on InternVL3.5-8B.
Relative-attention ViCrop is stronger than default CR1R in macro
accuracy on both Qwen backbones, while CR1R is slightly stronger on
InternVL3.5-8B (47.70\% versus 47.40\%).
These results show gains beyond chart and table QA relative to
global-only inference, but not a consistent advantage over all
cropping baselines.

\begin{table}[!htbp]
\centering
  \footnotesize
  \setlength{\tabcolsep}{3pt}
  \begin{adjustbox}{max width=\columnwidth}
  \begin{tabular}{@{}lrccc>{\columncolor{cvprblue!8}}c@{}}
    \toprule
    Domain                 & $n$   & \makecell{No crop} & \makecell{ViCrop\\rel-att\\\cite{S:zhang2025mllms}} & \makecell{ViCrop\\shared map\\\cite{S:zhang2025mllms}} & \makecell{\textbf{CR1R}} \\
    \midrule
    Autonomous Driving     & 750   & 27.10              & \textbf{29.30}                                    & 25.90                                                & 28.50 \\
    Diagram and Table      & 200   & \textbf{33.50}     & \textbf{33.50}                                    & 28.00                                                & \textbf{33.50} \\
    Monitoring             & 469   & 16.00              & \textbf{20.00}                                    & 13.60                                                & 17.10 \\
    OCR w/ Complex Context & 350   & 41.70              & \textbf{53.40}                                    & 42.60                                                & 49.40 \\
    Remote Sensing         & 150   & 17.30              & 20.70                                             & 19.30                                                & \textbf{21.30} \\
    \midrule
    Macro avg.             & 1,919 & 27.10              & \textbf{31.40}                                    & 25.90                                                & 30.00 \\
    \bottomrule
  \end{tabular}
  \end{adjustbox}
  \caption{MME-RealWorld-Lite~\cite{S:zhang2025mmerealworld} on Qwen2.5-VL-3B~\cite{S:qwen2025qwen25vl}: accuracy (\%) per domain. Macro accuracy weights the five domains equally; $n$ is the question count. Bold marks the highest accuracy in each row.}
  \label{tab:supp_mme_qwen3b}
\end{table}

\begin{table}[!htbp]
\centering
  \footnotesize
  \setlength{\tabcolsep}{3pt}
  \begin{adjustbox}{max width=\columnwidth}
  \begin{tabular}{@{}lrccc>{\columncolor{cvprblue!8}}c@{}}
    \toprule
    Domain                 & $n$   & \makecell{No crop} & \makecell{ViCrop\\rel-att\\\cite{S:zhang2025mllms}} & \makecell{ViCrop\\shared map\\\cite{S:zhang2025mllms}} & \makecell{\textbf{CR1R}} \\
    \midrule
    Autonomous Driving     & 750   & 22.40              & \textbf{27.10}                                    & 21.30                                                & 25.10 \\
    Diagram and Table      & 200   & 33.50              & 37.50                                             & \textbf{40.00}                                       & 37.50 \\
    Monitoring             & 469   & 18.10              & \textbf{26.40}                                    & 19.60                                                & 24.10 \\
    OCR w/ Complex Context & 350   & 46.00              & \textbf{58.60}                                    & 49.10                                                & 50.70 \\
    Remote Sensing         & 150   & 23.30              & \textbf{30.00}                                    & 20.70                                                & 27.30 \\
    \midrule
    Macro avg.             & 1,919 & 28.70              & \textbf{35.90}                                    & 30.10                                                & 32.90 \\
    \bottomrule
  \end{tabular}
  \end{adjustbox}
  \caption{MME-RealWorld-Lite~\cite{S:zhang2025mmerealworld} on Qwen2.5-VL-7B~\cite{S:qwen2025qwen25vl}: accuracy (\%) per domain. Macro accuracy weights the five domains equally; $n$ is the question count. Bold marks the highest accuracy in each row.}
  \label{tab:supp_mme_qwen7b}
\end{table}

\begin{table}[!htbp]
\centering
  \footnotesize
  \setlength{\tabcolsep}{3pt}
  \begin{adjustbox}{max width=\columnwidth}
  \begin{tabular}{@{}lrccc>{\columncolor{cvprblue!8}}c@{}}
    \toprule
    Domain                 & $n$   & \makecell{No crop} & \makecell{ViCrop\\rel-att\\\cite{S:zhang2025mllms}} & \makecell{ViCrop\\shared map\\\cite{S:zhang2025mllms}} & \makecell{\textbf{CR1R}} \\
    \midrule
    Autonomous Driving     & 750   & 33.70              & 35.60                                             & 36.90                                                & \textbf{37.40} \\
    Diagram and Table      & 200   & 39.50              & 49.50                                             & \textbf{50.00}                                       & 49.00 \\
    Monitoring             & 469   & 37.10              & 38.80                                             & \textbf{39.00}                                       & 38.80 \\
    OCR w/ Complex Context & 350   & 56.90              & \textbf{68.60}                                    & 65.40                                                & 68.30 \\
    Remote Sensing         & 150   & 40.70              & 44.70                                             & 41.30                                                & \textbf{45.00} \\
    \midrule
    Macro avg.             & 1,919 & 41.60              & 47.40                                             & 46.50                                                & \textbf{47.70} \\
    \bottomrule
  \end{tabular}
  \end{adjustbox}
  \caption{MME-RealWorld-Lite~\cite{S:zhang2025mmerealworld} on InternVL3.5-8B~\cite{S:wang2025internvl35}: accuracy (\%) per domain. Macro accuracy weights the five domains equally; $n$ is the question count. Bold marks the highest accuracy in each row.}
  \label{tab:supp_mme_internvl8b}
\end{table}

\subsection{Decomposition, Refinement, and Crop Count}
\label{supp:sec:components}

We vary the maximum component count $k$ and rank-1 blending weight
$\alpha$ on the five-benchmark ablation suite:
ChartQA~\cite{S:masry2022chartqa}, CharXiv~\cite{S:wang2024charxiv}, and
RefChartQA~\cite{S:vogel2025refchartqa} for charts, and
VWTQ~\cite{S:kim2024tablevqa} and HiTab~\cite{S:cheng2022hitab} for tables.
All cropping variants use the same grad-att input map.
The setting $\alpha=1$ retains the observed component scores,
$\alpha=0$ uses their rank-1 approximation, and the default
$\alpha=0.5$ blends the two.
\Cref{tab:supp_components} gives per-dataset accuracy and domain macro
averages, extending the main paper's ablation results.

Default CR1R is the most accurate setting on four of the five
benchmarks on Qwen2.5-VL-7B, and on RefChartQA and VWTQ on
Qwen2.5-VL-3B.
Allowing a third crop improves some datasets but does not consistently
improve the domain averages across backbones.
On RefChartQA, it increases the mean number of retained crops from
1.67 to 2.03 (\cref{tab:supp_crops}).
The default therefore does not maximize accuracy on every dataset;
it uses a common two-crop limit across benchmarks.

\begin{table*}[!tp]
  \centering
  \footnotesize
  \setlength{\tabcolsep}{4pt}
  \begin{adjustbox}{max width=\textwidth}
\begin{tabular}{@{}lrccccccc>{\columncolor{cvprblue!8}}c@{}}
    \toprule
    Dataset                               & $n$    & \makecell{No crop} & \makecell{ViCrop\\shared map\\\cite{S:zhang2025mllms}} & \makecell{$k{=}1$\\$\alpha{=}1$} & \makecell{$k{=}1$\\$\alpha{=}0.5$} & \makecell{$k{=}2$\\$\alpha{=}1$} & \makecell{$k{=}2$\\$\alpha{=}0$} & \makecell{$k{=}3$\\$\alpha{=}0.5$} & \makecell{\textbf{CR1R}\\$k{=}2$, $\alpha{=}0.5$} \\
    \midrule
    \multicolumn{10}{@{}l}{\emph{Qwen2.5-VL-3B~\cite{S:qwen2025qwen25vl}, charts}} \\
    ChartQA~\cite{S:masry2022chartqa}       & 2,500  & 78.04              & 78.52                                                & 79.00                            & 80.07                              & 79.77                            & 78.98                            & \textbf{81.99}                     & 81.01 \\
    CharXiv~\cite{S:wang2024charxiv}        & 4,000  & 54.42              & 54.10                                                & 53.60                            & 58.50                              & 55.43                            & 55.01                            & \textbf{61.54}                     & 59.77 \\
    RefChartQA~\cite{S:vogel2025refchartqa} & 11,690 & 74.11              & 73.83                                                & 73.80                            & 73.80                              & 74.00                            & 74.00                            & 73.90                              & \textbf{77.98} \\
    \midrule
    Macro avg.                            & 18,190 & 68.86              & 68.82                                                & 68.80                            & 70.80                              & 69.70                            & 69.30                            & 72.50                              & \textbf{72.92} \\
    \midrule
    \multicolumn{10}{@{}l}{\emph{Qwen2.5-VL-3B~\cite{S:qwen2025qwen25vl}, tables}} \\
    VWTQ~\cite{S:kim2024tablevqa}           & 750    & 46.27              & 45.73                                                & 46.10                            & 51.88                              & 48.01                            & 47.11                            & 53.23                              & \textbf{53.47} \\
    HiTab~\cite{S:cheng2022hitab}           & 1,576  & 16.37              & 20.56                                                & 19.90                            & 22.30                              & 21.09                            & 20.98                            & \textbf{23.88}                     & 22.90 \\
    \midrule
    Macro avg.                            & 2,326  & 31.32              & 33.15                                                & 33.00                            & 37.09                              & 34.55                            & 34.05                            & \textbf{38.56}                     & 38.19 \\
    \midrule
    \multicolumn{10}{@{}l}{\emph{Qwen2.5-VL-7B~\cite{S:qwen2025qwen25vl}, charts}} \\
    ChartQA~\cite{S:masry2022chartqa}       & 2,500  & 81.00              & 79.00                                                & 80.60                            & 80.30                              & 80.30                            & 80.50                            & 80.60                              & \textbf{83.30} \\
    CharXiv~\cite{S:wang2024charxiv}        & 4,000  & 47.00              & 43.80                                                & 43.30                            & 43.10                              & 45.40                            & 45.50                            & 47.00                              & \textbf{48.60} \\
    RefChartQA~\cite{S:vogel2025refchartqa} & 11,690 & 80.20              & 77.20                                                & 77.30                            & 77.20                              & 75.60                            & 76.00                            & 75.70                              & \textbf{83.80} \\
    \midrule
    Macro avg.                            & 18,190 & 69.40              & 66.70                                                & 67.10                            & 66.90                              & 67.10                            & 67.30                            & 67.80                              & \textbf{71.90} \\
    \midrule
    \multicolumn{10}{@{}l}{\emph{Qwen2.5-VL-7B~\cite{S:qwen2025qwen25vl}, tables}} \\
    VWTQ~\cite{S:kim2024tablevqa}           & 750    & 47.30              & 47.70                                                & 48.70                            & 48.30                              & 48.50                            & 48.90                            & 48.50                              & \textbf{51.70} \\
    HiTab~\cite{S:cheng2022hitab}           & 1,576  & 5.90               & 11.60                                                & 11.90                            & 11.90                              & 15.00                            & 15.20                            & \textbf{15.70}                     & 14.80 \\
    \midrule
    Macro avg.                            & 2,326  & 26.60              & 29.70                                                & 30.30                            & 30.10                              & 31.80                            & 32.10                            & 32.10                              & \textbf{33.30} \\
    \bottomrule
  \end{tabular}
\end{adjustbox}
  \caption{Per-dataset accuracy (\%) of the decomposition, refinement, and crop-count settings of Tab.~4. $k$: maximum number of components; $\alpha$: rank-1 blending weight (Eq.~(2)). $n$: number of questions.}
  \label{tab:supp_components}
\end{table*}

\subsection{Sensitivity to Processing Choices}
\label{supp:sec:sensitivity}

We test alternatives to each processing stage on Qwen2.5-VL-3B
using the same five-benchmark ablation suite.
Only one stage changes at a time; all other settings remain at
the default configuration.
\Cref{tab:supp_design_charts,tab:supp_design_tables} report the
accuracy changes and paired comparisons.

\paragraph{Processing alternatives.}
We compare median rectification,
$[M-\operatorname{median}(M)]_+$, with no subtraction ($[M]_+$),
subtraction of the 0.75-quantile, and z-score rectification.
For the visual-support gate, we compare the default quantile
$\tau=0.55$ with disabling the gate and using $\tau=0.45$ or $0.65$.
We replace Otsu's threshold~\cite{S:otsu1979threshold} with
EGG's elbow rule~\cite{S:groepl2026egg}, the mean, or the 0.90-quantile.
We replace 8-connected grouping~\cite{S:rosenfeld1970connectivity}
with 4-connected grouping, DBSCAN~\cite{S:ester1996dbscan}
($\varepsilon=2$, at least 2 samples), or one region per local maximum.
Finally, we vary the smoothing width from $\sigma=1$ to
$\sigma\in\{0,0.5,2\}$.

\paragraph{Accuracy and statistical comparisons.}
We report $\Delta$ as alternative accuracy minus default CR1R accuracy,
in percentage points. Where per-question records are available,
we use a two-sided exact McNemar test~\cite{S:mcnemar1947} and apply
Holm adjustment~\cite{S:holm1979} within each processing stage, as
reported in the tables.
Comparisons marked $^{\dagger}$ come from earlier evaluations without
per-question records. They provide aggregate accuracy differences
only and are excluded from the paired tests.

Across the 75 reported comparisons, 74 alternatives have lower
accuracy and one ties the default. The tie is 4-connected grouping
on VWTQ, for which no question changes correctness.
Of the 63 paired comparisons, 42 remain significant after Holm
adjustment. These findings apply to the tested alternatives and
benchmarks, not to all possible processing configurations.
The largest drops occur on VWTQ when rectification or smoothing is
removed ($-3.60$ and $-3.47$ points). Changes to the grouping rule
generally have smaller effects.

\begin{table*}[!tp]
  \centering
  \footnotesize
  \setlength{\tabcolsep}{4pt}
  \begin{adjustbox}{max width=\textwidth}
\begin{tabular}{@{}llrrrrr@{}}
    \toprule
    Dataset ($n$)                                  & Comparison (A vs.\ B)                                              & $\Delta$            & W   & L   & $p$      & $p_{\mathrm{Holm}}$ \\
    \midrule
    \multicolumn{7}{@{}l}{\textit{Stage: rectify}} \\
    ChartQA~\cite{S:masry2022chartqa} (2,500)        & CR1R, rectify: none vs.\ CR1R                                      & $-0.64$             & 13  & 29  & 0.020    & 0.039$^{*}$ \\
                                                   & CR1R, rectify: $Q_{0.75}$ vs.\ CR1R                                & $-0.44$             & 8   & 19  & 0.052    & 0.052 \\
                                                   & CR1R, rectify: z-score vs.\ CR1R                                   & $-1.20$             & 9   & 39  & $<$0.001 & $<$0.001$^{*}$ \\
    CharXiv~\cite{S:wang2024charxiv} (4,000)         & CR1R, rectify: none vs.\ CR1R                                      & $-1.43$             & 19  & 76  & $<$0.001 & $<$0.001$^{*}$ \\
                                                   & CR1R, rectify: $Q_{0.75}$ vs.\ CR1R                                & $-1.65$             & 17  & 83  & $<$0.001 & $<$0.001$^{*}$ \\
                                                   & CR1R, rectify: z-score vs.\ CR1R                                   & $-1.27$             & 29  & 80  & $<$0.001 & $<$0.001$^{*}$ \\
    RefChartQA~\cite{S:vogel2025refchartqa} (11,690) & CR1R, rectify: none vs.\ CR1R                                      & $-0.67$             & 34  & 112 & $<$0.001 & $<$0.001$^{*}$ \\
                                                   & CR1R, rectify: $Q_{0.75}$ vs.\ CR1R                                & $-0.89$             & 30  & 134 & $<$0.001 & $<$0.001$^{*}$ \\
                                                   & CR1R, rectify: z-score vs.\ CR1R                                   & $-0.94$             & 35  & 145 & $<$0.001 & $<$0.001$^{*}$ \\
    \midrule
    \multicolumn{7}{@{}l}{\textit{Stage: visual-support gate}} \\
    ChartQA~\cite{S:masry2022chartqa} (2,500)        & CR1R, gate off vs.\ CR1R                                           & $-1.13$$^{\dagger}$ & n/a & n/a & n/a      & n/a \\
                                                   & CR1R, gate $\tau{=}0.45$ vs.\ CR1R                                 & $-0.88$             & 13  & 35  & 0.002    & 0.008$^{*}$ \\
                                                   & CR1R, gate $\tau{=}0.65$ vs.\ CR1R                                 & $-0.44$             & 16  & 27  & 0.126    & 0.379 \\
    CharXiv~\cite{S:wang2024charxiv} (4,000)         & CR1R, gate off vs.\ CR1R                                           & $-3.32$$^{\dagger}$ & n/a & n/a & n/a      & n/a \\
                                                   & CR1R, gate $\tau{=}0.45$ vs.\ CR1R                                 & $-1.50$             & 58  & 118 & $<$0.001 & $<$0.001$^{*}$ \\
                                                   & CR1R, gate $\tau{=}0.65$ vs.\ CR1R                                 & $-1.45$             & 64  & 122 & $<$0.001 & $<$0.001$^{*}$ \\
    RefChartQA~\cite{S:vogel2025refchartqa} (11,690) & CR1R, gate off vs.\ CR1R                                           & $-1.96$             & 122 & 351 & $<$0.001 & $<$0.001$^{*}$ \\
                                                   & CR1R, gate $\tau{=}0.45$ vs.\ CR1R                                 & $-0.57$             & 64  & 131 & $<$0.001 & $<$0.001$^{*}$ \\
                                                   & CR1R, gate $\tau{=}0.65$ vs.\ CR1R                                 & $-0.81$             & 55  & 150 & $<$0.001 & $<$0.001$^{*}$ \\
    \midrule
    \multicolumn{7}{@{}l}{\textit{Stage: threshold}} \\
    ChartQA~\cite{S:masry2022chartqa} (2,500)        & CR1R, threshold: elbow~\cite{S:groepl2026egg} vs.\ CR1R              & $-0.76$             & 28  & 47  & 0.037    & 0.074 \\
                                                   & CR1R, threshold: mean vs.\ CR1R                                    & $-0.68$             & 12  & 29  & 0.012    & 0.035$^{*}$ \\
                                                   & CR1R, threshold: $Q_{0.90}$ vs.\ CR1R                              & $-0.32$             & 13  & 21  & 0.229    & 0.229 \\
    CharXiv~\cite{S:wang2024charxiv} (4,000)         & CR1R, threshold: elbow~\cite{S:groepl2026egg} vs.\ CR1R              & $-1.48$             & 27  & 86  & $<$0.001 & $<$0.001$^{*}$ \\
                                                   & CR1R, threshold: mean vs.\ CR1R                                    & $-2.35$             & 34  & 128 & $<$0.001 & $<$0.001$^{*}$ \\
                                                   & CR1R, threshold: $Q_{0.90}$ vs.\ CR1R                              & $-1.62$             & 36  & 101 & $<$0.001 & $<$0.001$^{*}$ \\
    RefChartQA~\cite{S:vogel2025refchartqa} (11,690) & CR1R, threshold: elbow~\cite{S:groepl2026egg} vs.\ CR1R              & $-0.85$             & 100 & 199 & $<$0.001 & $<$0.001$^{*}$ \\
                                                   & CR1R, threshold: mean vs.\ CR1R                                    & $-1.27$             & 134 & 282 & $<$0.001 & $<$0.001$^{*}$ \\
                                                   & CR1R, threshold: $Q_{0.90}$ vs.\ CR1R                              & $-1.27$             & 56  & 204 & $<$0.001 & $<$0.001$^{*}$ \\
    \midrule
    \multicolumn{7}{@{}l}{\textit{Stage: grouping}} \\
    ChartQA~\cite{S:masry2022chartqa} (2,500)        & CR1R, grouping: 4-conn.~\cite{S:rosenfeld1970connectivity} vs.\ CR1R & $-0.36$             & 1   & 10  & 0.012    & 0.075 \\
                                                   & CR1R, grouping: DBSCAN~\cite{S:ester1996dbscan} vs.\ CR1R            & $-0.36$             & 2   & 11  & 0.022    & 0.112 \\
                                                   & CR1R, grouping: peaks vs.\ CR1R                                    & $-0.32$             & 2   & 10  & 0.039    & 0.154 \\
    CharXiv~\cite{S:wang2024charxiv} (4,000)         & CR1R, grouping: 4-conn.~\cite{S:rosenfeld1970connectivity} vs.\ CR1R & $-0.33$             & 2   & 15  & 0.002    & 0.019$^{*}$ \\
                                                   & CR1R, grouping: DBSCAN~\cite{S:ester1996dbscan} vs.\ CR1R            & $-0.38$             & 8   & 23  & 0.011    & 0.075 \\
                                                   & CR1R, grouping: peaks vs.\ CR1R                                    & $-1.10$             & 27  & 71  & $<$0.001 & $<$0.001$^{*}$ \\
    RefChartQA~\cite{S:vogel2025refchartqa} (11,690) & CR1R, grouping: 4-conn.~\cite{S:rosenfeld1970connectivity} vs.\ CR1R & $-0.07$             & 9   & 17  & 0.169    & 0.210 \\
                                                   & CR1R, grouping: DBSCAN~\cite{S:ester1996dbscan} vs.\ CR1R            & $-0.11$             & 21  & 34  & 0.105    & 0.210 \\
                                                   & CR1R, grouping: peaks vs.\ CR1R                                    & $-0.20$             & 59  & 82  & 0.064    & 0.191 \\
    \midrule
    \multicolumn{7}{@{}l}{\textit{Stage: smoothing}} \\
    ChartQA~\cite{S:masry2022chartqa} (2,500)        & CR1R, $\sigma{=}0$ vs.\ CR1R                                       & $-0.96$             & 21  & 45  & 0.004    & 0.021$^{*}$ \\
                                                   & CR1R, $\sigma{=}0.5$ vs.\ CR1R                                     & $-0.86$$^{\dagger}$ & n/a & n/a & n/a      & n/a \\
                                                   & CR1R, $\sigma{=}2$ vs.\ CR1R                                       & $-1.41$$^{\dagger}$ & n/a & n/a & n/a      & n/a \\
    CharXiv~\cite{S:wang2024charxiv} (4,000)         & CR1R, $\sigma{=}0$ vs.\ CR1R                                       & $-2.38$             & 67  & 162 & $<$0.001 & $<$0.001$^{*}$ \\
                                                   & CR1R, $\sigma{=}0.5$ vs.\ CR1R                                     & $-0.87$$^{\dagger}$ & n/a & n/a & n/a      & n/a \\
                                                   & CR1R, $\sigma{=}2$ vs.\ CR1R                                       & $-1.32$$^{\dagger}$ & n/a & n/a & n/a      & n/a \\
    RefChartQA~\cite{S:vogel2025refchartqa} (11,690) & CR1R, $\sigma{=}0$ vs.\ CR1R                                       & $-1.69$             & 162 & 360 & $<$0.001 & $<$0.001$^{*}$ \\
                                                   & CR1R, $\sigma{=}0.5$ vs.\ CR1R                                     & $-1.66$             & 133 & 327 & $<$0.001 & $<$0.001$^{*}$ \\
                                                   & CR1R, $\sigma{=}2$ vs.\ CR1R                                       & $-0.77$             & 110 & 200 & $<$0.001 & $<$0.001$^{*}$ \\
    \bottomrule
  \end{tabular}
\end{adjustbox}
  \caption{Processing choices on Qwen2.5-VL-3B~\cite{S:qwen2025qwen25vl}, chart benchmarks: each variant (A) \vs default CR1R (B). $\Delta$: accuracy of A minus accuracy of B, in points; W (L): questions answered correctly by A only (B only); $p$: two-sided exact McNemar test~\cite{S:mcnemar1947}; $^{*}$: $p_{\mathrm{Holm}}<0.05$ after Holm adjustment~\cite{S:holm1979} within each stage. $^{\dagger}$: comparison from an earlier, unpaired evaluation; $\Delta$ is the difference of the reported accuracies, and W, L and $p$ are not available.}
  \label{tab:supp_design_charts}
\end{table*}

\begin{table*}[!tp]
  \centering
  \footnotesize
  \setlength{\tabcolsep}{4pt}
  \begin{adjustbox}{max width=\textwidth}
\begin{tabular}{@{}llrrrrr@{}}
    \toprule
    Dataset ($n$)                       & Comparison (A vs.\ B)                                              & $\Delta$            & W   & L   & $p$      & $p_{\mathrm{Holm}}$ \\
    \midrule
    \multicolumn{7}{@{}l}{\textit{Stage: rectify}} \\
    VWTQ~\cite{S:kim2024tablevqa} (750)   & CR1R, rectify: none vs.\ CR1R                                      & $-3.60$             & 12  & 39  & $<$0.001 & 0.001$^{*}$ \\
                                        & CR1R, rectify: $Q_{0.75}$ vs.\ CR1R                                & $-3.33$             & 9   & 34  & $<$0.001 & 0.001$^{*}$ \\
                                        & CR1R, rectify: z-score vs.\ CR1R                                   & $-2.00$             & 8   & 23  & 0.011    & 0.021$^{*}$ \\
    HiTab~\cite{S:cheng2022hitab} (1,576) & CR1R, rectify: none vs.\ CR1R                                      & $-1.40$             & 13  & 35  & 0.002    & 0.006$^{*}$ \\
                                        & CR1R, rectify: $Q_{0.75}$ vs.\ CR1R                                & $-1.14$             & 16  & 34  & 0.015    & 0.021$^{*}$ \\
                                        & CR1R, rectify: z-score vs.\ CR1R                                   & $-1.27$             & 8   & 28  & 0.001    & 0.005$^{*}$ \\
    \midrule
    \multicolumn{7}{@{}l}{\textit{Stage: visual-support gate}} \\
    VWTQ~\cite{S:kim2024tablevqa} (750)   & CR1R, gate off vs.\ CR1R                                           & $-2.54$$^{\dagger}$ & n/a & n/a & n/a      & n/a \\
                                        & CR1R, gate $\tau{=}0.45$ vs.\ CR1R                                 & $-3.07$             & 8   & 31  & $<$0.001 & 0.002$^{*}$ \\
                                        & CR1R, gate $\tau{=}0.65$ vs.\ CR1R                                 & $-2.53$             & 11  & 30  & 0.004    & 0.022$^{*}$ \\
    HiTab~\cite{S:cheng2022hitab} (1,576) & CR1R, gate off vs.\ CR1R                                           & $-1.40$$^{\dagger}$ & n/a & n/a & n/a      & n/a \\
                                        & CR1R, gate $\tau{=}0.45$ vs.\ CR1R                                 & $-0.44$             & 15  & 22  & 0.324    & 1.000 \\
                                        & CR1R, gate $\tau{=}0.65$ vs.\ CR1R                                 & $-0.38$             & 27  & 33  & 0.519    & 1.000 \\
    \midrule
    \multicolumn{7}{@{}l}{\textit{Stage: threshold}} \\
    VWTQ~\cite{S:kim2024tablevqa} (750)   & CR1R, threshold: elbow~\cite{S:groepl2026egg} vs.\ CR1R              & $-0.80$             & 7   & 13  & 0.263    & 0.526 \\
                                        & CR1R, threshold: mean vs.\ CR1R                                    & $-2.80$             & 11  & 32  & 0.002    & 0.010$^{*}$ \\
                                        & CR1R, threshold: $Q_{0.90}$ vs.\ CR1R                              & $-0.80$             & 18  & 24  & 0.441    & 0.526 \\
    HiTab~\cite{S:cheng2022hitab} (1,576) & CR1R, threshold: elbow~\cite{S:groepl2026egg} vs.\ CR1R              & $-0.76$             & 12  & 24  & 0.065    & 0.196 \\
                                        & CR1R, threshold: mean vs.\ CR1R                                    & $-2.35$             & 23  & 60  & $<$0.001 & $<$0.001$^{*}$ \\
                                        & CR1R, threshold: $Q_{0.90}$ vs.\ CR1R                              & $-1.52$             & 21  & 45  & 0.004    & 0.017$^{*}$ \\
    \midrule
    \multicolumn{7}{@{}l}{\textit{Stage: grouping}} \\
    VWTQ~\cite{S:kim2024tablevqa} (750)   & CR1R, grouping: 4-conn.~\cite{S:rosenfeld1970connectivity} vs.\ CR1R & $+0.00$             & 0   & 0   & 1.000    & 1.000 \\
                                        & CR1R, grouping: DBSCAN~\cite{S:ester1996dbscan} vs.\ CR1R            & $-1.60$             & 3   & 15  & 0.008    & 0.045$^{*}$ \\
                                        & CR1R, grouping: peaks vs.\ CR1R                                    & $-1.20$             & 10  & 19  & 0.136    & 0.408 \\
    HiTab~\cite{S:cheng2022hitab} (1,576) & CR1R, grouping: 4-conn.~\cite{S:rosenfeld1970connectivity} vs.\ CR1R & $-0.32$             & 2   & 7   & 0.180    & 0.408 \\
                                        & CR1R, grouping: DBSCAN~\cite{S:ester1996dbscan} vs.\ CR1R            & $-0.57$             & 4   & 13  & 0.049    & 0.245 \\
                                        & CR1R, grouping: peaks vs.\ CR1R                                    & $-0.70$             & 8   & 19  & 0.052    & 0.245 \\
    \midrule
    \multicolumn{7}{@{}l}{\textit{Stage: smoothing}} \\
    VWTQ~\cite{S:kim2024tablevqa} (750)   & CR1R, $\sigma{=}0$ vs.\ CR1R                                       & $-3.47$             & 17  & 43  & 0.001    & 0.005$^{*}$ \\
                                        & CR1R, $\sigma{=}0.5$ vs.\ CR1R                                     & $-0.67$$^{\dagger}$ & n/a & n/a & n/a      & n/a \\
                                        & CR1R, $\sigma{=}2$ vs.\ CR1R                                       & $-0.17$$^{\dagger}$ & n/a & n/a & n/a      & n/a \\
    HiTab~\cite{S:cheng2022hitab} (1,576) & CR1R, $\sigma{=}0$ vs.\ CR1R                                       & $-1.90$             & 16  & 46  & $<$0.001 & 0.001$^{*}$ \\
                                        & CR1R, $\sigma{=}0.5$ vs.\ CR1R                                     & $-0.40$$^{\dagger}$ & n/a & n/a & n/a      & n/a \\
                                        & CR1R, $\sigma{=}2$ vs.\ CR1R                                       & $-0.10$$^{\dagger}$ & n/a & n/a & n/a      & n/a \\
    \bottomrule
  \end{tabular}
\end{adjustbox}
  \caption{Processing choices on Qwen2.5-VL-3B~\cite{S:qwen2025qwen25vl}, table benchmarks: each variant (A) \vs default CR1R (B). $\Delta$: accuracy of A minus accuracy of B, in points; W (L): questions answered correctly by A only (B only); $p$: two-sided exact McNemar test~\cite{S:mcnemar1947}; $^{*}$: $p_{\mathrm{Holm}}<0.05$ after Holm adjustment~\cite{S:holm1979} within each stage. $^{\dagger}$: comparison from an earlier, unpaired evaluation; $\Delta$ is the difference of the reported accuracies, and W, L and $p$ are not available.}
  \label{tab:supp_design_tables}
\end{table*}

\paragraph{Crop coverage and size.}
\Cref{tab:supp_crops} reports crop statistics on the 11,690 RefChartQA
questions using Qwen2.5-VL-3B. It includes the shared-map control,
the component-count and blending variants, and the processing alternatives.
Unless specified otherwise, $\alpha=0.5$.
Evidence coverage is the fraction of the annotated evidence area
(the union of evidence boxes) contained in the union of selected crops.
Image area cropped is the fraction of the global image contained in
that crop union. These are final-crop statistics, distinct from the
processed-map alignment measurements in the main paper.

Default CR1R covers 26.92\% of the annotated evidence while cropping
21.79\% of the image, with 1.67 crops per question.
The shared-map control covers 20.88\% of the evidence and 16.52\% of
the image with one crop.
Higher coverage can also accompany larger crops: mean thresholding
covers 35.57\% of the evidence but crops 26.33\% of the image,
without improving accuracy in the sensitivity comparison.
Coverage should therefore be read alongside crop size and QA accuracy.
Disabling the gate increases the cropped image area to 24.40\%,
while removing smoothing reduces the mean crop count to 1.11.

\begin{table}[!htbp]
  \centering
  \footnotesize
  \setlength{\tabcolsep}{3pt}
  \begin{adjustbox}{max width=\columnwidth}
\begin{tabular}{@{}lrrr@{}}
    \toprule
    Method                                                   & \makecell{Evidence area\\covered (\%)} & \makecell{Image area\\cropped (\%)} & \makecell{Crops per\\question} \\
    \midrule
    ViCrop shared map~\cite{S:zhang2025mllms}                  & 20.88                                  & 16.52                               & 1.00 \\
    \rowcolor{cvprblue!8}\textbf{CR1R}                       & 26.92                                  & 21.79                               & 1.67 \\
    CR1R $k{=}1,\alpha{=}1$                                  & 16.28                                  & 13.47                               & 1.00 \\
    CR1R $k{=}1$                                             & 16.40                                  & 13.52                               & 1.00 \\
    CR1R $k{=}2,\alpha{=}1$                                  & 26.53                                  & 21.58                               & 1.67 \\
    CR1R $k{=}3$                                             & 31.46                                  & 25.65                               & 2.03 \\
    CR1R $k{=}2,\alpha{=}0$                                  & 26.91                                  & 21.77                               & 1.67 \\
    CR1R, rectify: none                                      & 27.92                                  & 22.24                               & 1.70 \\
    CR1R, rectify: $Q_{0.75}$                                & 25.55                                  & 21.08                               & 1.62 \\
    CR1R, rectify: z-score                                   & 25.50                                  & 20.97                               & 1.61 \\
    CR1R, gate off                                           & 25.71                                  & 24.40                               & 1.89 \\
    CR1R, gate $\tau{=}0.45$                                 & 27.82                                  & 22.37                               & 1.72 \\
    CR1R, gate $\tau{=}0.65$                                 & 25.47                                  & 20.97                               & 1.61 \\
    CR1R, threshold: elbow~\cite{S:groepl2026egg}              & 33.28                                  & 25.54                               & 1.96 \\
    CR1R, threshold: mean                                    & 35.57                                  & 26.33                               & 1.98 \\
    CR1R, threshold: $Q_{0.90}$                              & 32.54                                  & 25.40                               & 1.96 \\
    CR1R, grouping: 4-conn.~\cite{S:rosenfeld1970connectivity} & 26.90                                  & 21.79                               & 1.67 \\
    CR1R, grouping: DBSCAN~\cite{S:ester1996dbscan}            & 26.94                                  & 21.79                               & 1.67 \\
    CR1R, grouping: peaks                                    & 26.73                                  & 21.60                               & 1.68 \\
    CR1R, $\sigma{=}0$                                       & 21.83                                  & 16.70                               & 1.11 \\
    CR1R, $\sigma{=}0.5$                                     & 23.55                                  & 18.14                               & 1.30 \\
    CR1R, $\sigma{=}2$                                       & 23.95                                  & 20.04                               & 1.50 \\
    \bottomrule
  \end{tabular}
\end{adjustbox}
  \caption{Crop statistics on RefChartQA~\cite{S:vogel2025refchartqa} (11,690 questions), Qwen2.5-VL-3B~\cite{S:qwen2025qwen25vl}: share of the annotated evidence area covered by the crops, share of the image area cropped, and mean crops per question.}
  \label{tab:supp_crops}
\end{table}

%% file: supp/D_qualitative.tex
\clearpage
\section{Additional Qualitative Examples}
\label{supp:sec:qualitative}

We present ten selected examples from
VWTQ~\cite{S:kim2024tablevqa} and
CharXiv~\cite{S:wang2024charxiv} in which CR1R answers
correctly and the ViCrop shared-map control does not.
These examples illustrate two benefits: bringing
separated evidence into complementary views and
placing a crop on the relevant region.

In each figure, the top row shows the ViCrop
shared-map control~\cite{S:zhang2025mllms} and the
bottom row shows CR1R.
Both start from the same median-rectified grad-att
map \(R\).
The control selects a window directly from \(R\),
whereas CR1R gates, decomposes, and refines the map
before selecting crops.
Each overlay shows the map used for window selection,
and the right-hand panels show the resulting crops.
The global image remains available in both answer
prompts.
These are illustrative success cases, not an estimate
of how frequently each behavior occurs.

\subsection{Tables: Evidence Coverage and Crop \texorpdfstring{\mbox{Placement}}{Placement}}%
\label{supp:sec:qualitative:tables}

\begin{figure*}[!tp]
  \centering
  \includegraphics[width=\textwidth]{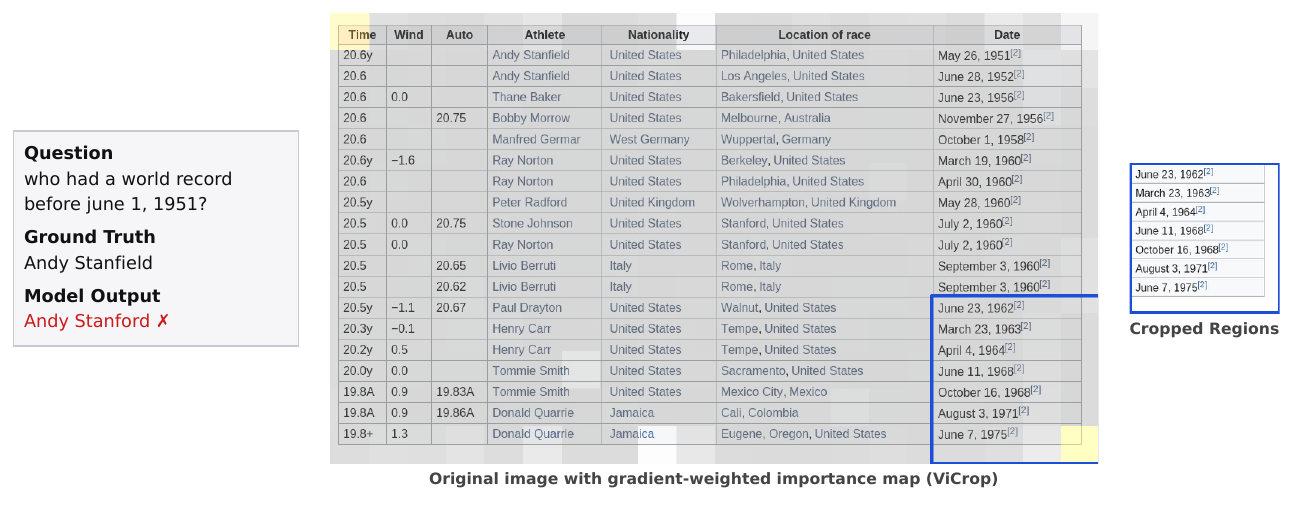}\\[2pt]
  \includegraphics[width=\textwidth]{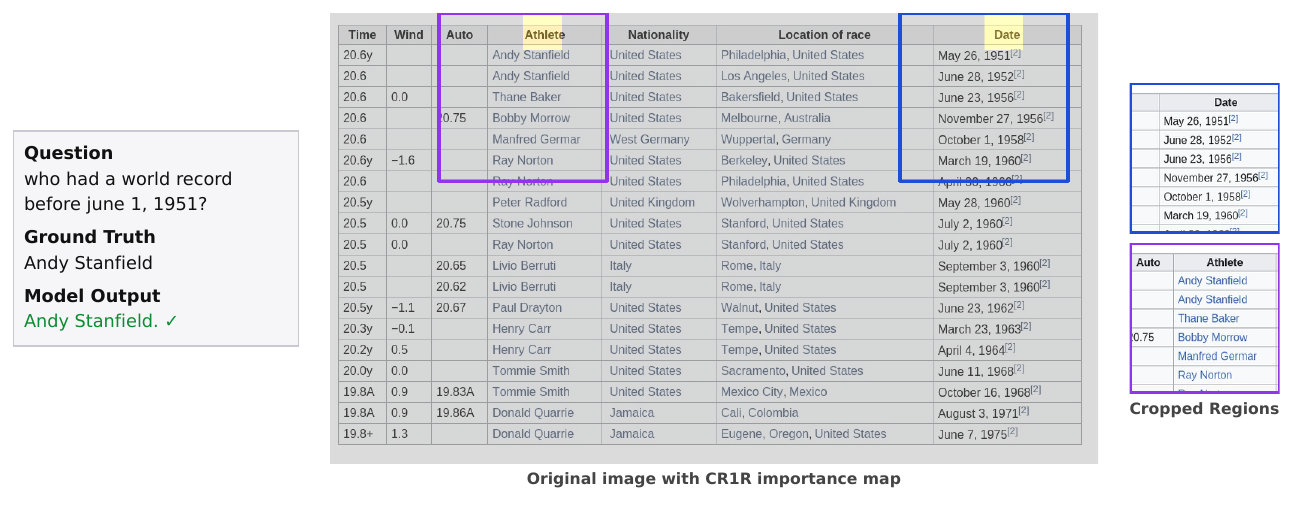}
  \caption{%
    \textbf{Identifying an athlete under a date condition.}
    The ViCrop shared-map control~\cite{S:zhang2025mllms}
    crops the Date column over later rows, covering
    1962--1975, and the model answers
    ``Andy Stanford.''
    CR1R provides separate views of the Athlete and
    Date columns over the earlier rows, including
    the relevant 1951 entry.
    The model answers ``Andy Stanfield,'' matching
    the reference.%
  }
  \label{fig:supp_table1}
\end{figure*}

\begin{figure*}[!tp]
  \centering
  \includegraphics[width=\textwidth]{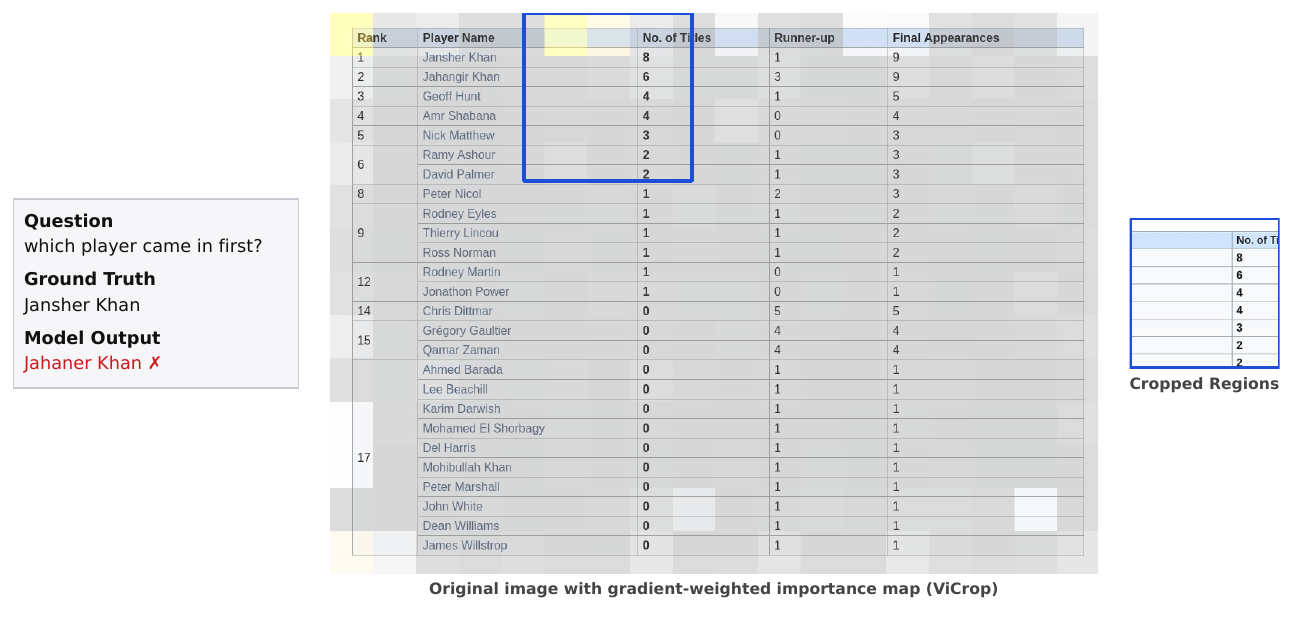}\\[2pt]
  \includegraphics[width=\textwidth]{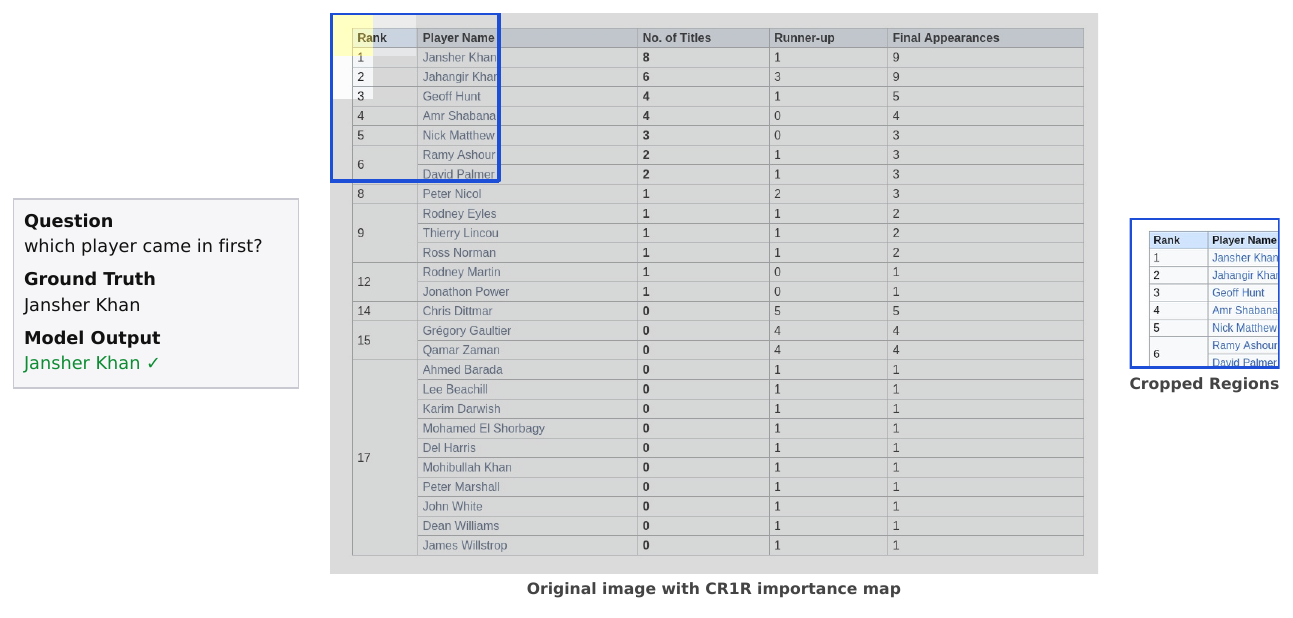}
  \caption{%
    \textbf{Reading the first-ranked player's name.}
    The ViCrop shared-map control~\cite{S:zhang2025mllms}
    crops the No.\ of Titles column without the
    player names, and the model answers
    ``Jahaner Khan.''
    CR1R selects one crop covering the Rank and
    Player Name columns, and the model correctly
    answers ``Jansher Khan.''
    This example illustrates improved crop placement
    without an increase in crop count.%
  }
  \label{fig:supp_table2}
\end{figure*}

\begin{figure*}[!tp]
  \centering
  \includegraphics[width=\textwidth]{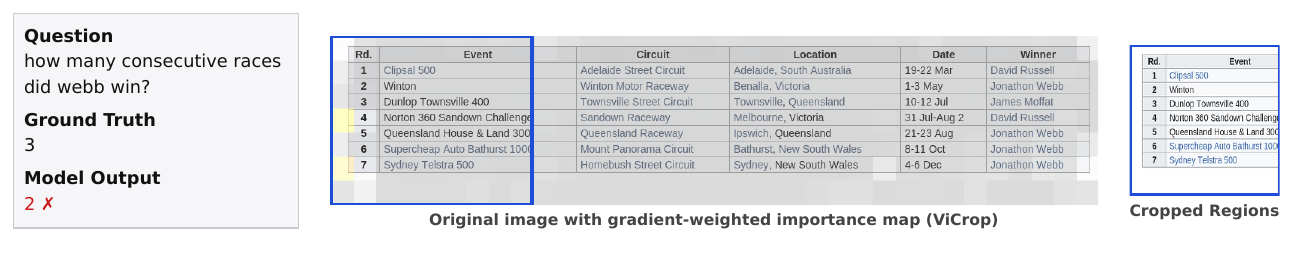}\\[2pt]
  \includegraphics[width=\textwidth]{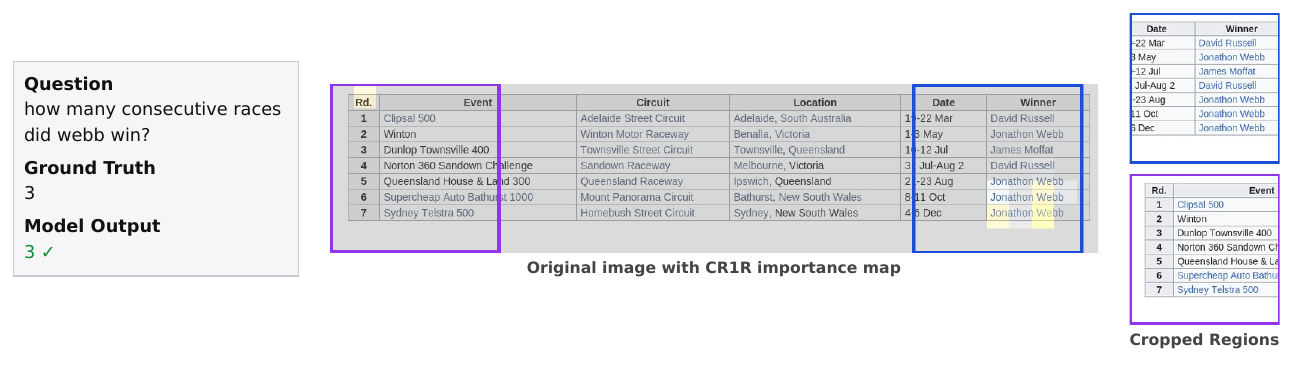}
  \caption{%
    \textbf{Counting consecutive wins.}
    The question asks how many consecutive races
    Webb won.
    The ViCrop shared-map control~\cite{S:zhang2025mllms}
    crops the Rd.\ and Event columns, excluding the
    Winner column from its crop, and the model
    answers 2.
    CR1R's second crop includes the Date and Winner
    columns, and the model correctly answers 3.%
  }
  \label{fig:supp_table3}
\end{figure*}

\begin{figure*}[!tp]
  \centering
  \includegraphics[width=\textwidth]{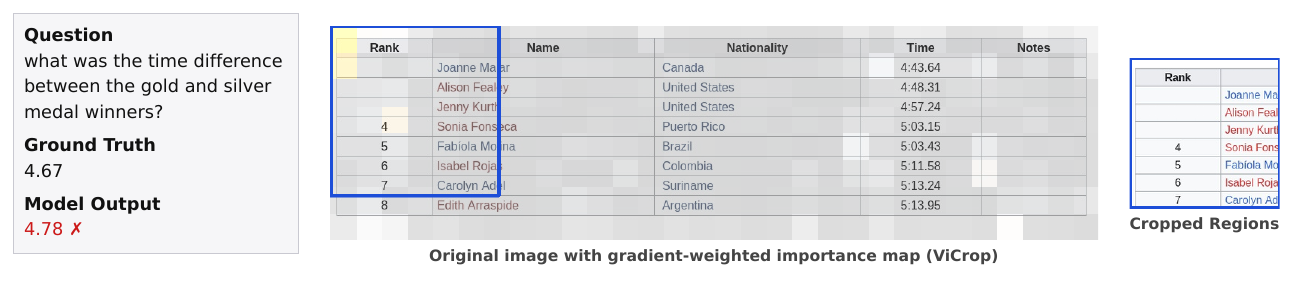}\\[2pt]
  \includegraphics[width=\textwidth]{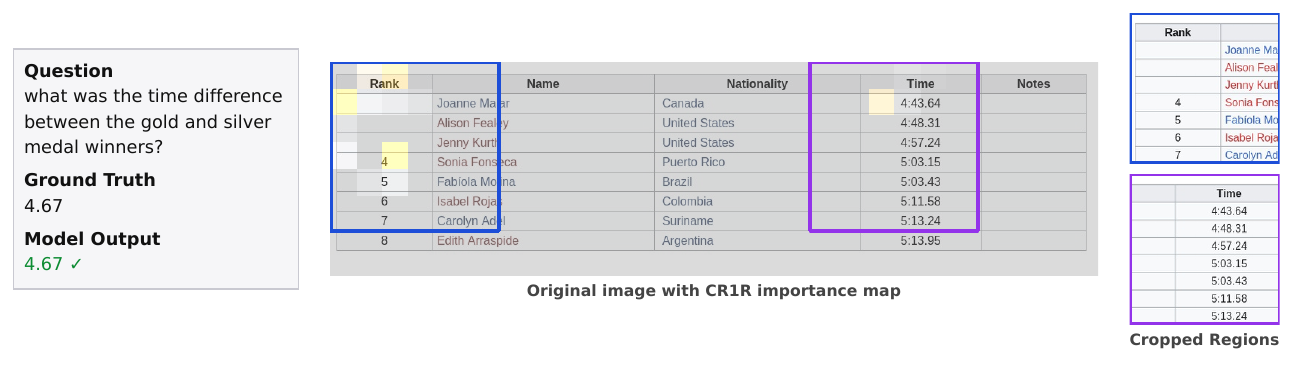}
  \caption{%
    \textbf{Comparing gold- and silver-medal times.}
    The Rank column identifies the two medalists,
    and the Time column contains the values to
    compare.
    The ViCrop shared-map control~\cite{S:zhang2025mllms}
    crops Rank without Time, and the model answers
    4.78.
    CR1R's crops cover both columns, and the model
    correctly answers 4.67.%
  }
  \label{fig:supp_table7}
\end{figure*}

\begin{figure*}[!tp]
  \centering
  \includegraphics[width=\textwidth]{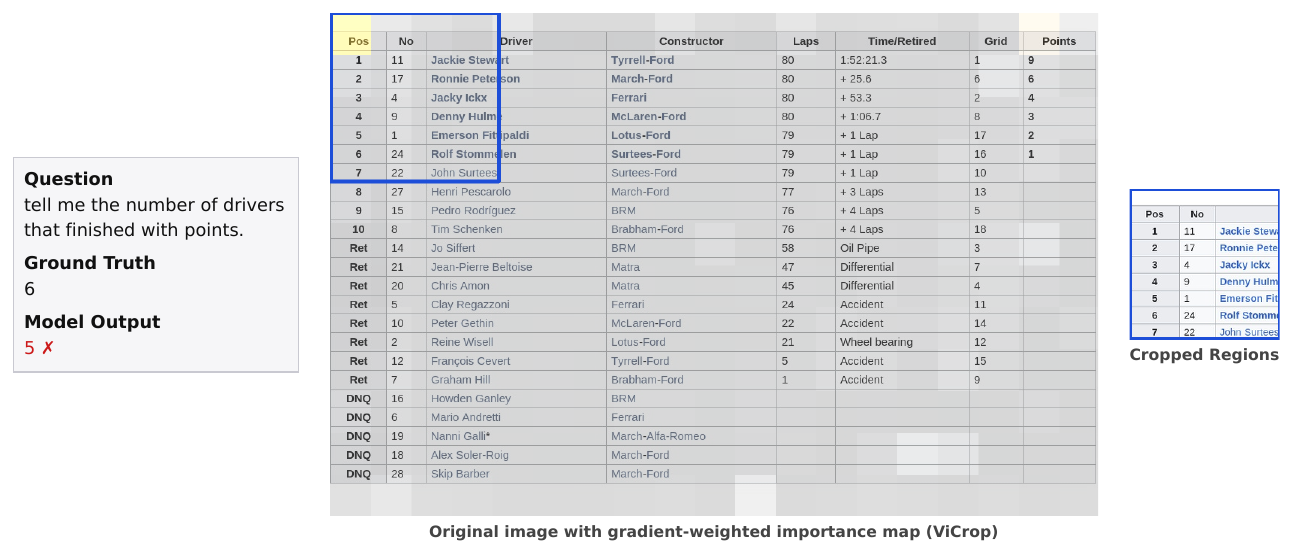}\\[2pt]
  \includegraphics[width=\textwidth]{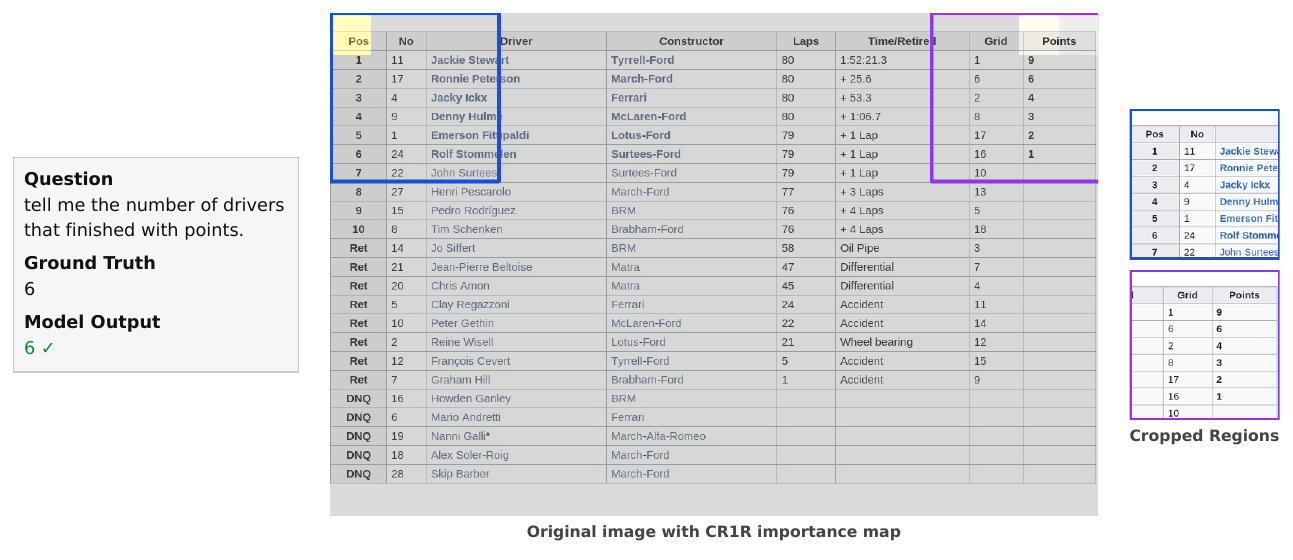}
  \caption{%
    \textbf{Counting drivers who scored points.}
    The relevant Points column lies at the right
    edge of the table.
    The ViCrop shared-map control~\cite{S:zhang2025mllms}
    crops only the left-hand columns, and the model
    answers 5.
    CR1R's second crop includes the Grid and Points
    columns, and the model correctly answers 6.%
  }
  \label{fig:supp_table5}
\end{figure*}

The table examples illustrate both complementary
column views and more precise placement of a single
crop.
Separate views can expose the columns needed to
identify entries and read their values
(\cref{fig:supp_table1,fig:supp_table7}), or bring
a relevant column into view for counting
(\cref{fig:supp_table3,fig:supp_table5}).
However, multiple crops are not always necessary:
in \cref{fig:supp_table2}, one crop covers both the
rank and player-name columns.

\subsection{Charts: Target Subplots and Chart Elements}
\label{supp:sec:qualitative:charts}

\begin{figure*}[!tp]
  \centering
  \includegraphics[width=\textwidth]{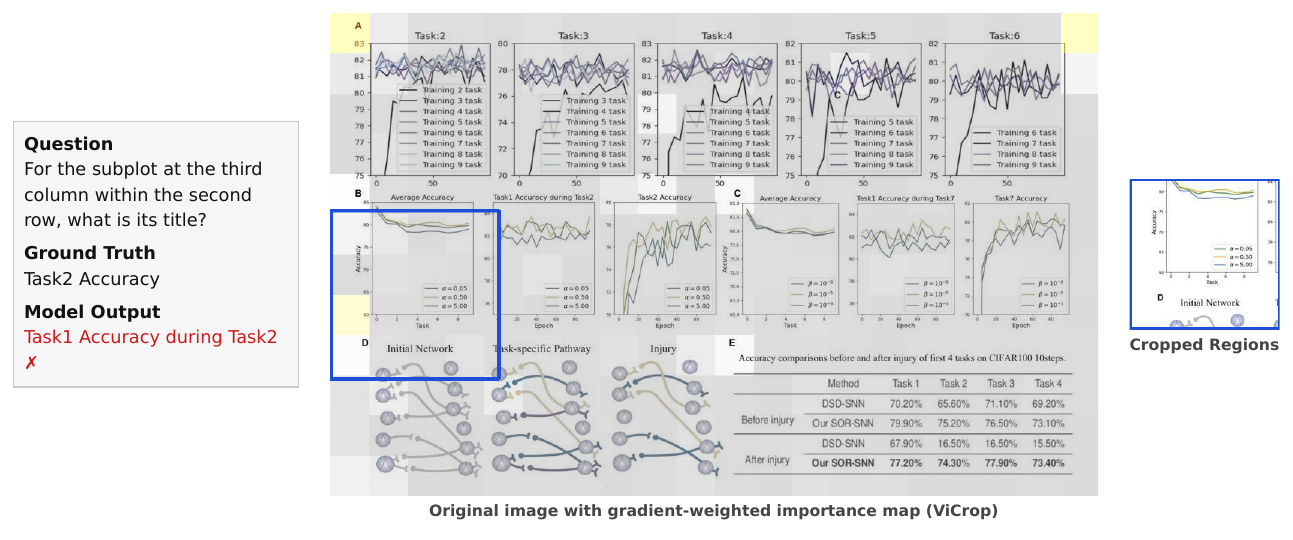}\\[2pt]
  \includegraphics[width=\textwidth]{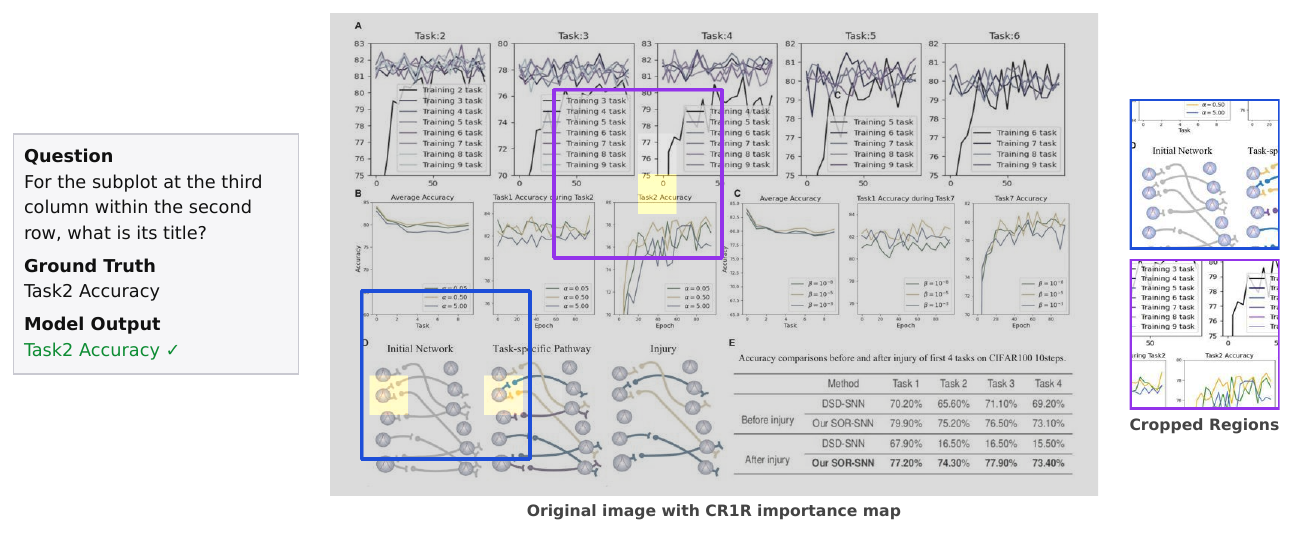}
  \caption{%
    \textbf{Reading the title of the requested subplot.}
    The question asks for the title in row 2,
    column 3.
    The ViCrop shared-map control~\cite{S:zhang2025mllms}
    crops a bottom-row panel, and the model answers
    ``Task1 Accuracy during Task2.''
    CR1R places a crop on the requested panel, and
    the model correctly answers ``Task2 Accuracy.''%
  }
  \label{fig:supp_title}
\end{figure*}

\begin{figure*}[!tp]
  \centering
  \includegraphics[width=\textwidth]{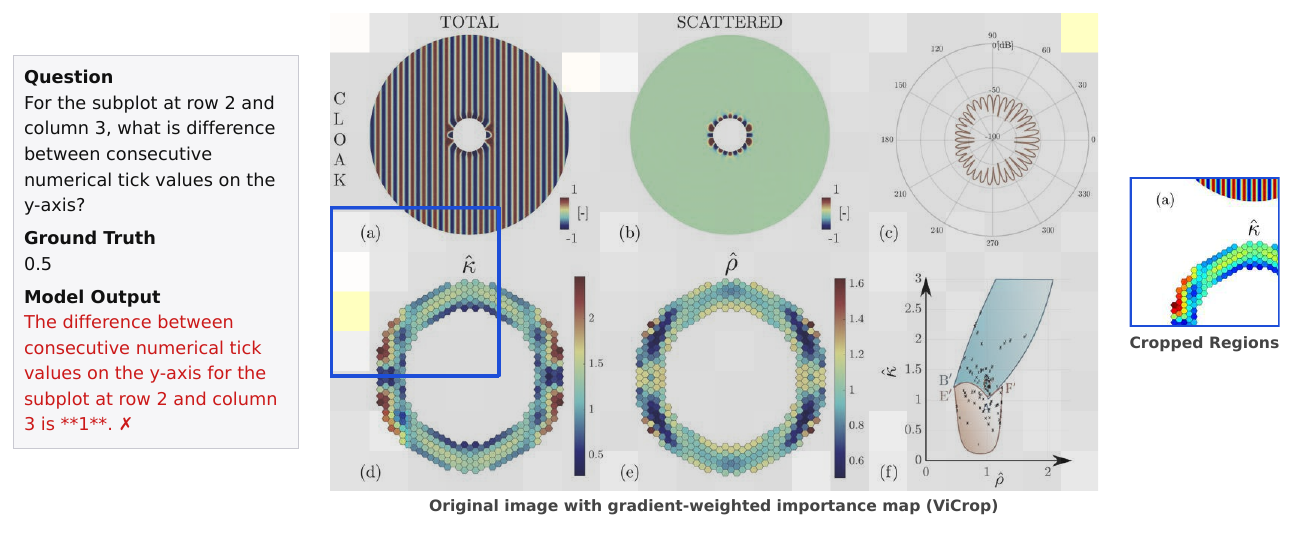}\\[2pt]
  \includegraphics[width=\textwidth]{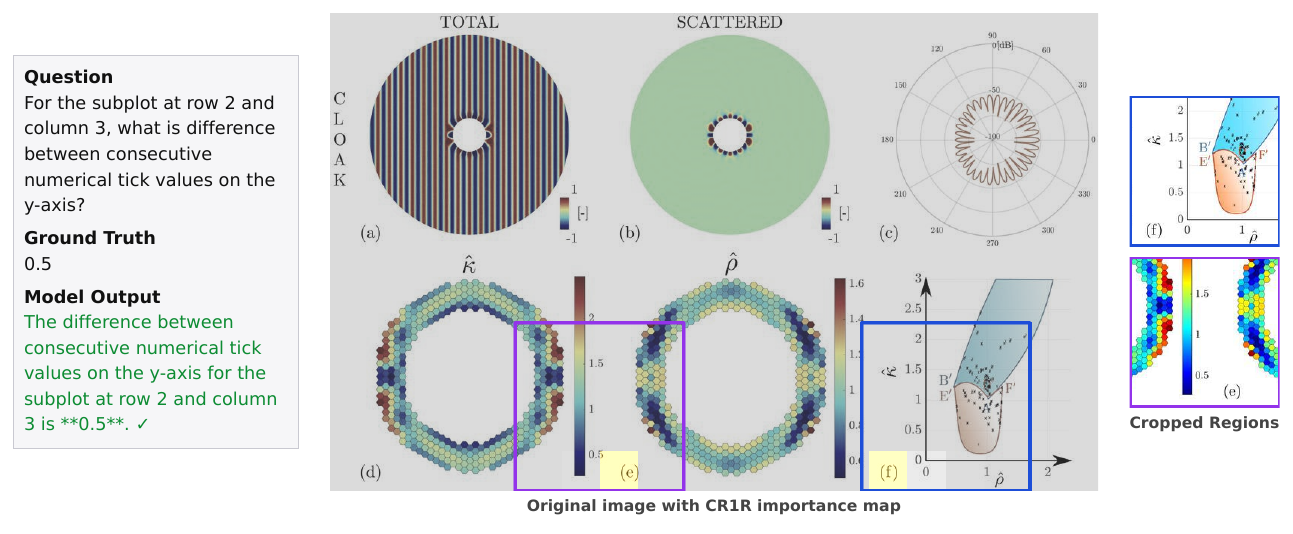}
  \caption{%
    \textbf{Reading tick spacing in the requested subplot.}
    The question concerns the y-axis tick spacing
    in row 2, column 3.
    The ViCrop shared-map control~\cite{S:zhang2025mllms}
    crops a first-row panel, and the model answers 1.
    CR1R crops the requested subplot, and the model
    correctly answers 0.5.%
  }
  \label{fig:supp_ytick}
\end{figure*}

\begin{figure*}[!tp]
  \centering
  \includegraphics[width=\textwidth]{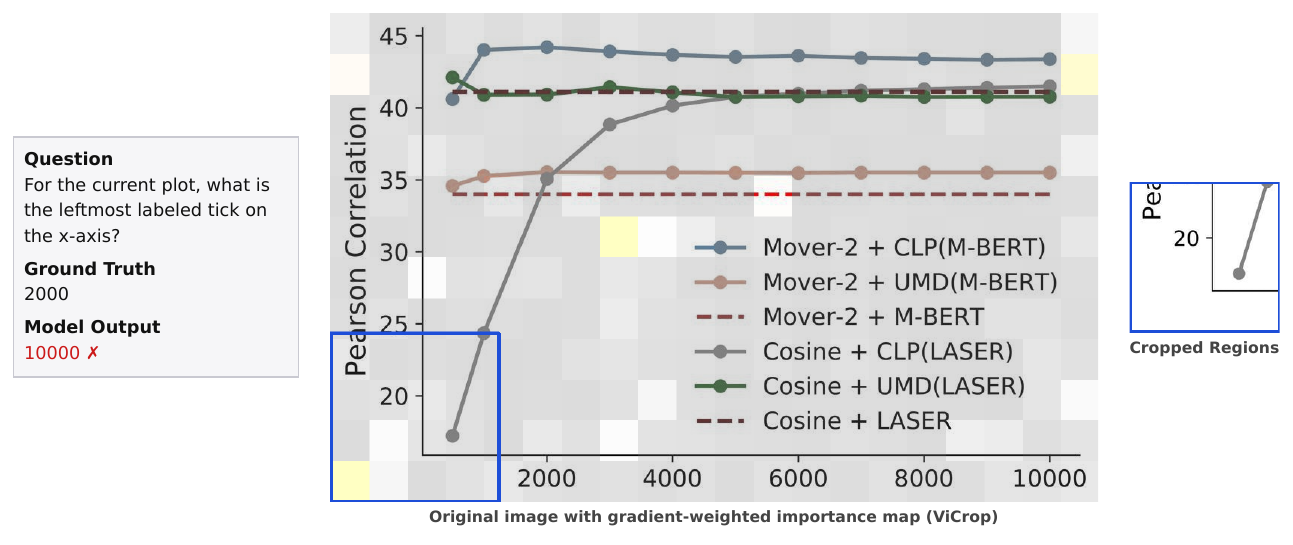}\\[2pt]
  \includegraphics[width=\textwidth]{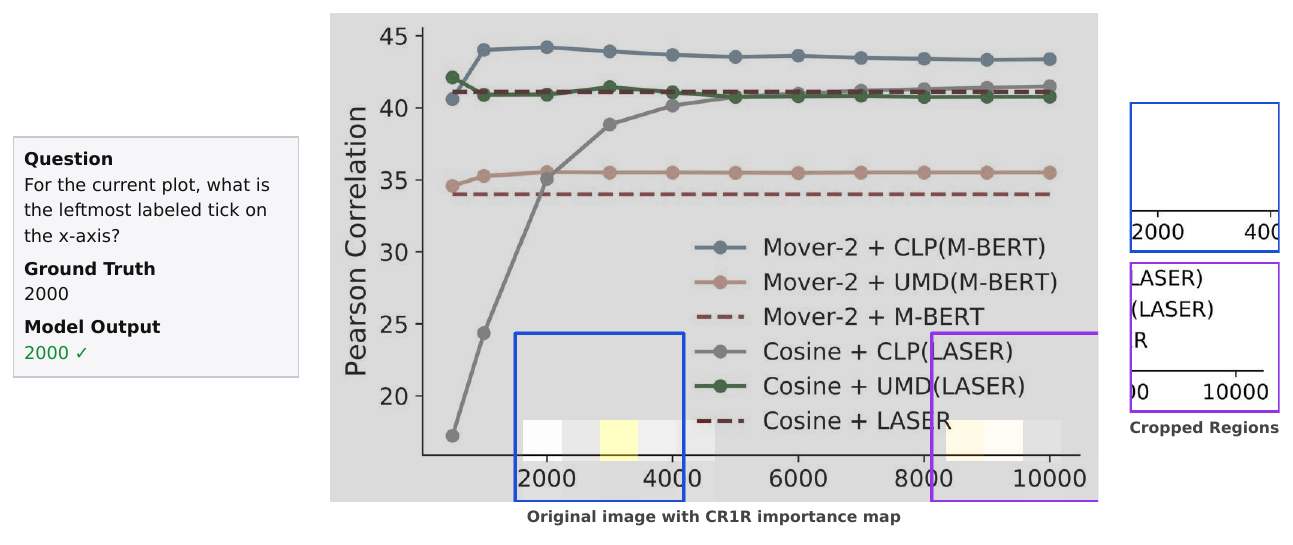}
  \caption{%
    \textbf{Reading the leftmost x-axis tick.}
    The ViCrop shared-map control~\cite{S:zhang2025mllms}
    crops the lower-left region around the y-axis,
    and the model answers 10000.
    CR1R places both crops along the x-axis, and
    the model correctly answers 2000.%
  }
  \label{fig:supp_xtick}
\end{figure*}

\begin{figure*}[!tp]
  \centering
  \includegraphics[width=\textwidth]{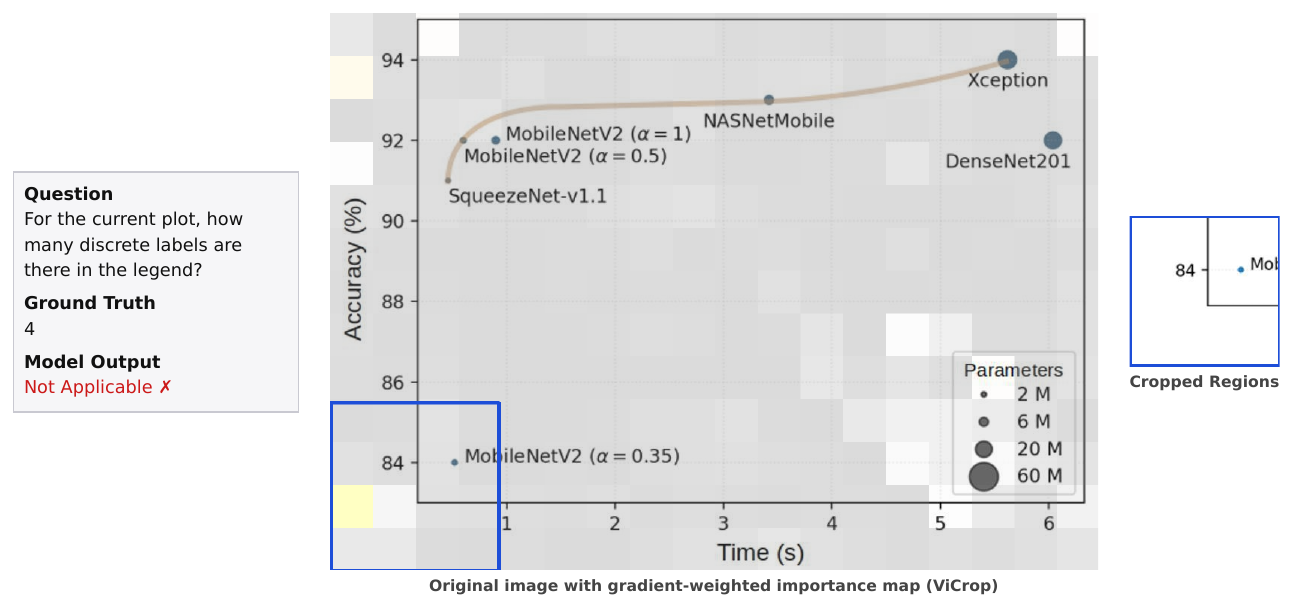}\\[2pt]
  \includegraphics[width=\textwidth]{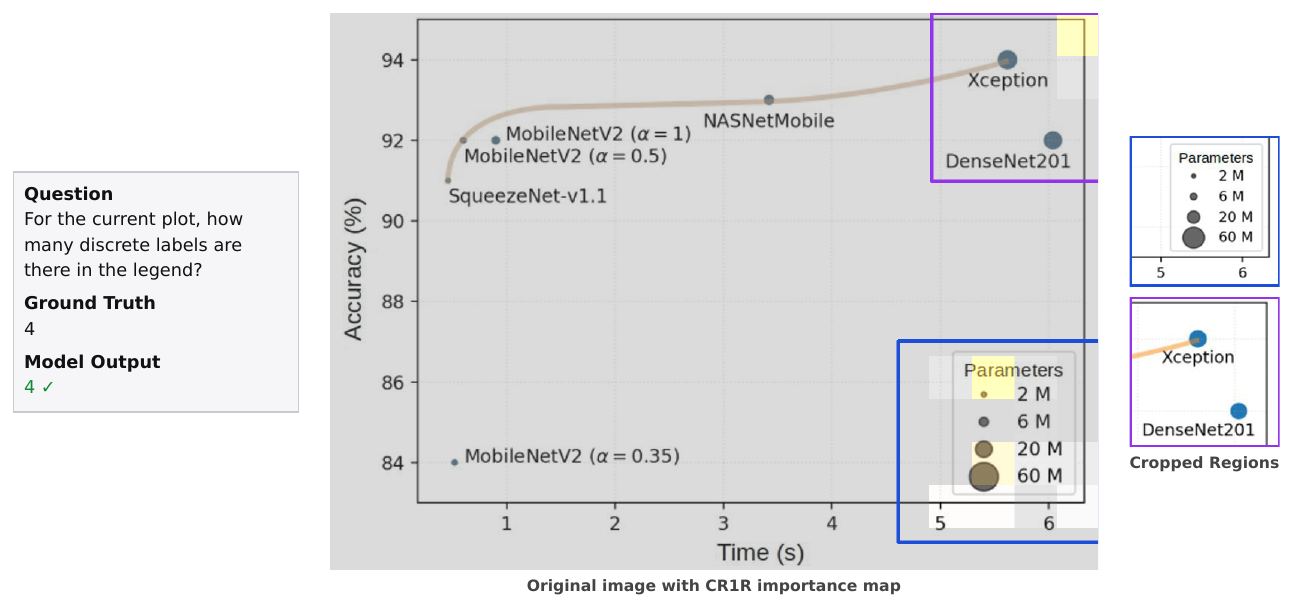}
  \caption{%
    \textbf{Counting legend entries.}
    The ViCrop shared-map control~\cite{S:zhang2025mllms}
    crops an isolated point in the lower-left
    region rather than the legend, and the model
    answers ``Not Applicable.''
    CR1R crops the legend box, and the model
    correctly answers 4.%
  }
  \label{fig:supp_legend}
\end{figure*}

\begin{figure*}[!tp]
  \centering
  \includegraphics[width=\textwidth]{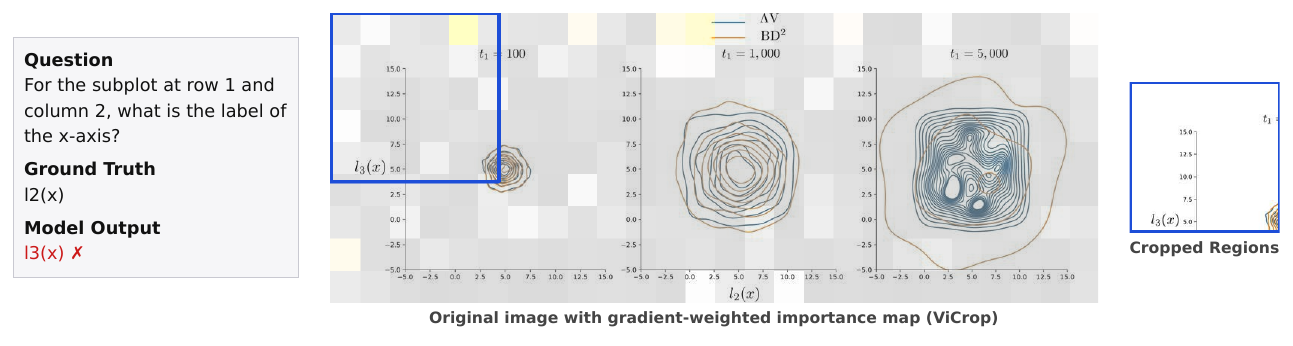}\\[2pt]
  \includegraphics[width=\textwidth]{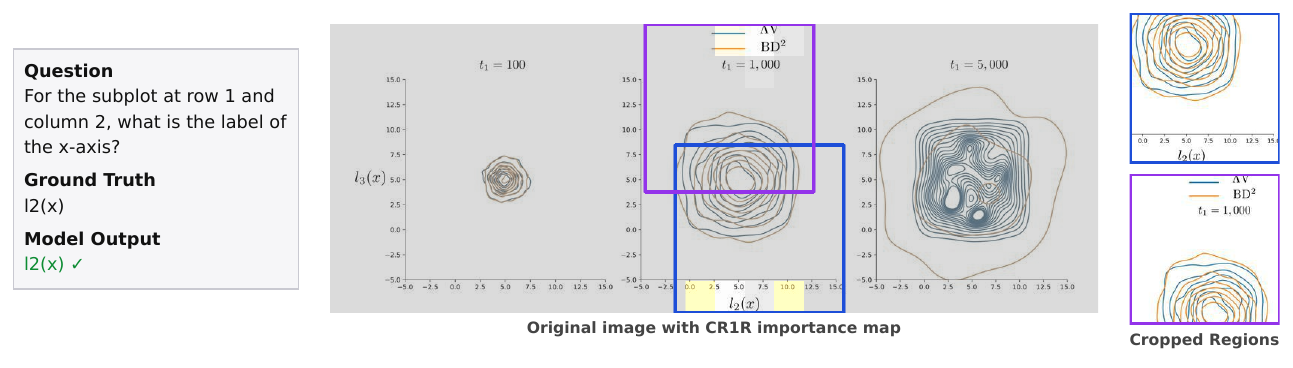}
  \caption{%
    \textbf{Reading the requested subplot's x-axis label.}
    The question asks for the x-axis label in
    row 1, column 2.
    The ViCrop shared-map control~\cite{S:zhang2025mllms}
    crops the first subplot, and the model answers
    $l_3(x)$, the y-axis label visible in that crop.
    CR1R includes the second subplot's x-axis
    label, and the model correctly answers $l_2(x)$.%
  }
  \label{fig:supp_xlabel}
\end{figure*}

The chart examples illustrate crop placement rather
than a single shared failure pattern.
For multi-subplot figures, CR1R places crops on the
subplot named in the question
(\cref{fig:supp_title,fig:supp_ytick,fig:supp_xlabel}).
For the remaining examples, it provides closer views
of the relevant axis or legend
(\cref{fig:supp_xtick,fig:supp_legend}).
The captions describe the visible crop contents and
the associated answers without inferring the model's
internal reasoning.

\clearpage

%% file: supp/F_failures.tex
\section{Error Analysis}
\label{supp:sec:errors}

\begin{figure*}[!bp]
  \centering
  \includegraphics[width=\textwidth]{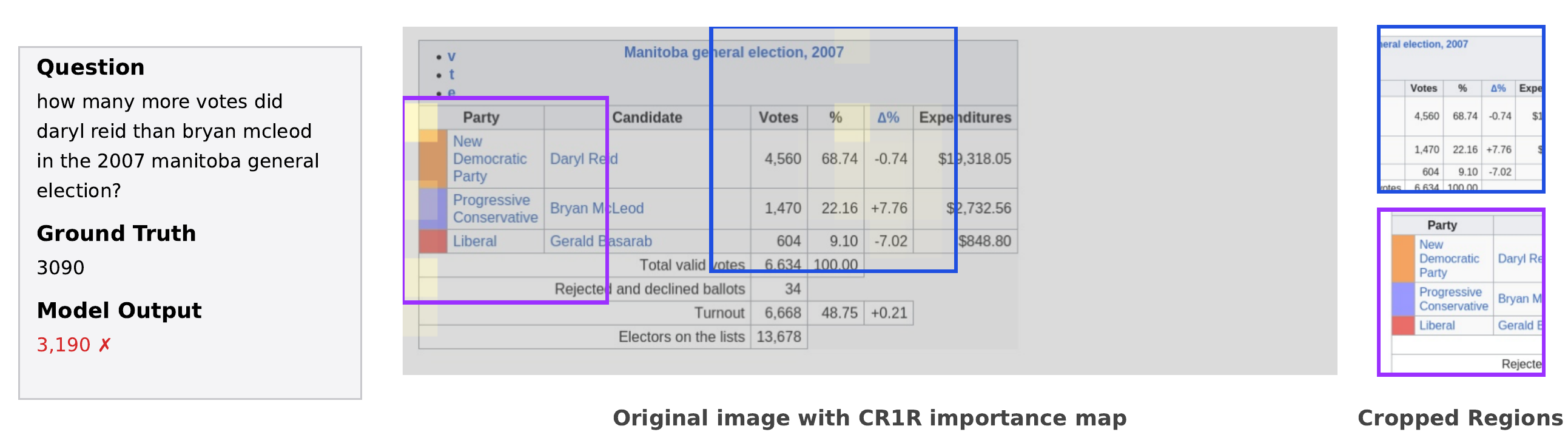}
  \caption{%
    \textbf{Incorrect difference despite visible vote counts.}
    The crops show 4,560 votes for Daryl Reid and
    1,470 for Bryan McLeod.
    Their difference is 3,090, but the model answers
    3,190.
    This output is consistent with an arithmetic
    error, although the final answer alone does
    not establish whether both values were read
    correctly.%
  }
  \label{fig:fail_v1}
\end{figure*}

\begin{figure*}[!tp]
  \centering
  \includegraphics[width=\textwidth]{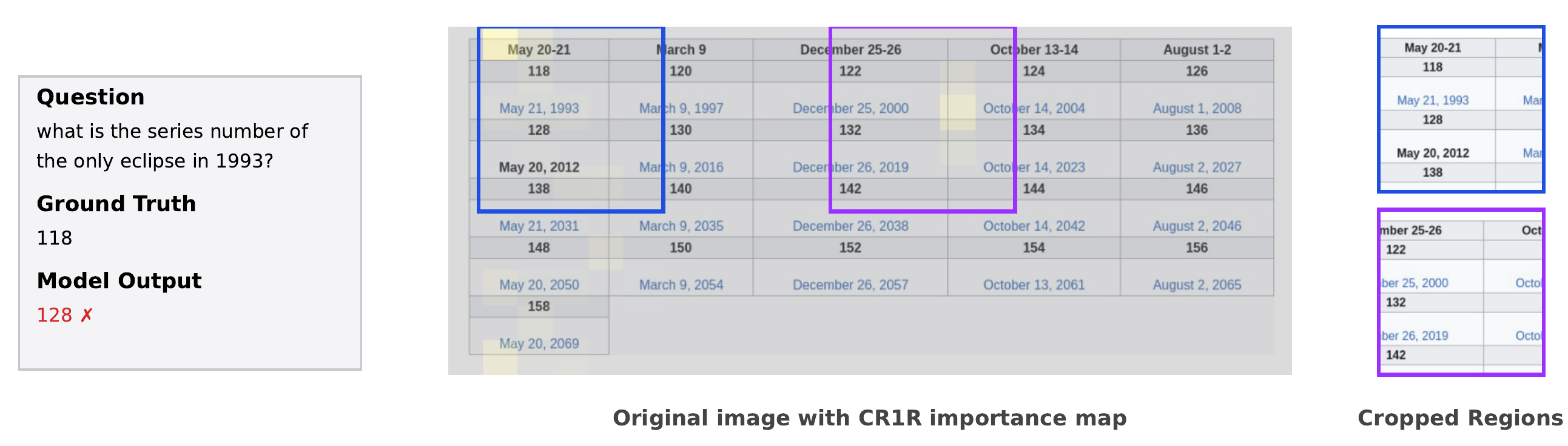}
  \caption{%
    \textbf{Answer matching a neighboring series number.}
    The crop includes the May 20--21 column,
    where the May 21, 1993 eclipse belongs to
    series 118.
    The model instead answers 128, the series
    number shown below the relevant entry.%
  }
  \label{fig:fail_v2}
\end{figure*}

\begin{figure*}[!tp]
  \centering
  \includegraphics[width=\textwidth]{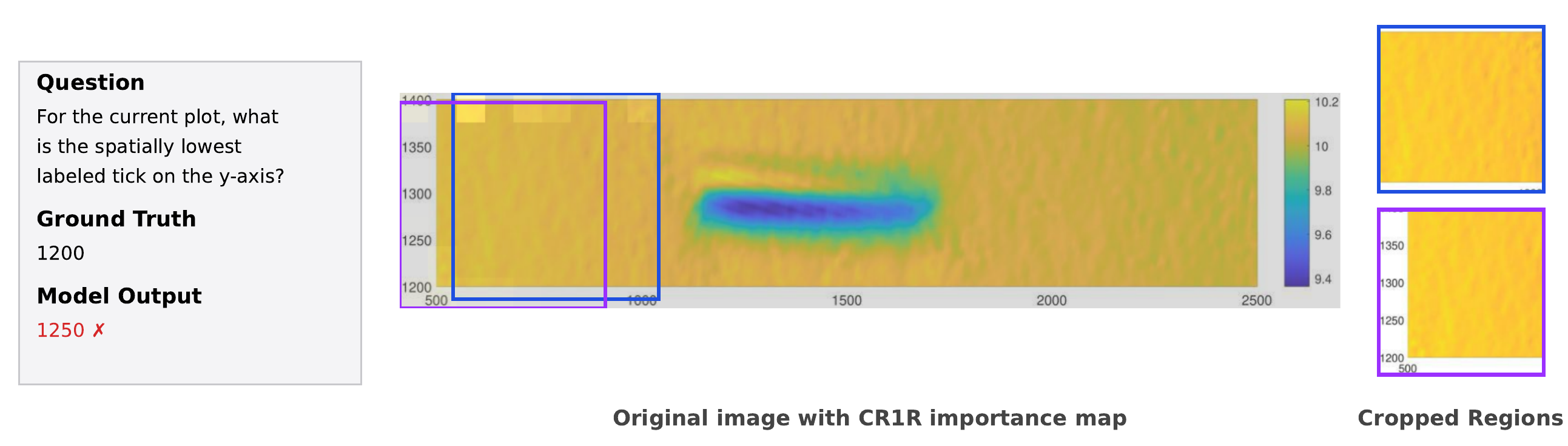}
  \caption{%
    \textbf{Selecting the next tick above the axis minimum.}
    The crop includes the lowest labeled y-axis
    tick, 1200, near the corner beside the
    x-axis label 500.
    The model answers 1250, the next labeled
    y-axis tick above it.%
  }
  \label{fig:fail_c1}
\end{figure*}

\begin{figure*}[!tp]
  \centering
  \includegraphics[width=\textwidth]{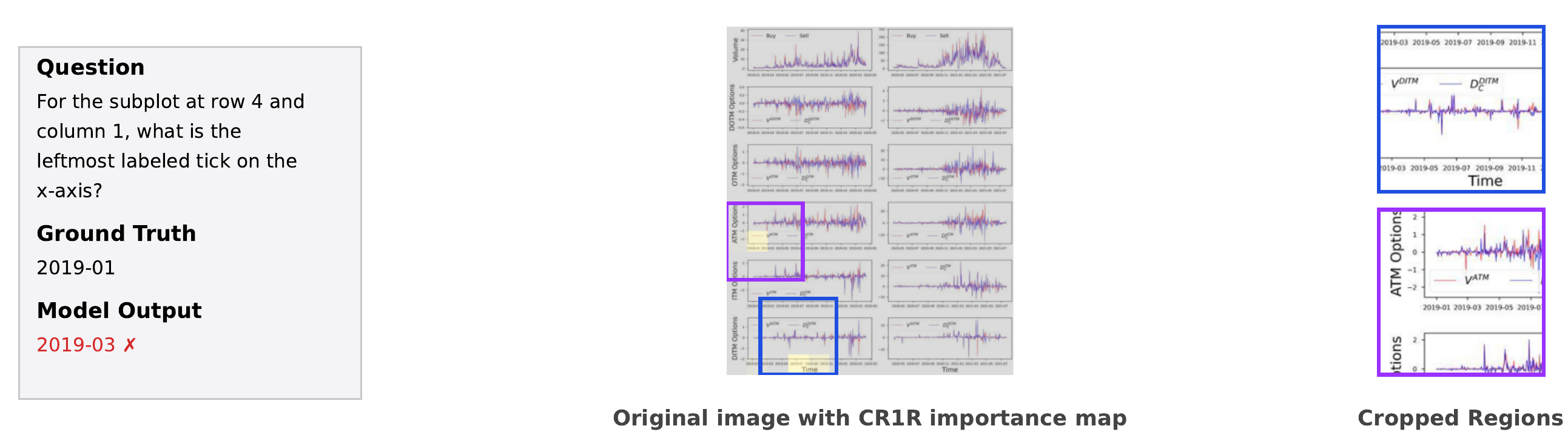}
  \caption{%
    \textbf{Answer matching the axis in another crop.}
    One crop contains the requested subplot
    (row 4, column 1), whose leftmost labeled
    x-axis tick is 2019-01.
    The other contains a different subplot whose
    leftmost labeled tick is 2019-03.
    The model answers 2019-03, matching the
    non-target subplot.%
  }
  \label{fig:fail_c2}
\end{figure*}

\begin{figure*}[!tp]
  \centering
  \includegraphics[width=\textwidth]{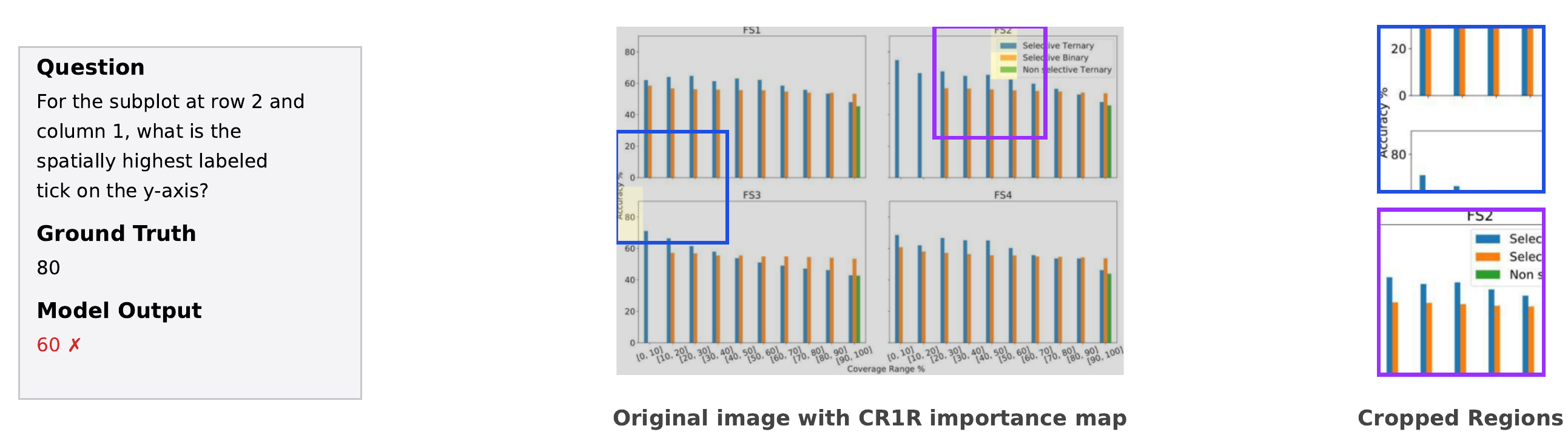}
  \caption{%
    \textbf{Missing the highest labeled y-axis tick.}
    The crop includes the y-axis of the requested
    subplot (titled FS3; row 2, column 1), including its
    highest labeled tick, 80.
    The model instead answers 60, a lower
    labeled tick on the same axis.%
  }
  \label{fig:fail_c3}
\end{figure*}

CR1R selects regions for magnified views, but relevant
crop content does not guarantee a correct answer.
\Cref{fig:fail_v1,fig:fail_v2,fig:fail_c1,fig:fail_c2,fig:fail_c3}
show selected failures on
Qwen2.5-VL-3B~\cite{S:qwen2025qwen25vl} in which the
crops include the evidence needed to answer the
question, yet the model responds incorrectly.
The table examples are from
VWTQ~\cite{S:kim2024tablevqa}
(\cref{fig:fail_v1,fig:fail_v2}), and the chart
examples are from CharXiv~\cite{S:wang2024charxiv}
(\cref{fig:fail_c1,fig:fail_c2,fig:fail_c3}).

The examples illustrate three remaining challenges:
comparing visible numerical values
(\cref{fig:fail_v1}), distinguishing neighboring
entries or ticks
(\cref{fig:fail_v2,fig:fail_c1,fig:fail_c3}), and
associating an axis with the requested subplot
when multiple crops are present
(\cref{fig:fail_c2}).
These categories describe the visible evidence and
outputs; they do not establish the model's internal
reasoning process.
The examples are illustrative and do not estimate
the frequency of these errors or cover failures
in which CR1R omits the relevant evidence.

\clearpage

%% file: main.bbl
\begin{thebibliography}{52}
\providecommand{\natexlab}[1]{#1}
\providecommand{\url}[1]{\texttt{#1}}
\expandafter\ifx\csname urlstyle\endcsname\relax
  \providecommand{\doi}[1]{doi: #1}\else
  \providecommand{\doi}{doi: \begingroup \urlstyle{rm}\Url}\fi

\bibitem[Bai et~al.(2025)Bai, Chen, Liu, Wang, Ge, Song, Dang, Wang, Wang,
  Tang, Zhong, Zhu, Yang, Li, Wan, Wang, Ding, Fu, Xu, Ye, Zhang, Xie, Cheng,
  Zhang, Yang, Xu, and Lin]{qwen2025qwen25vl}
Shuai Bai, Keqin Chen, Xuejing Liu, Jialin Wang, Wenbin Ge, Sibo Song, Kai
  Dang, Peng Wang, Shijie Wang, Jun Tang, Humen Zhong, Yuanzhi Zhu, Mingkun
  Yang, Zhaohai Li, Jianqiang Wan, Pengfei Wang, Wei Ding, Zheren Fu, Yiheng
  Xu, Jiabo Ye, Xi Zhang, Tianbao Xie, Zesen Cheng, Hang Zhang, Zhibo Yang,
  Haiyang Xu, and Junyang Lin.
\newblock {Qwen2.5-VL} technical report.
\newblock \emph{arXiv preprint arXiv:2502.13923}, 2025.

\bibitem[Bai et~al.(2026)Bai, Dhanda, and Jain]{bai2026chartrl}
Yunfei Bai, Amit Dhanda, and Shekhar Jain.
\newblock {Chart-RL}: Policy optimization reinforcement learning for enhanced
  visual reasoning in chart question answering with vision language models.
\newblock \emph{arXiv preprint arXiv:2604.03157}, 2026.

\bibitem[Bany~Muhammad and Yeasin(2021)]{banymuhammad2021eigencam}
Mohammed Bany~Muhammad and Mohammed Yeasin.
\newblock {Eigen-CAM}: Visual explanations for deep convolutional neural
  networks.
\newblock \emph{SN Computer Science}, 2\penalty0 (1):\penalty0 47, 2021.

\bibitem[Biggs et~al.(2008)Biggs, Ghodsi, and Vavasis]{biggs2008rankone}
Michael Biggs, Ali Ghodsi, and Stephen Vavasis.
\newblock Nonnegative matrix factorization via rank-one downdate.
\newblock In \emph{Int. Conf. Mach. Learn.}, pages 64--71, 2008.

\bibitem[Chen et~al.(2024)Chen, Kong, Wei, Liu, Ge, Zhao, Sun, Han, and
  Zhang]{chen2024onechart}
Jinyue Chen, Lingyu Kong, Haoran Wei, Chenglong Liu, Zheng Ge, Liang Zhao,
  Jianjian Sun, Chunrui Han, and Xiangyu Zhang.
\newblock {OneChart}: Purify the chart structural extraction via one auxiliary
  token.
\newblock In \emph{ACM Int. Conf. Multimedia}, pages 147--155, 2024.

\bibitem[Chen et~al.(2020)Chen, Wang, Chen, Zhang, Wang, Li, Zhou, and
  Wang]{chen2020tabfact}
Wenhu Chen, Hongmin Wang, Jianshu Chen, Yunkai Zhang, Hong Wang, Shiyang Li,
  Xiyou Zhou, and William~Yang Wang.
\newblock {TabFact}: A large-scale dataset for table-based fact verification.
\newblock In \emph{ICLR}, 2020.

\bibitem[Cheng et~al.(2022)Cheng, Dong, Wang, Jia, Guo, Gao, Han, Lou, and
  Zhang]{cheng2022hitab}
Zhoujun Cheng, Haoyu Dong, Zhiruo Wang, Ran Jia, Jiaqi Guo, Yan Gao, Shi Han,
  Jian-Guang Lou, and Dongmei Zhang.
\newblock {HiTab}: A hierarchical table dataset for question answering and
  natural language generation.
\newblock In \emph{Proc. Annu. Meet. Assoc. Comput. Linguist.}, pages
  1094--1110, 2022.

\bibitem[Chung and Ying(2025)]{chung2025segeigencam}
Ching-Ting Chung and Josh Jia-Ching Ying.
\newblock {Seg-Eigen-CAM}: Eigen-value-based visual explanations for semantic
  segmentation models.
\newblock \emph{Applied Sciences}, 15\penalty0 (13):\penalty0 7562, 2025.

\bibitem[Collins et~al.(2018)Collins, Achanta, and
  S{\"u}sstrunk]{collins2018deep}
Edo Collins, Radhakrishna Achanta, and Sabine S{\"u}sstrunk.
\newblock Deep feature factorization for concept discovery.
\newblock In \emph{ECCV}, pages 352--368, 2018.

\bibitem[Eckart and Young(1936)]{eckart1936approximation}
Carl Eckart and Gale Young.
\newblock The approximation of one matrix by another of lower rank.
\newblock \emph{Psychometrika}, 1\penalty0 (3):\penalty0 211--218, 1936.

\bibitem[Gillis(2020)]{gillis2020nmf}
Nicolas Gillis.
\newblock \emph{Nonnegative Matrix Factorization}.
\newblock SIAM, Philadelphia, PA, 2020.

\bibitem[Golub and Van~Loan(2013)]{golub2013matrix}
Gene~H. Golub and Charles~F. Van~Loan.
\newblock \emph{Matrix Computations}.
\newblock Johns Hopkins University Press, Baltimore, MD, 4th edition, 2013.

\bibitem[Gr\"{o}pl et~al.(2026)Gr\"{o}pl, Jung, Kim, Pollefeys, and
  Hong]{groepl2026egg}
Marcel Gr\"{o}pl, Jaewoo Jung, Seungryong Kim, Marc Pollefeys, and Sunghwan
  Hong.
\newblock Entropy-gradient grounding: Training-free evidence retrieval in
  vision-language models.
\newblock In \emph{ECCV}, pages 564--580, 2026.

\bibitem[Gupta et~al.(2020)Gupta, Mehta, Nokhiz, and
  Srikumar]{gupta2020infotabs}
Vivek Gupta, Maitrey Mehta, Pegah Nokhiz, and Vivek Srikumar.
\newblock {INFOTABS}: Inference on tables as semi-structured data.
\newblock In \emph{Proc. Annu. Meet. Assoc. Comput. Linguist.}, pages
  2309--2324, 2020.

\bibitem[He et~al.(2026)He, Ying, Cheng, Peng, Tian, Deng, and
  Wu]{he2026chartextract}
Yuchen He, Peizhi Ying, Liqi Cheng, Kuilin Peng, Yuan Tian, Dazhen Deng, and
  Yingcai Wu.
\newblock Making multimodal {LLM}s reliable chart data extractors: A benchmark
  and training framework.
\newblock In \emph{Proc. CHI Conf. Human Factors Comput. Syst.}, pages 1--18,
  2026.

\bibitem[Huang et~al.(2022)Huang, Lv, Cui, Lu, and Wei]{huang2022layoutlmv3}
Yupan Huang, Tengchao Lv, Lei Cui, Yutong Lu, and Furu Wei.
\newblock {LayoutLMv3}: Pre-training for document {AI} with unified text and
  image masking.
\newblock In \emph{ACM Int. Conf. Multimedia}, pages 4083--4091, 2022.

\bibitem[{JaidedAI}(2024)]{easyocr}
{JaidedAI}.
\newblock {EasyOCR}: Ready-to-use {OCR} with 80+ supported languages.
\newblock \url{https://github.com/JaidedAI/EasyOCR}, 2024.
\newblock Version 1.7.2.

\bibitem[Katsis et~al.(2022)Katsis, Chemmengath, Kumar, Bharadwaj, Canim,
  Glass, Gliozzo, Pan, Sen, Sankaranarayanan, and Chakrabarti]{katsis2022aitqa}
Yannis Katsis, Saneem Chemmengath, Vishwajeet Kumar, Samarth Bharadwaj, Mustafa
  Canim, Michael Glass, Alfio Gliozzo, Feifei Pan, Jaydeep Sen, Karthik
  Sankaranarayanan, and Soumen Chakrabarti.
\newblock {AIT-QA}: Question answering dataset over complex tables in the
  airline industry.
\newblock In \emph{Proc. Conf. North Am. Chapter Assoc. Comput. Linguist.:
  Industry Track}, pages 305--314, 2022.

\bibitem[Kaur et~al.(2026)Kaur, Srishankar, Zeng, and
  Ganesh]{kaur2026chartagent}
Rachneet Kaur, Nishan Srishankar, Zhen Zeng, and Sumitra Ganesh.
\newblock {ChartAgent}: A multimodal agent for visually grounded reasoning in
  complex chart question answering.
\newblock In \emph{Proc. Annu. Meet. Assoc. Comput. Linguist.}, pages
  18488--18555, 2026.

\bibitem[Kim et~al.(2024)Kim, Yim, and Song]{kim2024tablevqa}
Yoonsik Kim, Moonbin Yim, and Ka~Yeon Song.
\newblock {TableVQA-Bench}: A visual question answering benchmark on multiple
  table domains.
\newblock \emph{arXiv preprint arXiv:2404.19205}, 2024.

\bibitem[Kwok et~al.(2026)Kwok, Wang, Lin, Lu, Wang, Li, Wu, Tang, Kreiss, and
  Cheng]{kwok2026tabqaworld}
Tung Sum~Thomas Kwok, Xinyu Wang, Xiaofeng Lin, Peng Lu, Chunhe Wang, Changlun
  Li, Hanwei Wu, Nan Tang, Elisa Kreiss, and Guang Cheng.
\newblock {TABQAWORLD}: Optimizing multimodal reasoning for multi-turn table
  question answering.
\newblock \emph{arXiv preprint arXiv:2604.03393}, 2026.

\bibitem[Lee and Seung(1999)]{lee1999learning}
Daniel~D. Lee and H.~Sebastian Seung.
\newblock Learning the parts of objects by non-negative matrix factorization.
\newblock \emph{Nature}, 401\penalty0 (6755):\penalty0 788--791, 1999.

\bibitem[Li et~al.(2025)Li, Xu, Zhao, and Peng]{li2025dyfo}
Geng Li, Jinglin Xu, Yunzhen Zhao, and Yuxin Peng.
\newblock {DyFo}: A training-free dynamic focus visual search for enhancing
  {LMM}s in fine-grained visual understanding.
\newblock In \emph{CVPR}, pages 9098--9108, 2025.

\bibitem[Liu et~al.(2023)Liu, Eisenschlos, Piccinno, Krichene, Pang, Lee,
  Joshi, Chen, Collier, and Altun]{liu2023deplot}
Fangyu Liu, Julian Eisenschlos, Francesco Piccinno, Syrine Krichene, Chenxi
  Pang, Kenton Lee, Mandar Joshi, Wenhu Chen, Nigel Collier, and Yasemin Altun.
\newblock {DePlot}: One-shot visual language reasoning by plot-to-table
  translation.
\newblock In \emph{Findings Assoc. Comput. Linguist.: ACL 2023}, pages
  10381--10399, 2023.

\bibitem[Liu et~al.(2024{\natexlab{a}})Liu, Li, Li, and Lee]{liu2024llava15}
Haotian Liu, Chunyuan Li, Yuheng Li, and Yong~Jae Lee.
\newblock Improved baselines with visual instruction tuning.
\newblock In \emph{CVPR}, pages 26296--26306, 2024{\natexlab{a}}.

\bibitem[Liu et~al.(2024{\natexlab{b}})Liu, Li, Li, Li, Zhang, Shen, and
  Lee]{liu2024llavanext}
Haotian Liu, Chunyuan Li, Yuheng Li, Bo Li, Yuanhan Zhang, Sheng Shen, and
  Yong~Jae Lee.
\newblock {LLaVA-NeXT}: Improved reasoning, {OCR}, and world knowledge.
\newblock \url{https://llava-vl.github.io/blog/2024-01-30-llava-next/},
  2024{\natexlab{b}}.

\bibitem[Liu et~al.(2026)Liu, Lin, Wang, Gao, Li, Cai, Zhu, Zhong, Pei, Pan,
  Shang, He, Cui, Zhang, and Wu]{liu2026chartverse}
Zheng Liu, Honglin Lin, Xiaoyang Wang, Xin Gao, Yu Li, Mengzhang Cai, Yun Zhu,
  Zhanping Zhong, Qizhi Pei, Zhuoshi Pan, Xiaoran Shang, Conghui He, Bin Cui,
  Wentao Zhang, and Lijun Wu.
\newblock {ChartVerse}: Scaling chart reasoning via reliable programmatic
  synthesis from scratch.
\newblock In \emph{Proc. Annu. Meet. Assoc. Comput. Linguist.}, pages
  7551--7577, 2026.

\bibitem[Luan et~al.(2026)Luan, Feng, Chen, Wang, Zhou, and
  Li]{luan2024textcot}
Bozhi Luan, Hao Feng, Hong Chen, Yonghui Wang, Wengang Zhou, and Houqiang Li.
\newblock {TextCoT}: Zoom-in for enhanced multimodal text-rich image
  understanding.
\newblock \emph{ACM Transactions on Multimedia Computing, Communications, and
  Applications}, 22\penalty0 (4):\penalty0 1--19, 2026.

\bibitem[Masry et~al.(2022)Masry, Long, Tan, Joty, and Hoque]{masry2022chartqa}
Ahmed Masry, Do~Xuan Long, Jia~Qing Tan, Shafiq Joty, and Enamul Hoque.
\newblock {ChartQA}: A benchmark for question answering about charts with
  visual and logical reasoning.
\newblock In \emph{Findings of the Association for Computational Linguistics:
  ACL 2022}, pages 2263--2279, 2022.

\bibitem[Masry et~al.(2025)Masry, Islam, Ahmed, Bajaj, Kabir, Kartha, Laskar,
  Rahman, Rahman, Shahmohammadi, Thakkar, Parvez, Hoque, and
  Joty]{masry2025chartqapro}
Ahmed Masry, Mohammed~Saidul Islam, Mahir Ahmed, Aayush Bajaj, Firoz Kabir,
  Aaryaman Kartha, Md~Tahmid~Rahman Laskar, Mizanur Rahman, Shadikur Rahman,
  Mehrad Shahmohammadi, Megh Thakkar, Md~Rizwan Parvez, Enamul Hoque, and
  Shafiq Joty.
\newblock {ChartQAPro}: A more diverse and challenging benchmark for chart
  question answering.
\newblock In \emph{Findings of the Association for Computational Linguistics:
  ACL 2025}, pages 19123--19151, 2025.

\bibitem[McNemar(1947)]{mcnemar1947}
Quinn McNemar.
\newblock Note on the sampling error of the difference between correlated
  proportions or percentages.
\newblock \emph{Psychometrika}, 12\penalty0 (2):\penalty0 153--157, 1947.

\bibitem[Mirsky(1960)]{mirsky1960symmetric}
Leon Mirsky.
\newblock Symmetric gauge functions and unitarily invariant norms.
\newblock \emph{Quart. J. Math.}, 11\penalty0 (1):\penalty0 50--59, 1960.

\bibitem[Nguyen and Okatani(2026)]{nguyen2026coretab}
Van-Quang Nguyen and Takayuki Okatani.
\newblock {CoReTab}: Improving multimodal table understanding with code-driven
  reasoning.
\newblock In \emph{Proc. Conf. Eur. Chapter Assoc. Comput. Linguist.}, pages
  6498--6523, 2026.

\bibitem[Otsu(1979)]{otsu1979threshold}
Nobuyuki Otsu.
\newblock A threshold selection method from gray-level histograms.
\newblock \emph{IEEE Trans. Syst. Man Cybern.}, 9\penalty0 (1):\penalty0
  62--66, 1979.

\bibitem[Rajput et~al.(2026)Rajput, Kudale, Kasturi, Verma, and
  Ramakrishnan]{rajput2026tables}
Jahanvi Rajput, Dhruv Kudale, Saikiran Kasturi, Utkarsh Verma, and Ganesh
  Ramakrishnan.
\newblock Tables decoded: {DELTA} for structure, {TARQA} for understanding.
\newblock In \emph{IEEE/CVF Winter Conf. Appl. Comput. Vis.}, pages 2775--2785,
  2026.

\bibitem[Rosenfeld(1970)]{rosenfeld1970connectivity}
Azriel Rosenfeld.
\newblock Connectivity in digital pictures.
\newblock \emph{J. ACM}, 17\penalty0 (1):\penalty0 146--160, 1970.

\bibitem[Selvaraju et~al.(2017)Selvaraju, Cogswell, Das, Vedantam, Parikh, and
  Batra]{selvaraju2017gradcam}
Ramprasaath~R. Selvaraju, Michael Cogswell, Abhishek Das, Ramakrishna Vedantam,
  Devi Parikh, and Dhruv Batra.
\newblock Grad-{CAM}: Visual explanations from deep networks via gradient-based
  localization.
\newblock In \emph{ICCV}, pages 618--626, 2017.

\bibitem[Shen et~al.(2025)Shen, Zhao, Zhao, Xu, Zhang, Zhu, and
  Yin]{shen2025zoomeye}
Haozhan Shen, Kangjia Zhao, Tiancheng Zhao, Ruochen Xu, Zilun Zhang, Mingwei
  Zhu, and Jianwei Yin.
\newblock {ZoomEye}: Enhancing multimodal {LLM}s with human-like zooming
  capabilities through tree-based image exploration.
\newblock In \emph{Proc. Conf. Empir. Methods Nat. Lang. Process.}, pages
  6602--6618, 2025.

\bibitem[Shen and Wu(2012)]{shen2012unified}
Xiaohui Shen and Ying Wu.
\newblock A unified approach to salient object detection via low rank matrix
  recovery.
\newblock In \emph{CVPR}, pages 853--860, 2012.

\bibitem[Vogel et~al.(2025)Vogel, Moured, Chen, Zhang, and
  Stiefelhagen]{vogel2025refchartqa}
Alexander Vogel, Omar Moured, Yufan Chen, Jiaming Zhang, and Rainer
  Stiefelhagen.
\newblock {RefChartQA}: Grounding visual answer on chart images through
  instruction tuning.
\newblock In \emph{Int. Conf. Document Anal. Recognit.}, pages 523--537, 2025.

\bibitem[Wang et~al.(2025)Wang, Gao, Gu, Pu, Cui, Wei, Liu, Jing, Ye, Shao,
  et~al.]{wang2025internvl35}
Weiyun Wang, Zhangwei Gao, Lixin Gu, Hengjun Pu, Long Cui, Xingguang Wei,
  Zhaoyang Liu, Linglin Jing, Shenglong Ye, Jie Shao, et~al.
\newblock {InternVL3.5}: Advancing open-source multimodal models in
  versatility, reasoning, and efficiency.
\newblock \emph{arXiv preprint arXiv:2508.18265}, 2025.

\bibitem[Wang et~al.(2024)Wang, Xia, He, Chen, Liu, Zhu, Liang, Wu, Liu,
  Malladi, Chevalier, Arora, and Chen]{wang2024charxiv}
Zirui Wang, Mengzhou Xia, Luxi He, Howard Chen, Yitao Liu, Richard Zhu, Kaiqu
  Liang, Xindi Wu, Haotian Liu, Sadhika Malladi, Alexis Chevalier, Sanjeev
  Arora, and Danqi Chen.
\newblock {CharXiv}: Charting gaps in realistic chart understanding in
  multimodal {LLM}s.
\newblock In \emph{NeurIPS}, 2024.

\bibitem[Wu and Xie(2024)]{wu2024vstar}
Penghao Wu and Saining Xie.
\newblock {V*}: Guided visual search as a core mechanism in multimodal {LLM}s.
\newblock In \emph{CVPR}, pages 13084--13094, 2024.

\bibitem[Xie et~al.(2026)Xie, Pan, and Zhang]{xie2026havc}
Junfei Xie, Peng Pan, and Xulong Zhang.
\newblock Head-aware visual cropping: Enhancing fine-grained {VQA} with
  attention-guided subimage.
\newblock In \emph{ICASSP}, pages 12402--12406, 2026.

\bibitem[Yang et~al.(2022)Yang, Gupta, Upadhyay, He, Goel, and
  Paul]{yang2022tableformer}
Jingfeng Yang, Aditya Gupta, Shyam Upadhyay, Luheng He, Rahul Goel, and Shachi
  Paul.
\newblock {TableFormer}: Robust transformer modeling for table-text encoding.
\newblock In \emph{Proc. Annu. Meet. Assoc. Comput. Linguist.}, pages 528--537,
  2022.

\bibitem[Yu et~al.(2025)Yu, Guan, and Gu]{yu2025zoomrefine}
Xuan Yu, Dayan Guan, and Yanfeng Gu.
\newblock {Zoom-Refine}: Boosting high-resolution multimodal understanding via
  localized zoom and self-refinement.
\newblock \emph{arXiv preprint arXiv:2506.01663}, 2025.

\bibitem[Zhang et~al.(2016)Zhang, Lin, Brandt, Shen, and
  Sclaroff]{zhang2016excitation}
Jianming Zhang, Zhe Lin, Jonathan Brandt, Xiaohui Shen, and Stan Sclaroff.
\newblock Top-down neural attention by excitation backprop.
\newblock In \emph{ECCV}, pages 543--559, 2016.

\bibitem[Zhang et~al.(2025{\natexlab{a}})Zhang, Khayatkhoei, Chhikara, and
  Ilievski]{zhang2025mllms}
Jiarui Zhang, Mahyar Khayatkhoei, Prateek Chhikara, and Filip Ilievski.
\newblock {MLLM}s know where to look: Training-free perception of small visual
  details with multimodal {LLM}s.
\newblock In \emph{ICLR}, pages 68194--68213, 2025{\natexlab{a}}.

\bibitem[Zhang et~al.(2025{\natexlab{b}})Zhang, Zhang, Tian, Fu, Zhang, Wu, Li,
  Wang, Wen, Zhang, Wang, and Jin]{zhang2025mmerealworld}
YiFan Zhang, Huanyu Zhang, Haochen Tian, Chaoyou Fu, Shuangqing Zhang, Junfei
  Wu, Feng Li, Kun Wang, Qingsong Wen, Zhang Zhang, Liang Wang, and Rong Jin.
\newblock {MME-RealWorld}: Could your multimodal {LLM} challenge
  high-resolution real-world scenarios that are difficult for humans?
\newblock In \emph{ICLR}, pages 89655--89701, 2025{\natexlab{b}}.

\bibitem[Zheng et~al.(2024)Zheng, Feng, Si, She, Lin, Jiang, and
  Wang]{zheng2024multimodal}
Mingyu Zheng, Xinwei Feng, Qingyi Si, Qiaoqiao She, Zheng Lin, Wenbin Jiang,
  and Weiping Wang.
\newblock Multimodal table understanding.
\newblock In \emph{Proc. Annu. Meet. Assoc. Comput. Linguist.}, pages
  9102--9124, 2024.

\bibitem[Zhong et~al.(2025)Zhong, Rosenthal, Sicking, H\"{u}ger, Bagdonat,
  Gottschalk, and Schwinn]{zhong2025focus}
Liangyu Zhong, Fabio Rosenthal, Joachim Sicking, Fabian H\"{u}ger, Thorsten
  Bagdonat, Hanno Gottschalk, and Leo Schwinn.
\newblock {FOCUS}: Internal {MLLM} representations for efficient fine-grained
  visual question answering.
\newblock In \emph{NeurIPS}, 2025.

\bibitem[Zhu et~al.(2026)Zhu, Bai, Chen, Xiang, Pan, Zhou, and
  Zhang]{zhu2026decoupling}
Yingjie Zhu, Xuefeng Bai, Kehai Chen, Yang Xiang, Youcheng Pan, Xiaoqiang Zhou,
  and Min Zhang.
\newblock Decoupling skeleton and flesh: Efficient multimodal table reasoning
  with disentangled alignment and structure-aware guidance.
\newblock In \emph{Int. Conf. Mach. Learn.}, pages 166720--166739, 2026.

\end{thebibliography}


{
    \small
    \begin{thebibliography}{29}
\providecommand{\natexlab}[1]{#1}
\providecommand{\url}[1]{\texttt{#1}}
\expandafter\ifx\csname urlstyle\endcsname\relax
  \providecommand{\doi}[1]{doi: #1}\else
  \providecommand{\doi}{doi: \begingroup \urlstyle{rm}\Url}\fi

\bibitem[Bai et~al.(2025)Bai, Chen, Liu, Wang, Ge, Song, Dang, Wang, Wang,
  Tang, Zhong, Zhu, Yang, Li, Wan, Wang, Ding, Fu, Xu, Ye, Zhang, Xie, Cheng,
  Zhang, Yang, Xu, and Lin]{S:qwen2025qwen25vl}
Shuai Bai, Keqin Chen, Xuejing Liu, Jialin Wang, Wenbin Ge, Sibo Song, Kai
  Dang, Peng Wang, Shijie Wang, Jun Tang, Humen Zhong, Yuanzhi Zhu, Mingkun
  Yang, Zhaohai Li, Jianqiang Wan, Pengfei Wang, Wei Ding, Zheren Fu, Yiheng
  Xu, Jiabo Ye, Xi Zhang, Tianbao Xie, Zesen Cheng, Hang Zhang, Zhibo Yang,
  Haiyang Xu, and Junyang Lin.
\newblock {Qwen2.5-VL} technical report.
\newblock \emph{arXiv preprint arXiv:2502.13923}, 2025.

\bibitem[Chen et~al.(2020)Chen, Wang, Chen, Zhang, Wang, Li, Zhou, and
  Wang]{S:chen2020tabfact}
Wenhu Chen, Hongmin Wang, Jianshu Chen, Yunkai Zhang, Hong Wang, Shiyang Li,
  Xiyou Zhou, and William~Yang Wang.
\newblock {TabFact}: A large-scale dataset for table-based fact verification.
\newblock In \emph{ICLR}, 2020.

\bibitem[Cheng et~al.(2022)Cheng, Dong, Wang, Jia, Guo, Gao, Han, Lou, and
  Zhang]{S:cheng2022hitab}
Zhoujun Cheng, Haoyu Dong, Zhiruo Wang, Ran Jia, Jiaqi Guo, Yan Gao, Shi Han,
  Jian-Guang Lou, and Dongmei Zhang.
\newblock {HiTab}: A hierarchical table dataset for question answering and
  natural language generation.
\newblock In \emph{Proc. Annu. Meet. Assoc. Comput. Linguist.}, pages
  1094--1110, 2022.

\bibitem[Ester et~al.(1996)Ester, Kriegel, Sander, and Xu]{S:ester1996dbscan}
Martin Ester, Hans-Peter Kriegel, J\"{o}rg Sander, and Xiaowei Xu.
\newblock A density-based algorithm for discovering clusters in large spatial
  databases with noise.
\newblock In \emph{Proc. Int. Conf. Knowl. Discov. Data Min.}, pages 226--231,
  1996.

\bibitem[Gr\"{o}pl et~al.(2026)Gr\"{o}pl, Jung, Kim, Pollefeys, and
  Hong]{S:groepl2026egg}
Marcel Gr\"{o}pl, Jaewoo Jung, Seungryong Kim, Marc Pollefeys, and Sunghwan
  Hong.
\newblock Entropy-gradient grounding: Training-free evidence retrieval in
  vision-language models.
\newblock In \emph{ECCV}, pages 564--580, 2026.

\bibitem[Gupta et~al.(2020)Gupta, Mehta, Nokhiz, and
  Srikumar]{S:gupta2020infotabs}
Vivek Gupta, Maitrey Mehta, Pegah Nokhiz, and Vivek Srikumar.
\newblock {INFOTABS}: Inference on tables as semi-structured data.
\newblock In \emph{Proc. Annu. Meet. Assoc. Comput. Linguist.}, pages
  2309--2324, 2020.

\bibitem[Holm(1979)]{S:holm1979}
Sture Holm.
\newblock A simple sequentially rejective multiple test procedure.
\newblock \emph{Scand. J. Stat.}, 6:\penalty0 65--70, 1979.

\bibitem[{JaidedAI}(2024)]{S:easyocr}
{JaidedAI}.
\newblock {EasyOCR}: Ready-to-use {OCR} with 80+ supported languages.
\newblock \url{https://github.com/JaidedAI/EasyOCR}, 2024.
\newblock Version 1.7.2.

\bibitem[Katsis et~al.(2022)Katsis, Chemmengath, Kumar, Bharadwaj, Canim,
  Glass, Gliozzo, Pan, Sen, Sankaranarayanan, and Chakrabarti]{S:katsis2022aitqa}
Yannis Katsis, Saneem Chemmengath, Vishwajeet Kumar, Samarth Bharadwaj, Mustafa
  Canim, Michael Glass, Alfio Gliozzo, Feifei Pan, Jaydeep Sen, Karthik
  Sankaranarayanan, and Soumen Chakrabarti.
\newblock {AIT-QA}: Question answering dataset over complex tables in the
  airline industry.
\newblock In \emph{Proc. Conf. North Am. Chapter Assoc. Comput. Linguist.:
  Industry Track}, pages 305--314, 2022.

\bibitem[Kim et~al.(2024)Kim, Yim, and Song]{S:kim2024tablevqa}
Yoonsik Kim, Moonbin Yim, and Ka~Yeon Song.
\newblock {TableVQA-Bench}: A visual question answering benchmark on multiple
  table domains.
\newblock \emph{arXiv preprint arXiv:2404.19205}, 2024.

\bibitem[Liu et~al.(2023)Liu, Eisenschlos, Piccinno, Krichene, Pang, Lee,
  Joshi, Chen, Collier, and Altun]{S:liu2023deplot}
Fangyu Liu, Julian Eisenschlos, Francesco Piccinno, Syrine Krichene, Chenxi
  Pang, Kenton Lee, Mandar Joshi, Wenhu Chen, Nigel Collier, and Yasemin Altun.
\newblock {DePlot}: One-shot visual language reasoning by plot-to-table
  translation.
\newblock In \emph{Findings Assoc. Comput. Linguist.: ACL 2023}, pages
  10381--10399, 2023.

\bibitem[Liu et~al.(2024)Liu, Li, Li, and Lee]{S:liu2024llava15}
Haotian Liu, Chunyuan Li, Yuheng Li, and Yong~Jae Lee.
\newblock Improved baselines with visual instruction tuning.
\newblock In \emph{CVPR}, pages 26296--26306, 2024.

\bibitem[Masry et~al.(2022)Masry, Long, Tan, Joty, and Hoque]{S:masry2022chartqa}
Ahmed Masry, Do~Xuan Long, Jia~Qing Tan, Shafiq Joty, and Enamul Hoque.
\newblock {ChartQA}: A benchmark for question answering about charts with
  visual and logical reasoning.
\newblock In \emph{Findings of the Association for Computational Linguistics:
  ACL 2022}, pages 2263--2279, 2022.

\bibitem[Masry et~al.(2025)Masry, Islam, Ahmed, Bajaj, Kabir, Kartha, Laskar,
  Rahman, Rahman, Shahmohammadi, Thakkar, Parvez, Hoque, and
  Joty]{S:masry2025chartqapro}
Ahmed Masry, Mohammed~Saidul Islam, Mahir Ahmed, Aayush Bajaj, Firoz Kabir,
  Aaryaman Kartha, Md~Tahmid~Rahman Laskar, Mizanur Rahman, Shadikur Rahman,
  Mehrad Shahmohammadi, Megh Thakkar, Md~Rizwan Parvez, Enamul Hoque, and
  Shafiq Joty.
\newblock {ChartQAPro}: A more diverse and challenging benchmark for chart
  question answering.
\newblock In \emph{Findings of the Association for Computational Linguistics:
  ACL 2025}, pages 19123--19151, 2025.

\bibitem[McNemar(1947)]{S:mcnemar1947}
Quinn McNemar.
\newblock Note on the sampling error of the difference between correlated
  proportions or percentages.
\newblock \emph{Psychometrika}, 12\penalty0 (2):\penalty0 153--157, 1947.

\bibitem[{OpenAI}(2024)]{S:openai2024gpt4o}
{OpenAI}.
\newblock {GPT-4o} system card.
\newblock \emph{arXiv preprint arXiv:2410.21276}, 2024.

\bibitem[Otsu(1979)]{S:otsu1979threshold}
Nobuyuki Otsu.
\newblock A threshold selection method from gray-level histograms.
\newblock \emph{IEEE Trans. Syst. Man Cybern.}, 9\penalty0 (1):\penalty0
  62--66, 1979.

\bibitem[Radford et~al.(2021)Radford, Kim, Hallacy, Ramesh, Goh, Agarwal,
  Sastry, Askell, Mishkin, Clark, Krueger, and Sutskever]{S:radford2021clip}
Alec Radford, Jong~Wook Kim, Chris Hallacy, Aditya Ramesh, Gabriel Goh,
  Sandhini Agarwal, Girish Sastry, Amanda Askell, Pamela Mishkin, Jack Clark,
  Gretchen Krueger, and Ilya Sutskever.
\newblock Learning transferable visual models from natural language
  supervision.
\newblock In \emph{Int. Conf. Mach. Learn.}, pages 8748--8763, 2021.

\bibitem[Rosenfeld(1970)]{S:rosenfeld1970connectivity}
Azriel Rosenfeld.
\newblock Connectivity in digital pictures.
\newblock \emph{J. ACM}, 17\penalty0 (1):\penalty0 146--160, 1970.

\bibitem[Selvaraju et~al.(2017)Selvaraju, Cogswell, Das, Vedantam, Parikh, and
  Batra]{S:selvaraju2017gradcam}
Ramprasaath~R. Selvaraju, Michael Cogswell, Abhishek Das, Ramakrishna Vedantam,
  Devi Parikh, and Dhruv Batra.
\newblock Grad-{CAM}: Visual explanations from deep networks via gradient-based
  localization.
\newblock In \emph{ICCV}, pages 618--626, 2017.

\bibitem[Shen et~al.(2025)Shen, Zhao, Zhao, Xu, Zhang, Zhu, and
  Yin]{S:shen2025zoomeye}
Haozhan Shen, Kangjia Zhao, Tiancheng Zhao, Ruochen Xu, Zilun Zhang, Mingwei
  Zhu, and Jianwei Yin.
\newblock {ZoomEye}: Enhancing multimodal {LLM}s with human-like zooming
  capabilities through tree-based image exploration.
\newblock In \emph{Proc. Conf. Empir. Methods Nat. Lang. Process.}, pages
  6602--6618, 2025.

\bibitem[Vogel et~al.(2025)Vogel, Moured, Chen, Zhang, and
  Stiefelhagen]{S:vogel2025refchartqa}
Alexander Vogel, Omar Moured, Yufan Chen, Jiaming Zhang, and Rainer
  Stiefelhagen.
\newblock {RefChartQA}: Grounding visual answer on chart images through
  instruction tuning.
\newblock In \emph{Int. Conf. Document Anal. Recognit.}, pages 523--537, 2025.

\bibitem[Wang et~al.(2025)Wang, Gao, Gu, Pu, Cui, Wei, Liu, Jing, Ye, Shao,
  et~al.]{S:wang2025internvl35}
Weiyun Wang, Zhangwei Gao, Lixin Gu, Hengjun Pu, Long Cui, Xingguang Wei,
  Zhaoyang Liu, Linglin Jing, Shenglong Ye, Jie Shao, et~al.
\newblock {InternVL3.5}: Advancing open-source multimodal models in
  versatility, reasoning, and efficiency.
\newblock \emph{arXiv preprint arXiv:2508.18265}, 2025.

\bibitem[Wang et~al.(2024)Wang, Xia, He, Chen, Liu, Zhu, Liang, Wu, Liu,
  Malladi, Chevalier, Arora, and Chen]{S:wang2024charxiv}
Zirui Wang, Mengzhou Xia, Luxi He, Howard Chen, Yitao Liu, Richard Zhu, Kaiqu
  Liang, Xindi Wu, Haotian Liu, Sadhika Malladi, Alexis Chevalier, Sanjeev
  Arora, and Danqi Chen.
\newblock {CharXiv}: Charting gaps in realistic chart understanding in
  multimodal {LLM}s.
\newblock In \emph{NeurIPS}, 2024.

\bibitem[Wu and Xie(2024)]{S:wu2024vstar}
Penghao Wu and Saining Xie.
\newblock {V*}: Guided visual search as a core mechanism in multimodal {LLM}s.
\newblock In \emph{CVPR}, pages 13084--13094, 2024.

\bibitem[Zhang et~al.(2025{\natexlab{a}})Zhang, Khayatkhoei, Chhikara, and
  Ilievski]{S:zhang2025mllms}
Jiarui Zhang, Mahyar Khayatkhoei, Prateek Chhikara, and Filip Ilievski.
\newblock {MLLM}s know where to look: Training-free perception of small visual
  details with multimodal {LLM}s.
\newblock In \emph{ICLR}, pages 68194--68213, 2025{\natexlab{a}}.

\bibitem[Zhang et~al.(2025{\natexlab{b}})Zhang, Zhang, Tian, Fu, Zhang, Wu, Li,
  Wang, Wen, Zhang, Wang, and Jin]{S:zhang2025mmerealworld}
YiFan Zhang, Huanyu Zhang, Haochen Tian, Chaoyou Fu, Shuangqing Zhang, Junfei
  Wu, Feng Li, Kun Wang, Qingsong Wen, Zhang Zhang, Liang Wang, and Rong Jin.
\newblock {MME-RealWorld}: Could your multimodal {LLM} challenge
  high-resolution real-world scenarios that are difficult for humans?
\newblock In \emph{ICLR}, pages 89655--89701, 2025{\natexlab{b}}.

\bibitem[Zheng et~al.(2024)Zheng, Feng, Si, She, Lin, Jiang, and
  Wang]{S:zheng2024multimodal}
Mingyu Zheng, Xinwei Feng, Qingyi Si, Qiaoqiao She, Zheng Lin, Wenbin Jiang,
  and Weiping Wang.
\newblock Multimodal table understanding.
\newblock In \emph{Proc. Annu. Meet. Assoc. Comput. Linguist.}, pages
  9102--9124, 2024.

\bibitem[Zhong et~al.(2025)Zhong, Rosenthal, Sicking, H\"{u}ger, Bagdonat,
  Gottschalk, and Schwinn]{S:zhong2025focus}
Liangyu Zhong, Fabio Rosenthal, Joachim Sicking, Fabian H\"{u}ger, Thorsten
  Bagdonat, Hanno Gottschalk, and Leo Schwinn.
\newblock {FOCUS}: Internal {MLLM} representations for efficient fine-grained
  visual question answering.
\newblock In \emph{NeurIPS}, 2025.

\end{thebibliography}
}
